\documentclass[lettersize,journal]{IEEEtran}

\usepackage{amsmath,amsfonts,amssymb}
\usepackage{bm}
\usepackage{array}
\usepackage{graphicx}
\usepackage{textcomp}
\usepackage{url}
\usepackage{verbatim}

\usepackage[ruled,vlined,linesnumbered]{algorithm2e}

\usepackage{booktabs}
\usepackage{multirow}
\usepackage{makecell}
\usepackage[table]{xcolor}

\usepackage[caption=false,font=normalsize,labelfont=sf,textfont=sf]{subfig}

\usepackage{pifont}
\usepackage{wasysym}
\usepackage{fontawesome5}

\usepackage[nocompress]{cite}

\usepackage{microtype}
\usepackage{orcidlink}
\usepackage{cuted}

\usepackage{hyperref}
\hypersetup{
	colorlinks=true,
	linkcolor=blue,
	citecolor=blue,
	urlcolor=black
}
\usepackage[capitalise]{cleveref}

\definecolor{pi3det_red}{RGB}{192,0,0}
\definecolor{pi3det_blue}{RGB}{0,112,192}
\definecolor{pi3det_green}{RGB}{0,176,80}
\definecolor{cell}{RGB}{230,248,243}

\usepackage{soul}
\newcommand{\hlred}[1]{{\sethlcolor{pi3det_red!12}\hl{#1}}}
\newcommand{\hlblue}[1]{{\sethlcolor{pi3det_blue!12}\hl{#1}}}

\newcolumntype{B}{>{\color{blue}}c}

\begin{document}

\title{
Causal Intervention Matters: The Pursuit of Invariant Cues in Single-Domain Generalized Deep Metric Learning
}

\author{
Meiqi~Wan\orcidlink{0009-0005-2452-5930}, 
Xin~Yuan\orcidlink{0000-0003-3140-3243},~\IEEEmembership{Member,~IEEE}, 
Yixiong~Zou\orcidlink{0000-0002-2125-9041},~\IEEEmembership{Member,~IEEE}, 
Xin~Xu\orcidlink{0000-0003-0748-3669},~\IEEEmembership{Senior~Member,~IEEE}, 
Xian~Zhong\orcidlink{0000-0002-5242-0467},~\IEEEmembership{Senior~Member,~IEEE}, 
and~Zheng~Wang\orcidlink{0000-0003-3846-9157},~\IEEEmembership{Senior~Member,~IEEE}
%
%
\thanks{Manuscript received April 10, 2026; revised August 3, 2026, and September 7, 2026; accepted December 11, 2026. This work was supported in part by the National Natural Science Foundation of China under Grants 62606379, 62376201, and 62271361; the Natural Science Foundation of Hubei Province under Grants 2025AFB056 and 2024BAB039; the Key Project of the Science Research Plan of the Hubei Provincial Department of Education under Grant D20241103; the State Key Laboratory of Multimedia Information Processing Open Fund under Grant SKLMIP-KF-202602; and the Fundamental Research Funds for the Central Universities under Grant 104972026KFYzxk0029. (\textit{Corresponding author: Xin Yuan}.)}

\thanks{Meiqi Wan, Xin Yuan, and Xin Xu are with the Hubei Province Key Laboratory of Intelligent Information Processing and Real-Time Industrial System, School of Computer Science and Technology, Wuhan University of Science and Technology, Wuhan 430065, China (e-mail: wanmeiqi@wust.edu.cn; xinyuan@wust.edu.cn; xuxin@wust.edu.cn).} %

\thanks{Yixiong Zou is with the School of Computer Science and Technology, Huazhong University of Science and Technology, Wuhan 430074, China (e-mail: yixiongz@hust.edu.cn).} %

\thanks{Xian Zhong is with the Hubei Key Laboratory of Transportation Internet of Things, School of Artificial Intelligence, Wuhan University of Technology, Wuhan 430070, China, and with the State Key Laboratory of Maritime Technology and Safety, Wuhan University of Technology, Wuhan 430063, China (e-mail: zhongx@whut.edu.cn).} %

\thanks{Zheng Wang is with the National Engineering Research Center for Multimedia Software, School of Computer Science, Wuhan University, Wuhan 430072, China (e-mail: wangzwhu@whu.edu.cn).}
}

\markboth{IEEE Transactions on Circuits and Systems for Video Technology, 2026}%
{Shell \MakeLowercase{\textit{et al.}}: A Sample Article Using IEEEtran.cls for IEEE Journals}


\maketitle

\begin{abstract}

Single-domain generalized deep metric learning (SDG-DML) aims to learn distance metrics that generalize to unseen categories and domains under both category and domain shifts. Recent adversarial augmentation approaches, known as domain expansion, improve generalization by simulating potential domain variations. However, these methods typically mimic shifts from training data, resulting in entangled metrics where task-relevant invariant cues are mixed with spurious factors (\textit{e.g.}, background, object, and domain variations), thereby limiting generalization. To address this issue, we propose \underline{I}nvariant \underline{C}ues via \underline{P}rogressive \underline{C}ausal \underline{I}ntervention (ICPCI), an intervention-based framework for SDG-DML motivated by a causal view of invariant and spurious cues. Specifically, ICPCI progressively suppresses three sources of spurious variation through three dedicated modules: \textit{1)} the Domain Causal Intervention Module (DCIM) reduces style bias via instance normalization and channel-wise residual selection, preserving structure-invariant representations; \textit{2)} the Context Causal Intervention Module (CCIM) alleviates background confounding via multi-environment learning and gradient invariance regularization; and \textit{3)} the Category Invariant Pursuit Module (CIPM) improves unseen-category generalization by preserving class-shared semantic anchors while adaptively perturbing discriminative attributes. DCIM and CCIM constitute the domain intervention phase (DIP), while CIPM performs the category intervention phase (CIP). Extensive experiments on \textsc{CUB-200-2011 Ext.}, \textsc{Cars196 Ext.}, \textsc{DomainNet}, and \textsc{Office-Home} demonstrate that ICPCI consistently achieves state-of-the-art performance under diverse domain and category shifts. Code will be available at \url{https://github.com/YuanXinCherry/ICPCI}.

\end{abstract}


\section{Introduction}
\label{sec:intro}

\begin{figure*}[!t]
	\centering
	\includegraphics[width = \linewidth]{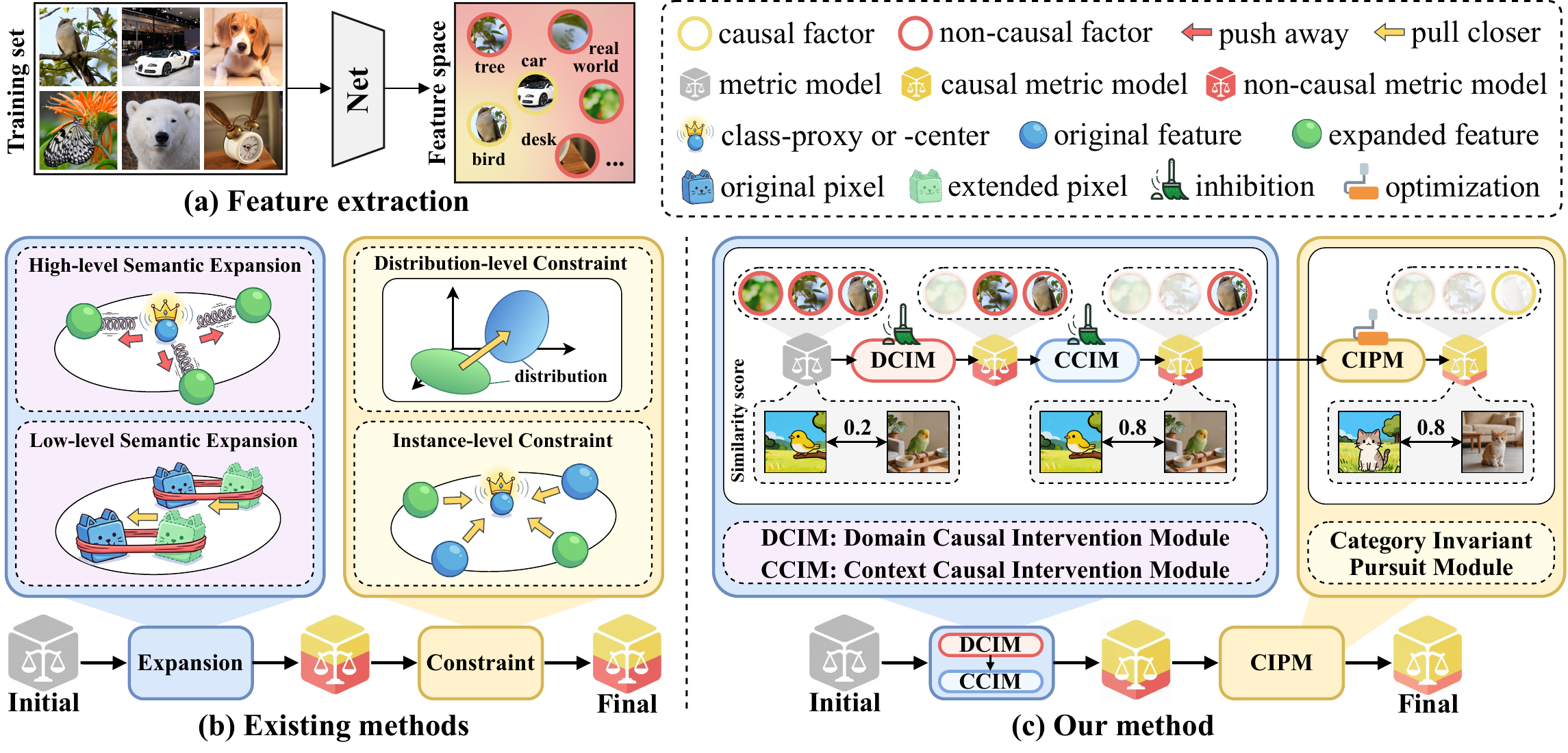}
	\caption{\textbf{Causally motivated view of metric learning under domain shift.} (a) The feature space contains task-relevant invariant cues and spurious variations. (b) Existing methods perform semantic expansion followed by constraint-based optimization. (c) ICPCI performs progressive intervention-inspired refinement, where DCIM and CCIM address domain shift, and CIPM addresses category shift. \textit{Best viewed in color}.}	
	\label{fig:fig1}
\end{figure*}

\IEEEPARstart{D}{eep} Metric Learning (DML)~\cite{11180077,bhatnagar2025potential,9828488} aims to learn discriminative metric spaces in which intra-class samples are compactly clustered and inter-class samples are well separated. It has been widely applied to image retrieval~\cite{jiang2024anti,ren2024towards,wang2023progressive}, face recognition~\cite{nguyen2025ag,liu2024adaptive}, and object re-identification~\cite{ji2025learning,jin2024ahor}. Existing DML methods mainly focus on learning class-generalizable metrics~\cite{bhatnagar2025potential,park2025deep}, \textit{i.e.}, maintaining discrimination for unseen categories at test time. To this end, pair- or proxy-based objectives are commonly combined with sample mining strategies to optimize feature distributions on training data~\cite{schroff2015facenet,sun2020circle,kim2020proxy,jiang2024anti,park2025deep}, as illustrated in \cref{fig:fig1}{(a)}. However, these formulations typically assume domain consistency between training and testing data, whereas real-world generalization often involves simultaneous category and domain shifts. This motivates Single-Domain Generalized Deep Metric Learning (SDG-DML), which aims to generalize to unseen categories and domains from a single source domain.

Existing SDG-DML methods~\cite{yan2023learning,yuan2026beyond} mainly improve generalization through adversarial augmentation and domain expansion, as shown in \cref{fig:fig1}{(b)}. However, synthetic domains may deviate substantially from real unseen domains and introduce augmentation noise, weakening robustness under distribution shifts~\cite{sheng2026aigc}. Three limitations remain: \textit{1)} Pixel-level augmentation is constrained by source-domain semantics and distributions, making it difficult to capture complex cross-domain variations~\cite{yan2023learning,ren2024towards,yang2023hse}; the introduced perturbations may further interfere with metric optimization~\cite{fan2024domain,zhao2024novel}. \textit{2)} Reliance on class proxies or centers makes augmented samples strongly dependent on class semantics while overlooking structural variations across domains, potentially limiting generalization to unseen categories and domains~\cite{yan2023learning,yuan2026beyond,jiang2024anti,park2025deep}. \textit{3)} Existing methods do not explicitly model semantic or structural mappings across domains, causing learned distances to entangle task-relevant cues with spurious variations~\cite{yan2024causality,deng2022deep,yang2023good}. Consequently, domain expansion alone may not sufficiently separate stable metric cues from domain-dependent variations, limiting generalization to real unseen domains.

This observation motivates a shift from data-level domain expansion to intervention-inspired representation learning. In SDG-DML, learned distances may inadvertently mix category-discriminative cues with variations induced by style, background, and domain context. The former are expected to remain relatively stable across domains, whereas the latter may introduce spurious correlations that impair generalization. We therefore use a structural causal model (SCM) as a conceptual abstraction to characterize the dependencies among dataset context priors, observed images, spurious representations, and learned distance metrics, rather than to claim identification of an interventional distribution from observational probabilities. Guided by this abstraction, we design targeted interventions on representations and training environments to reduce dependence on spurious variations under category and domain shifts.

In this paper, we propose \underline{I}nvariant \underline{C}ues via \underline{P}rogressive \underline{C}ausal \underline{I}ntervention (ICPCI) for SDG-DML. As illustrated in \cref{fig:fig1}{(c)}, ICPCI consists of three modules: a Domain Causal Intervention Module (DCIM), a Context Causal Intervention Module (CCIM), and a Category Invariant Pursuit Module (CIPM). DCIM and CCIM operate in the domain intervention phase (DIP), while CIPM operates in the category intervention phase (CIP). Specifically, DCIM suppresses style-dependent residual variations to encourage structure-preserving cues invariant across domains. CCIM constructs background-perturbed environments and enforces gradient-level invariance to reduce background-specific correlations while preserving stable metric relations. CIPM addresses category shift by disentangling category-specific discriminative attributes from class-shared semantics, adaptively perturbing the former while probabilistically balancing the latter. In this way, ICPCI progressively mitigates style, background, and category biases without relying on explicit target-domain synthesis.

From a metric learning perspective, ICPCI encourages invariant distance relations under controlled variations. DCIM reduces style-induced intra-class dispersion while preserving local pairwise geometry; CCIM encourages compact intra-class distributions, inter-class separation, and consistent decision boundaries across background-perturbed environments; and CIPM smooths local decision boundaries while reducing dependence on seen categories. Together, these modules stabilize positive- and negative-pair relations and improve metric transferability to unseen domains and categories.

In summary, our contributions are threefold:

\begin{itemize}
	\item We introduce a causally motivated intervention perspective for SDG-DML, treating domain and category shifts as coupled sources of spurious correlations, and develop a progressive framework for joint generalization to unseen domains and categories.

	\item We propose ICPCI with three modules, DCIM, CCIM, and CIPM, which progressively suppress style bias, mitigate background confounding, and improve category-level generalization through targeted representation and environment interventions.

	\item Extensive experiments on four SDG-DML benchmarks demonstrate that ICPCI consistently outperforms existing state-of-the-art methods, validating its effectiveness under both domain and category shifts.
\end{itemize}

The rest of this paper is organized as follows: \S~\ref{sec: related work} reviews related works. Then, \S~\ref{sec:methodology} introduces our method in this paper. Next, we conduct experiments to demonstrate the superiority and effectiveness of our ICPCI in \S~\ref{sec:experiments}. Finally, we make the corresponding conclusions of this work in \S~\ref{sec:conclusion and limitation}.

\section{Related Work}
\label{sec: related work}
We first review the deep metric learning (DML) methods in \S~\ref{sec: dml}. Then, \S~\ref{sec: oodg for dml} primarily concentrates on out-of-distribution generalization. Finally, \S~\ref{sec: causal} mainly discusses causal inference methods.

\subsection{Deep Metric Learning}
\label{sec: dml}

Deep metric learning (DML) methods are generally categorized into pair- and proxy-based approaches. Pair-based methods learn sample-level relations through pairwise or tuple constraints, pulling similar samples closer while separating dissimilar ones. Contrastive loss~\cite{hadsell2006dimensionality} distinguishes similar and dissimilar pairs, while subsequent methods introduce triplets~\cite{schroff2015facenet,wu2017sampling} or higher-order tuples~\cite{xiao2017margin,wang2019multi,sun2020circle} to enlarge positive-negative margins. However, extensive sample relationships of pair-based methods often incur high computational costs and slow convergence.

Proxy-based methods improve efficiency by introducing learnable proxies to represent class-level semantics. ProxyNCA~\cite{movshovitz2017no} and its variants~\cite{jiang2024anti,park2025deep} attract samples toward their class proxies while separating different classes. Since a single proxy may insufficiently capture intra-class variations, multi-proxy methods~\cite{qian2019softtriple,zhu2020fewer} employ multiple proxies per class to model richer intra-class structures. ProxyAnchor~\cite{kim2020proxy} further combines sample- and proxy-level relations to exploit both local and global information.

Beyond conventional pair- and proxy-based approaches, some DML methods improve discrimination and generalization by suppressing nuisance variations, enforcing invariant similarity, or expanding class geometry~\cite{jin2020style,deng2022deep,yan2024causality,gu2021proxy}. These strategies reduce the influence of style, context, or category variations and promote stable metrics for unseen-category retrieval.

Although most DML methods focus on unseen-category generalization, real-world scenarios often involve simultaneous category and domain shifts. Yan \textit{et al.} formalized SDG-DML and proposed SEE~\cite{yan2023learning}, which expands source feature distributions through proxy-guided perturbations to simulate potential unseen domains. CenterPolar~\cite{yuan2026beyond} further introduces class-centric domain expansion and constraints to enlarge domain coverage while preserving class structures. However, such expansion may introduce noise and spurious distances associated with background, style, and other domain-dependent variations. Identifying and preserving task-relevant invariant cues is therefore important for robust metric generalization.

\subsection{Out-of-Distribution Generalization}
\label{sec: oodg for dml}

From the task perspective, SDG-DML can be viewed as an out-of-distribution generalization (OODG) problem involving both category and domain shifts. We therefore review related work on open-set learning and single-domain generalization.

Open-Set Domain Generalization (OSDG) methods~\cite{zhu2022crossmatch,wang2025giddm} also consider unknown categories under domain shift. Zhu \textit{et al.}~\cite{zhu2022crossmatch} synthesize out-of-class samples using binary classifiers and impose consistency regularization, while Wang \textit{et al.}~\cite{wang2025giddm} exploit diffusion uncertainty and graph-isomorphic distillation to discover unknown knowledge. However, these classification-oriented methods typically group unknown categories into a single coarse class.

Open-Set Domain Adaptation (OSDA) methods~\cite{wan2024unveiling,tong2025reserve} further model unknown categories through clustering. Wan \textit{et al.}~\cite{wan2024unveiling} dynamically split and merge target clusters to estimate unknown categories, while Tong \textit{et al.}~\cite{tong2025reserve} reserve source prototypes and assign unknown targets through prototype matching. Despite their effectiveness, OSDA requires access to the target domain during training, making it inconsistent with our unseen-domain setting.

Single-Domain Generalization (SDG) assumes only one source domain during training and is therefore more closely related to SDG-DML~\cite{wang2025progressive}. Existing methods mainly improve robustness through source-domain expansion or invariant representation learning. The former approximates potential shifts through causal domain expansion~\cite{yang2024causality} or perturbation-based feature coverage~\cite{fan2024domain,zhao2024novel}, while the latter learns invariant factors through contrastive learning~\cite{chi2025contrast}, debiasing~\cite{qu2023modality}, or meta-learning~\cite{11404205,wan2022meta}. Recent methods further combine domain expansion with invariance constraints~\cite{wang2025progressive}. Nevertheless, these approaches are primarily designed for classification and rely on explicit class labels and decision boundaries, limiting their direct applicability to metric learning.

\subsection{Causal Inference}
\label{sec: causal}

Causal inference aims to distinguish causal relations from statistical correlations that may become unreliable under distribution shifts or counterfactual changes. Recently, it has been introduced into various learning paradigms, including few-shot learning~\cite{yue2020interventional}, self-supervised representation learning~\cite{wang2021self}, and video understanding~\cite{zhou2024occludenet}, demonstrating its potential for improving generalization~\cite{deng2022deep,lv2022causality,yang2024causality}.

Causal learning methods related to SDG-DML can be broadly divided into causal deep metric learning and causal generalization. The former incorporates causal reasoning into similarity estimation to suppress spurious correlations. DCML~\cite{deng2022deep} learns environment-invariant attention and embeddings to capture causal distances, while CIIM~\cite{yan2024causality} applies causal intervention to cross-modal metric learning to reduce modality bias. Causal generalization instead focuses on invariant representation learning under distribution shifts. Lv \textit{et al.}~\cite{lv2022causality} use structural causal models to disentangle causal and non-causal factors, while Li \textit{et al.}~\cite{li2025casual} and related methods~\cite{chen2025generalizable} employ backdoor adjustment or causal data augmentation to mitigate style and context biases. These methods approximate interventional distributions to improve cross-domain robustness.

However, existing causal approaches generally address domain or category shifts separately and lack a unified treatment of their coupled effects in SDG-DML. This motivates a causally motivated, intervention-inspired framework for jointly reducing spurious variations associated with both shifts.

\section{Proposed Method}
\label{sec:methodology}
We first state the definition of the SDG-DML problem with the SCM assumption in \S~\ref{sec: scm}. Then, we describe the proposed ICPCI method in detail in \S~\ref{sec: domain}, \S~\ref{sec:context} and \S~\ref{sec:classbias}. As illustrated in \cref{fig:framework}, these modules progressively suppress non-causal factors to improve generalization to unseen domains and categories. The overall training procedure is presented in \S~\ref{sec: overall}. Finally, we discuss the rationale behind the progressive intervention order of DCIM, CCIM, and CIPM in \S~\ref{sec: order}.

\subsection{Problem Formulation}
\label{sec: scm}

Single-Domain Generalized Deep Metric Learning (SDG-DML) extends deep metric learning to address domain shift in unseen domains. Let $\mathcal{D}_{S} = \{(\bm{x}_{i}^{s}, y_{i})\}_{i = 1}^{N_s}$ and $\mathcal{D}_{T} = \{(\bm{x}_{j}^{t})\}_{j = 1}^{N_t}$ denote the labeled source domain and unlabeled target domain, respectively, where $y_i \in \{1,\dots,C\}$. Here, $\mathcal{D}_{S}$ and $\mathcal{D}_{T}$ correspond to training data with seen categories/domains and testing data with unseen categories/domains. The objective of SDG-DML is to learn a metric function $f_{\mathcal{M}}: \mathcal{D}_S \to \mathcal{M}$ that generalizes well to $\mathcal{D}_{T}$ under distribution shift $P_{\mathcal{D}_S}(X) \neq P_{\mathcal{D}_T}(X)$ involving both domain and category shifts. This is typically achieved by minimizing empirical risk on $\mathcal{D}_{S}$ while improving generalization.

\begin{figure}[!t]
	\centering
	\includegraphics[width = 0.85\linewidth]{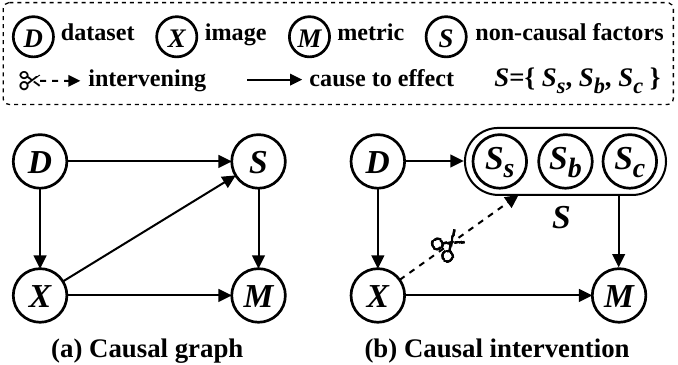}
	\caption{\textbf{Causally motivated modeling of SDG-DML.} (a) Structural dependencies among dataset context, observed images, spurious factors, and the learned metric. (b) Controlled interventions on domain- and category-related spurious factors to encourage invariant metric relations.}
	\label{fig:fig2}
\end{figure}

To characterize the dependencies underlying SDG-DML, we introduce a structural causal model (SCM)~\cite{lv2022causality}, as illustrated in \cref{fig:fig2}, where $\to$ denotes causal direction. The SCM consists of four variables: $D$ denotes the dataset-specific context prior; $X$ denotes the observed image; $S$ represents spurious factors associated with $X$ under prior $D$, including style ($S_s$), background ($S_b$), and category-specific factors ($S_c$); and $M$ denotes the learned distance metric.

The causal structure in \cref{fig:fig2}{(a)} captures three relations. 1) $X \leftarrow D \to S$ indicates that the dataset prior $D$ influences both $X$ and $S$, reflecting acquisition biases that induce systematic correlations. 2) $X \to S$ indicates that spurious factors may depend on image content and become entangled with visual representations. 3) $X \to M \leftarrow S$ indicates that the learned metric depends on both visual information and spurious factors and may therefore encode undesirable variations without explicit constraints.

Rather than deriving $P(M\mid\mathrm{do}(X))$ by conditioning on descendants of $X$, we use the SCM to specify the intervention targets and their structural dependencies. A compact structural representation is:
\begin{align} 
X & = g_X(D,U_X), \nonumber\\ 
S & = g_S(X,D,U_S), \quad S=(S_s,S_b,S_c), \nonumber\\ 
M & = g_M(X,S,U_M), 
\end{align}
where $U_X$, $U_S$, and $U_M$ denote exogenous disturbances. Importantly, $g_S$ jointly models $(S_s,S_b,S_c)$; thus, no conditional independence among the three factors is assumed. For each $S_k\in\{S_s,S_b,S_c\}$, the intervention $\mathrm{do}(S_k=s_k)$ replaces its structural assignment with the prescribed value while leaving the remaining structural mechanisms unchanged. The desired invariance is therefore expressed as:
\begin{align} 
P \left(M\mid X=x,\mathrm{do}(S_k=s_k)\right) \approx P \left(M\mid X=x,\mathrm{do}(S_k=s_k')\right), 
\label{eq:intervention_invariance} 
\end{align} 
for admissible interventions $s_k$ and $s_k'$. Because these factors are latent and cannot be directly intervened on in the source data, ICPCI does not explicitly estimate the interventional distributions in \cref{eq:intervention_invariance}. Instead, its three modules implement factor-specific perturbation or suppression mechanisms and optimize the metric to be insensitive to the resulting variations.

Since DML focuses on pairwise distances, we translate this principle into a distance-stability criterion. For a sample pair $(x_i,x_j)$, let $\delta_s$, $\delta_b$, and $\delta_c$ denote the module-induced variations associated with style, background, and category-specific factors, respectively. We seek:
\begin{equation} 
\label{eq:final_objective_new} 
\begin{aligned} 
\mathcal{L}_{\mathrm{inv}}^{\mathrm{sur}} \approx \min \mathbb{E}_{(i,j)} \Big[& \mathrm{Var}_{\delta_s,\delta_b} \left(d_{\mathcal{M}}(x_i,x_j;\delta_s,\delta_b)\right)\\ 
+ & \mathrm{Var}_{\delta_c} \left(d_{\mathcal{M}}(x_i,x_j;\delta_c)\right) \Big]. 
\end{aligned} 
\end{equation}
This criterion is a practical surrogate for intervention invariance rather than an identification formula for $P(M\mid\mathrm{do}(X))$. The two terms correspond to domain-related variations $(S_s,S_b)$ and category-related variation $S_c$, which are addressed by the domain intervention phase (DIP) and category intervention phase (CIP), respectively.

\subsection{Domain Causal Intervention Module}
\label{sec: domain}

In the domain intervention phase (DIP), we propose the \textbf{Domain Causal Intervention Module (DCIM)} to address style-related spurious factors $S_s$. Motivated by \cref{eq:final_objective_new}, DCIM learns representations insensitive to style variations by separating semantic structures from style-sensitive residuals and selectively suppressing the latter.

\begin{figure*}[!t] 
	\centering
	\includegraphics[width = \linewidth]{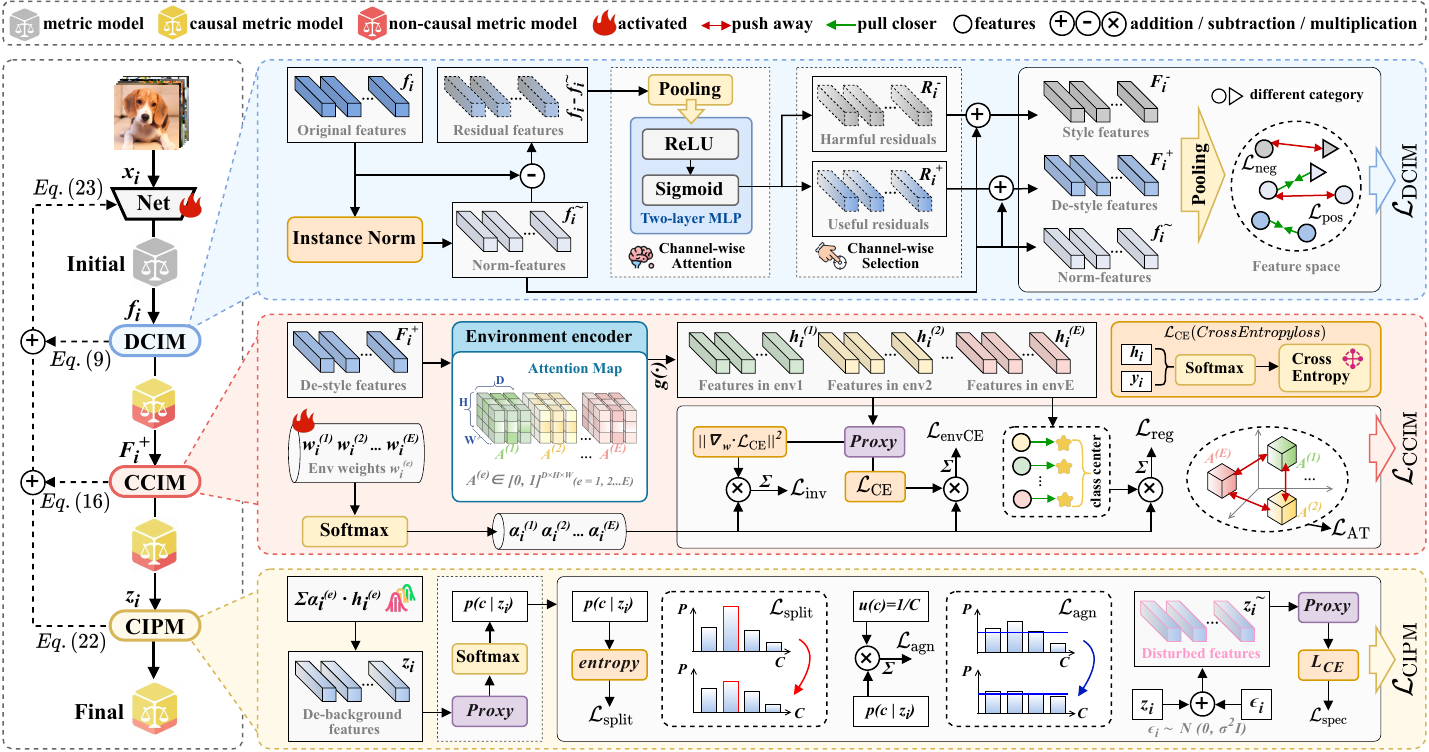}
	\caption{\textbf{Overview of the ICPCI Framework.} ICPCI progressively refines metric representations through DCIM, CCIM, and CIPM, using intervention-inspired mechanisms to reduce domain- and category-related variations}.
	\label{fig:framework}
\end{figure*}

Specifically, as shown in \cref{fig:framework}, given a source image $\bm{x}_i^{s}$, the backbone extracts feature $f_i$. To isolate structure-preserving information and remove instance-specific style statistics (\textit{e.g.}, illumination, color distribution, and texture intensity), we apply instance normalization: 
\begin{align} 
\tilde{f}_i=\mathrm{IN}(f_i). 
\end{align} 
Although instance normalization suppresses style statistics, the residual $\Delta f_i=f_i-\tilde{f}_i$ contains both style variations and useful details. We therefore decompose the residual through channel-wise gating: 
\begin{align} 
R_i^{+}=\bm{a}_i\odot\Delta f_i,\quad R_i^{-}=(\bm{1}-\bm{a}_i)\odot\Delta f_i,
\end{align} 
where $\bm{a}_i=\sigma(\mathrm{MLP}(\mathrm{Pool}(\Delta f_i)))\in[0,1]^C$ and $\odot$ denotes channel-wise multiplication. The reconstructed features are: 
\begin{align} 
F_i^{+}=\tilde{f}_i+R_i^{+},\quad F_i^{-}=\tilde{f}_i+R_i^{-}. 
\end{align} 
After global pooling, we obtain embeddings $f_i^{+}$, $f_i^{-}$, and anchor $f_i^{p}=\mathrm{GAP}(\tilde{f}_i)$, yielding a style-robust representation.

To regulate residual contributions, we adopt a distance-based contrastive formulation. For positive pairs ($y_i=y_j$), we define: 
\begin{align} 
\mathcal{L}_{\mathrm{pos}}(i,j) = \mathrm{Softplus} \left(d(f_i^{+},f_j^{+})-d(f_i^{p},f_j^{p})\right), 
\end{align} 
where $\mathrm{Softplus}(x)=\log(1+e^x)$ provides a smooth penalty. This term encourages informative residuals to reduce intra-class distances and strengthen semantic compactness. For negative pairs ($y_i\neq y_j$): 
\begin{align} 
\mathcal{L}_{\mathrm{neg}}(i,j) = \mathrm{Softplus} \left(d(f_i^{p},f_j^{p})-d(f_i^{-},f_j^{-})\right), 
\end{align} 
which suppresses style-dominated residuals from producing overly compact embeddings. The DCIM objective is: 
\begin{align} 
\label{eq:dcim} 
\mathcal{L}_{\mathrm{DCIM}} = \mathbb{E}_{(i,j)\in\mathcal{P}}\mathcal{L}_{\mathrm{pos}}(i,j) + \mathbb{E}_{(i,j)\in\mathcal{N}}\mathcal{L}_{\mathrm{neg}}(i,j), 
\end{align} 
where $\mathcal{P}=\{(i,j)\mid y_i=y_j\}$ and $\mathcal{N}=\{(i,j)\mid y_i\neq y_j\}$. DCIM outputs the style-purified feature $F_i^{+}$ for subsequent processing.

\subsection{Context Causal Intervention Module}
\label{sec:context}

Beyond style variations, background-related factors $S_b$ also induce domain shifts. We therefore design the \textbf{Context Causal Intervention Module (CCIM)} to construct multiple background-perturbed environments and enforce consistency across them. Specifically, as shown in \cref{fig:framework}, CCIM starts from the de-styled feature $F_i^{+}$ produced by DCIM. Given $F_i^{+}$, we construct $E$ background-perturbed environments. For each environment $e$, an attention map $A^{(e)}\in[0,1]^{C\times H\times W}$ selectively perturbs background regions while preserving category-related structures. The corresponding embedding is: 
\begin{align} 
h_i^{(e)}=g(A^{(e)}\odot F_i^{+}), 
\end{align} 
where $g(\cdot)$ maps features into the metric space.

Since different environments contribute unequally to category discrimination, each sample is associated with a learnable environment weight vector $\bm{w}_i\in\mathbb{R}^{E}$, normalized as $\alpha_i^{(e)}=\mathrm{softmax}(\bm{w}_i)_e$, representing the relative importance of each environment. To enforce background invariance, we introduce: 
\begin{align} 
\label{eq:inv} 
\mathcal{L}_{\mathrm{inv}} = \mathbb{E}_{i,e} \left[ \alpha_i^{(e)} \left\| \nabla_{\bm{w}}\ell_{\mathrm{CE}} (\mathrm{Proxy}(\bm{h}_i^{(e)}),y_i) \right\|^2 \right], 
\end{align} 
which favors environments whose embeddings yield stable gradients, thereby promoting background-invariant representations.

During training, the environment weights are optimized by: 
\begin{align} 
\bm{w}\leftarrow\bm{w}-\eta\frac{\partial\mathcal{L}_{\mathrm{inv}}}{\partial\bm{w}}, 
\end{align} 
where $\eta$ denotes the learning rate. This update encourages higher weights for environments contributing to stable representations.

To avoid environmental collapse, we introduce diversity regularization. Let $\bar A=\frac{1}{E}\sum_{e=1}^{E}A^{(e)}$. We define: 
\begin{align} 
\mathcal{L}_{\mathrm{AT}} = -\frac{1}{E}\sum_{e=1}^{E} \left( \frac{\|A^{(e)}-\bar A\|_2} {\|A^{(e)}\|_1+\epsilon} \right)^2, 
\label{eq:attention_diversity} 
\end{align} 
where $\epsilon=10^{-8}$ is a small constant for numerical stability. The negative sign is essential: minimizing $\mathcal{L}_{\mathrm{AT}}$ maximizes the normalized dispersion of the attention maps, thereby encouraging different environments to attend to distinct regions rather than making their attention maps similar.
The weighted classification objective is: 
\begin{align} 
\mathcal{L}_{\mathrm{envCE}} = \mathbb{E}_i \left[ \sum_{e=1}^{E} \alpha_i^{(e)} \ell_{\mathrm{CE}} \left(\mathrm{Proxy}(\bm{h}_i^{(e)}),y_i\right) \right], 
\end{align} 
where $\alpha_i^{(e)}$ emphasizes informative and robust environments. We further regularize embeddings toward batch-wise class centers: 
\begin{align} 
\mathcal{L}_{\mathrm{reg}} = \mathbb{E}_{i,e} \left[ \alpha_i^{(e)} \|\bm{h}_i^{(e)}-\bm{\mu}_{y_i}\|^2 \right], 
\end{align} 
where $\bm{\mu}_{y_i}=\frac{1}{|B_{y_i}|}\sum_{j\in B_{y_i}}\bm{h}_j^{(e)}$, and $B_{y_i}$ denotes the set of samples in the batch with label $y_i$. $\bm{\mu}_{y_i}$ is detached during optimization. The CCIM objective is: 
\begin{align} 
\label{eq:ccim} 
\mathcal{L}_{\mathrm{CCIM}} = \mathcal{L}_{\mathrm{envCE}} +\lambda_{\mathrm{inv}}\mathcal{L}_{\mathrm{inv}} +\lambda_{\mathrm{AT}}\mathcal{L}_{\mathrm{AT}} +\lambda_{\mathrm{reg}}\mathcal{L}_{\mathrm{reg}}. 
\end{align} 
This formulation encourages the learned metric to be insensitive to background-related variations. CCIM produces environment-specific embeddings $\{\bm{h}_i^{(e)}\}$, which are aggregated with $\alpha_i^{(e)}$ to obtain background-robust representations.

\subsection{Category Invariant Pursuit Module}
\label{sec:classbias}

In the category intervention phase (CIP), we propose the \textbf{Category Invariant Pursuit Module (CIPM)} to address category-specific factors $S_c$. We aim to learn a metric representation that is less sensitive to category-specific bias, thereby improving generalization to unseen categories. To this end, CIPM encourages category-agnostic semantic representations while preserving fine-grained discrimination through complementary distributional regularization and perturbation-based optimization.

Specifically, as shown in \cref{fig:framework}, CIPM builds on the domain-invariant embeddings produced by CCIM. The environment embeddings are aggregated as:
\begin{align}
	\bm{z}_i=\sum_{e=1}^{E}\alpha_i^{(e)}\bm{h}_i^{(e)},
\end{align}
which serves as the background-purified representation.
To reduce excessive concentration in the prediction distribution, we introduce an entropy regularization:
\begin{align}
	\mathcal{L}_{\mathrm{split}}
	=
	-\mathbb{E}_{i}
	\left[
	H\left(
	p\left(\cdot \mid \bm{z}_i\right)
	\right)
	\right],
\end{align}
where $H(\cdot)$ denotes the Shannon entropy.
Minimizing $\mathcal{L}_{\mathrm{split}}$ maximizes the prediction entropy, preventing the prediction of an individual sample from becoming overly concentrated on a small number of seen categories.
To explicitly encourage category-agnostic predictions, we further introduce a Kullback-Leibler divergence to a uniform reference distribution:
\begin{align}
\mathcal{L}_{\mathrm{agn}}
=
\mathbb{E}_{i}
\left[
\mathrm{KL}
\left(
\mathcal{U}
\|
p\left(\cdot \mid \bm{z}_i\right)
\right)
\right],
\end{align}
where $\mathcal{U}$ denotes the uniform reference distribution over the $C$ seen categories, and $\mathrm{KL}(\cdot\|\cdot)$ denotes the Kullback-Leibler divergence. 
Minimizing this term encourages the predicted distribution $p(\cdot \mid \bm{z}_i)$ to approach the uniform reference, thereby reducing over-reliance on specific seen categories and promoting more balanced and generalized, category-agnostic representations.

It is important to note that CIPM does not aim to remove category-discriminative semantic information. Instead, it suppresses category-specific correlations that are strongly coupled with the observed training categories but may not transfer to unseen categories. To preserve discriminability, a Gaussian perturbation is introduced: 
\begin{align} 
\tilde{\bm{z}}_i=\bm{z}_i+\bm{\epsilon}_i,\quad \bm{\epsilon}_i\sim\mathcal{N}(0,\sigma^2\bm I). 
\end{align} 
The perturbation-based objective is: 
\begin{align} 
\mathcal{L}_{\mathrm{spec}} = \mathbb{E}_i \left[ \ell_{\mathrm{CE}} \left( \mathrm{Proxy}(\tilde{\bm z}_i),y_i \right) \right]. 
\end{align} 
By requiring the perturbed embedding to retain the correct category prediction, $\mathcal{L}_{\mathrm{spec}}$ preserves stable fine-grained semantic cues and local proxy margins under feature variations. It counterbalances category-agnostic regularization and prevents invariance from being achieved by removing discriminative information.
The final CIPM objective is:
\begin{align}
\label{eq:cipm}
	\mathcal{L}_{\mathrm{CIPM}}
	=
	\lambda_{\mathrm{spec}}\mathcal{L}_{\mathrm{spec}}
	+\lambda_{\mathrm{agn}}\mathcal{L}_{\mathrm{agn}}
	+\lambda_{\mathrm{split}}\mathcal{L}_{\mathrm{split}}.
\end{align}
where $\mathcal{L}_{\mathrm{split}}$ maximizes prediction entropy to reduce excessive confidence in the most probable category and prevent instance-level predictions from becoming overly concentrated, while $\mathcal{L}_{\mathrm{agn}}$ explicitly encourages the entire prediction distribution to approach the uniform reference. Although both regularizers reduce excessive dependence on specific seen categories, they have different functional forms and optimization effects. Together with $\mathcal{L}_{\mathrm{spec}}$, which preserves fine-grained discrimination and local proxy margins, their complementary optimization enables CIPM to improve category invariance without collapsing inter-class structures or weakening the separation from nearby negative proxies.
CIPM produces the final embedding $\bm z_i$ that is robust to style, background, and category-specific non-causal factors.

\subsection{Overall Procedure for {ICPCI}}
\label{sec: overall}

By integrating the three progressive modules, the overall training objective of ICPCI is: 
\begin{align} 
\label{eq:icpci} 
\mathcal{L}_{\mathrm{ICPCI}} = \lambda_{\mathrm{DCIM}}\mathcal{L}_{\mathrm{DCIM}} + \lambda_{\mathrm{CCIM}}\mathcal{L}_{\mathrm{CCIM}} + \lambda_{\mathrm{CIPM}}\mathcal{L}_{\mathrm{CIPM}}.
\end{align} 
DCIM and CCIM mitigate domain-related variations associated with $S_s$ and $S_b$, while CIPM alleviates category-related bias associated with $S_c$. Through this progressive intervention-inspired process, ICPCI learns a metric robust to both domain and category shifts.

\subsection{Discussion of the Progressive Intervention Order}
\label{sec: order}

The order of DCIM, CCIM, and CIPM follows a progressive representation refinement strategy rather than a strict causal hierarchy among $S_s$, $S_b$, and $S_c$. Domain intervention is performed before category intervention because distinguishing transferable semantic cues from seen-category-specific correlations requires a stable, domain-robust representation. In the DIP, DCIM first suppresses style variations that broadly affect visual appearance and feature statistics, while CCIM subsequently reduces background confounding on the style-purified representation. Finally, in the CIP, CIPM reduces dependence on seen-category-specific correlations in the resulting domain-robust embedding while preserving discriminative semantics. Therefore, this order reflects the dependency among successive representation refinement stages rather than an absolute causal priority among the three factors.

\begin{table*}[!t]
	\centering
	\caption{\textbf{Performance Comparison on \textsc{CUB-200-2011 Ext.} and \textsc{Cars196 Ext.}.} DML and SDG-DML methods are compared under R$\to$O and R$\to$W using ResNet-50 and BN-Inception. Best and second-best results are highlighted in \textcolor{pi3det_red}{\hlred{red}} and \textcolor{pi3det_blue}{\hlblue{blue}}, respectively.}
	\setlength{\tabcolsep}{3.5pt}
	\begin{tabular}{l|l|cccc|cccc|cccc|cccc}
	\toprule[1.1pt]
	\multirow{3}[4]{*}{\rotatebox{90}{Backbone}} & \multirow{3}[4]{*}{Method}
	& \multicolumn{8}{c|}{\textsc{CUB-200-2011 Ext.}}
	& \multicolumn{8}{c}{\textsc{Cars196 Ext.}} \\
	\cmidrule(lr){3-10}
	\cmidrule(lr){11-18}

	& & \multicolumn{4}{c|}{R$\to$O}
	& \multicolumn{4}{c|}{R$\to$W}
	& \multicolumn{4}{c|}{R$\to$O}
	& \multicolumn{4}{c}{R$\to$W} \\

	\cmidrule(lr){3-6}
	\cmidrule(lr){7-10}
	\cmidrule(lr){11-14}
	\cmidrule(lr){15-18}

	& & R@1 & R@2 & RP & mAP
	& R@1 & R@2 & RP & mAP
	& R@1 & R@2 & RP & mAP
	& R@1 & R@2 & RP & mAP \\
	\midrule

	\multirow{12}[2]{*}{\rotatebox{90}{ResNet-50}}
	& SupCon~\cite{khosla2020supervised} \scriptsize{[NeurIPS'20]}
	& 21.57 & 31.23 & 11.25 & 4.79
	& 24.46 & 33.96 & 11.60 & 4.91
	& 16.05 & 23.66 & 5.85 & 1.45
	& 15.41 & 22.79 & 5.16 & 1.23 \\

	& DCOML~\cite{zheng2021deep} \scriptsize{[CVPR'21]}
	& 23.75 & 33.58 & 11.68 & 5.05
	& 25.20 & 35.35 & 11.86 & 5.07
	& 15.63 & 23.29 & 5.69 & 1.42
	& 15.74 & 23.55 & 5.37 & 1.28 \\

	& HIST~\cite{lim2022hypergraph} \scriptsize{[CVPR'22]}
	& 17.51 & 26.65 & 7.98 & 2.77
	& 20.04 & 29.62 & 9.93 & 3.29
	& 15.93 & 22.81 & 5.16 & 1.39
	& 16.03 & 23.33 & 4.92 & 1.31 \\

	& HSE~\cite{yang2023hse} \scriptsize{[ICCV'23]}
	& 19.11 & 28.66 & 9.47 & 3.60
	& 19.14 & 28.75 & 9.44 & 3.59
	& 13.73 & 19.71 & 4.40 & 1.02
	& 14.46 & 20.51 & 4.33 & 1.05 \\

	& IDML~\cite{10239539} \scriptsize{[TPAMI'24]}
	& 17.83 & 26.15 & 8.50 & 2.96
	& 21.73 & 31.43 & 9.68 & 3.60
	& 16.05 & 23.49 & 5.65 & 1.46
	& 16.31 & 23.07 & 5.11 & 1.31 \\

	& AntiCo~\cite{jiang2024anti} \scriptsize{[TMM'24]}
	& 22.52 & 32.63 & 10.75 & 4.44
	& 24.54 & 34.25 & 11.27 & 4.76
	& 19.37 & 27.55 & 6.56 & 2.00
	& 18.89 & 26.91 & 5.61 & 1.63 \\

	& DADA~\cite{ren2024towards} \scriptsize{[AAAI'24]}
	& 19.46 & 28.21 & 8.83 & 3.20
	& 21.83 & 31.03 & 9.78 & 3.69
	& 19.22 & 27.83 & 6.48 & 1.78
	& 18.92 & 27.43 & 5.84 & 1.53 \\

	& PDML~\cite{bhatnagar2025potential} \scriptsize{[CVPR'25]}
	& 20.39 & 30.03 & 9.19 & 3.15
	& 25.00 & 35.01 & 10.71 & 4.04
	& 17.34 & 25.21 & 5.63 & 1.33
	& 16.19 & 23.85 & 5.17 & 1.14 \\

	& DDML~\cite{park2025deep} \scriptsize{[AAAI'25]}
	& 18.80 & 27.14 & 8.70 & 3.06
	& 21.49 & 30.79 & 9.43 & 3.47
	& 15.80 & 23.11 & 5.59 & 1.41
	& 15.64 & 22.78 & 5.16 & 1.31 \\

	\cmidrule(lr){2-18}

	& SEE~\cite{yan2023learning} \scriptsize{[ICCV'23]}
	& \textcolor{pi3det_blue}{\hlblue{25.71}} & \textcolor{pi3det_blue}{\hlblue{35.58}} & 11.67 & 5.09
	& \textcolor{pi3det_blue}{\hlblue{26.89}} & \textcolor{pi3det_blue}{\hlblue{36.48}} & 12.33 & 5.33
	& 15.66 & 22.84 & 5.18 & 1.22
	& 16.16 & 23.92 & 4.88 & 1.13 \\

	& CenterPolar~\cite{yuan2026beyond} \scriptsize{[PR'26]}
	& 24.53 & 33.14 & \textcolor{pi3det_blue}{\hlblue{12.52}} & \textcolor{pi3det_blue}{\hlblue{5.79}}
	& 26.08 & 35.96 & \textcolor{pi3det_blue}{\hlblue{12.85}} & \textcolor{pi3det_blue}{\hlblue{5.84}}
	& \textcolor{pi3det_blue}{\hlblue{20.38}} & \textcolor{pi3det_blue}{\hlblue{29.43}} & \textcolor{pi3det_blue}{\hlblue{7.43}} & \textcolor{pi3det_blue}{\hlblue{2.07}}
	& \textcolor{pi3det_blue}{\hlblue{19.70}} & \textcolor{pi3det_blue}{\hlblue{28.51}} & \textcolor{pi3det_blue}{\hlblue{6.49}} & \textcolor{pi3det_blue}{\hlblue{1.69}} \\

	& ICPCI (Ours)
	& \textcolor{pi3det_red}{\hlred{29.79}} & \textcolor{pi3det_red}{\hlred{40.14}} & \textcolor{pi3det_red}{\hlred{14.49}} & \textcolor{pi3det_red}{\hlred{7.10}}
	& \textcolor{pi3det_red}{\hlred{29.00}} & \textcolor{pi3det_red}{\hlred{39.16}} & \textcolor{pi3det_red}{\hlred{13.46}} & \textcolor{pi3det_red}{\hlred{6.37}}
	& \textcolor{pi3det_red}{\hlred{23.22}} & \textcolor{pi3det_red}{\hlred{34.03}} & \textcolor{pi3det_red}{\hlred{9.66}} & \textcolor{pi3det_red}{\hlred{3.12}}
	& \textcolor{pi3det_red}{\hlred{22.06}} & \textcolor{pi3det_red}{\hlred{32.25}} & \textcolor{pi3det_red}{\hlred{8.29}} & \textcolor{pi3det_red}{\hlred{2.40}} \\
	\midrule

	\multirow{19}[2]{*}{\rotatebox{90}{BN-Inception}}
	& CosFace~\cite{wang2018cosface} \scriptsize{[CVPR'18]}
	& 34.64 & 45.80 & 16.61 & 8.65
	& \textcolor{pi3det_blue}{\hlblue{36.61}} & \textcolor{pi3det_blue}{\hlblue{47.97}} & 16.79 & 8.78
	& 28.40 & 38.72 & 8.12 & 2.78
	& 27.18 & 36.86 & 7.19 & 2.28 \\

	& MS~\cite{wang2019multi} \scriptsize{[CVPR'19]}
	& 29.98 & 40.68 & 14.37 & 6.96
	& 31.97 & 42.34 & 15.34 & 7.58
	& 21.95 & 31.56 & 8.40 & 2.62
	& 21.04 & 30.57 & 7.38 & 2.15 \\

	& Circle~\cite{sun2020circle} \scriptsize{[CVPR'20]}
	& 30.42 & 40.97 & 14.48 & 6.84
	& 31.43 & 42.40 & 15.05 & 7.31
	& 23.06 & 33.30 & 8.75 & 2.77
	& 21.72 & 31.18 & 7.12 & 2.01 \\

	& PA~\cite{kim2020proxy} \scriptsize{[CVPR'20]}
	& 31.09 & 41.75 & 14.46 & 6.93
	& 33.66 & 44.26 & 15.59 & 7.72
	& 25.78 & 36.37 & 7.53 & 2.40
	& 25.00 & 34.21 & 6.79 & 2.10 \\

	& SupCon~\cite{khosla2020supervised} \scriptsize{[NeurIPS'20]}
	& 28.66 & 39.53 & 13.93 & 6.30
	& 31.21 & 42.45 & 15.37 & 7.29
	& 23.86 & 33.92 & 8.37 & 2.58
	& 23.22 & 33.07 & 7.45 & 2.17 \\

	& DCOML~\cite{zheng2021deep} \scriptsize{[CVPR'21]}
	& 16.21 & 24.12 & 8.05 & 2.72
	& 16.75 & 24.14 & 8.11 & 2.76
	& 11.97 & 18.99 & 5.29 & 1.05
	& 11.86 & 18.45 & 4.67 & 0.90 \\

	& DCML~\cite{deng2022deep} \scriptsize{[ICML'22]}
	& \textcolor{pi3det_blue}{\hlblue{34.89}} & \textcolor{pi3det_red}{\hlred{46.27}} & \textcolor{pi3det_blue}{\hlblue{16.81}} & \textcolor{pi3det_blue}{\hlblue{8.84}}
	& 36.31 & 47.40 & \textcolor{pi3det_blue}{\hlblue{17.10}} & \textcolor{pi3det_blue}{\hlblue{9.10}}
	& 29.05 & 38.63 & 8.29 & 2.91
	& 26.23 & 36.26 & 7.24 & 2.31 \\

	& DAS~\cite{liu2022densely} \scriptsize{[ECCV'22]}
	& 27.41 & 38.03 & 13.14 & 5.90
	& 30.71 & 41.58 & 14.41 & 6.71
	& 20.96 & 30.25 & 7.85 & 2.37
	& 21.15 & 30.92 & 7.34 & 2.14 \\

	& HIST~\cite{lim2022hypergraph} \scriptsize{[CVPR'22]}
	& 31.55 & 42.27 & 14.73 & 7.10
	& 33.61 & 45.17 & 15.94 & 7.88
	& 29.57 & 39.87 & 8.97 & 3.03
	& 28.00 & 38.63 & 8.14 & 2.54 \\

	& NPDML~\cite{kirchhof2022non} \scriptsize{[ECCV'22]}
	& 31.89 & 42.39 & 14.89 & 7.34
	& 33.91 & 45.44 & 16.05 & 8.06
	& 27.20 & 37.44 & 7.90 & 2.59
	& 26.50 & 35.78 & 6.99 & 2.18 \\

	& HSE~\cite{yang2023hse} \scriptsize{[ICCV'23]}
	& 31.30 & 42.54 & 14.58 & 6.86
	& 33.49 & 44.99 & 15.58 & 7.58
	& 28.99 & 40.40 & 8.83 & 3.02
	& 28.53 & 38.00 & 7.95 & 2.59 \\

	& IDML~\cite{10239539} \scriptsize{[TPAMI'24]}
	& 34.18 & 45.75 & 15.77 & 7.89
	& 34.08 & 45.90 & 15.78 & 7.84
	& \textcolor{pi3det_red}{\hlred{36.45}} & \textcolor{pi3det_red}{\hlred{47.44}} & \textcolor{pi3det_blue}{\hlblue{10.47}} & \textcolor{pi3det_blue}{\hlblue{4.05}}
	& \textcolor{pi3det_blue}{\hlblue{35.40}} & \textcolor{pi3det_blue}{\hlblue{45.58}} & \textcolor{pi3det_blue}{\hlblue{9.39}} & \textcolor{pi3det_blue}{\hlblue{3.42}} \\

	& AntiCo~\cite{jiang2024anti} \scriptsize{[TMM'24]}
	& 27.06 & 36.90 & 11.91 & 5.23
	& 27.60 & 37.34 & 12.02 & 5.37
	& 26.72 & 37.54 & 8.21 & 2.72
	& 25.65 & 34.73 & 6.89 & 2.12 \\

	& DADA~\cite{ren2024towards} \scriptsize{[AAAI'24]}
	& 32.82 & 43.60 & 14.79 & 7.31
	& 34.30 & 45.53 & 15.43 & 7.74
	& 33.42 & \textcolor{pi3det_blue}{\hlblue{45.68}} & 10.23 & 3.80
	& 33.82 & 44.52 & 9.11 & 3.24 \\

	& PDML~\cite{bhatnagar2025potential} \scriptsize{[CVPR'25]}
	& 19.56 & 28.33 & 9.41 & 3.65
	& 21.37 & 30.62 & 9.63 & 3.73
	& 14.59 & 22.36 & 5.95 & 1.46
	& 14.82 & 21.89 & 5.43 & 1.33 \\

	& DDML~\cite{park2025deep} \scriptsize{[AAAI'25]}
	& 30.22 & 40.85 & 13.80 & 6.53
	& 32.80 & 43.28 & 14.92 & 7.31
	& 28.53 & 38.83 & 8.32 & 2.77
	& 28.02 & 37.65 & 7.76 & 2.52 \\

	\cmidrule(lr){2-18}

	& SEE~\cite{yan2023learning} \scriptsize{[ICCV'23]}
	& 25.02 & 34.22 & 10.52 & 4.31
	& 24.75 & 34.39 & 10.19 & 4.14
	& 28.27 & 38.59 & 8.54 & 3.17
	& 26.10 & 35.21 & 7.46 & 2.60 \\

	& CenterPolar~\cite{yuan2026beyond} \scriptsize{[PR'26]}
	& 27.33 & 37.66 & 13.43 & 6.15
	& 29.09 & 39.70 & 14.06 & 6.54
	& 20.87 & 29.09 & 6.33 & 1.89
	& 20.11 & 28.23 & 5.84 & 1.74 \\

	& ICPCI (Ours)
	& \textcolor{pi3det_red}{\hlred{35.45}} & \textcolor{pi3det_red}{\hlred{46.27}} & \textcolor{pi3det_red}{\hlred{17.43}} & \textcolor{pi3det_red}{\hlred{9.44}}
	& \textcolor{pi3det_red}{\hlred{38.91}} & \textcolor{pi3det_red}{\hlred{50.41}} & \textcolor{pi3det_red}{\hlred{19.47}} & \textcolor{pi3det_red}{\hlred{10.79}}
	& \textcolor{pi3det_blue}{\hlblue{33.94}} & 45.25 & \textcolor{pi3det_red}{\hlred{10.83}} & \textcolor{pi3det_red}{\hlred{4.24}}
	& \textcolor{pi3det_red}{\hlred{35.52}} & \textcolor{pi3det_red}{\hlred{46.39}} & \textcolor{pi3det_red}{\hlred{10.55}} & \textcolor{pi3det_red}{\hlred{4.11}} \\

	\bottomrule[1.1pt]
	\end{tabular}
	\label{tb:cub_results}
\end{table*}

\section{Experimental Results}
\label{sec:experiments}

We first introduce the experimental setup in \S~\ref{sub:set}. Then, we compare our method with state-of-the-art methods in \S~\ref{sub:comp}. We further conduct ablation studies in \S~\ref{sub:abl} and analyze the generalization performance of different methods in \S~\ref{sub:gen_ana}. In \S~\ref{sec:metric}, we provide a metric space analysis to further investigate the effects of our method on the learned embedding space. Qualitative visualization analysis is presented in \S~\ref{sub:vis}, followed by a computational efficiency analysis in \S~\ref{sub:time}.

\subsection{Experimental Setup}
\label{sub:set}

\subsubsection{Datasets and Evaluation Metrics}
We comprehensively evaluate our method on four datasets: \textsc{CUB-200-2011}~\cite{wah2011caltech}, \textsc{Cars196}~\cite{krause20133d}, \textsc{DomainNet}~\cite{peng2019moment}, and \textsc{Office-Home}~\cite{venkateswara2017deep}. These datasets cover fine-grained recognition (\textsc{CUB-200-2011}, \textsc{Cars196}) and multi-domain object recognition (\textsc{DomainNet}, \textsc{Office-Home}), with diverse visual styles, sample scales, and class distributions consistent with the challenging SDG-DML setting. Variations in viewpoint, background, and illumination further increase the generalization difficulty. Since \textsc{CUB-200-2011} and \textsc{Cars196} contain only a single visual style, following~\cite{yan2023learning}, we employ StyleNet~\cite{zou2021stylized} to construct \textsc{CUB-200-2011 Ext.} and \textsc{Cars196 Ext.}. We adopt Recall@$k$, RP, and mAP@R as evaluation metrics, measuring top-$k$ retrieval accuracy, retrieval relevance, and ranking quality, respectively.

\subsubsection{Implementation Details}

All experiments are implemented in PyTorch using BN-Inception pretrained on ImageNet. RMSprop is adopted as the optimizer. During training, images are resized with a short side of 256, randomly scaled within $[0.16,1.0]$ to $227\times227$, followed by random horizontal flipping, tensor conversion, normalization, and RGB-to-BGR transformation. During testing, images are resized to a short side of 256 and center-cropped to $227\times227$ with the same preprocessing. The batch size is set to 64 and the embedding dimension to 512. For \textsc{CUB-200-2011 Ext.}, \textsc{DomainNet}, and \textsc{Office-Home}, training runs for 20 epochs with a learning rate of $2.53\times10^{-3}$, while \textsc{Cars196 Ext.} is trained for 50 epochs with a learning rate of $7.41\times10^{-3}$. The main ICPCI experiments are conducted on a single NVIDIA RTX 2080 Ti GPU with 22 GB of memory, while one or multiple NVIDIA GPUs are used for other experiments, depending on their computational requirements. More detailed settings and analysis are provided in the Appendix.

\begin{table*}[!t]
\centering
\caption{\textbf{Performance Comparison on \textsc{DomainNet}.} DML and SDG-DML methods are compared across five cross-domain settings and their average performance.}
\label{tab:DomainNet_results}
\setlength{\tabcolsep}{8pt}

\begin{tabular}{l|cccc|cccc|cccc}
\toprule[1.1pt]
\multirow{2}[2]{*}{Method}
& \multicolumn{4}{c|}{R$\to$P}
& \multicolumn{4}{c|}{R$\to$C}
& \multicolumn{4}{c}{R$\to$S} \\
\cmidrule(lr){2-5}
\cmidrule(lr){6-9}
\cmidrule(lr){10-13}
& R@1 & R@2 & RP & mAP
& R@1 & R@2 & RP & mAP
& R@1 & R@2 & RP & mAP \\
\midrule

Circle~\cite{sun2020circle} {\scriptsize [CVPR'20]}
& 60.86 & 67.91 & 20.57 & 12.11
& 63.03 & 70.82 & 21.27 & 12.74
& 52.27 & 60.09 & 14.96 & 7.68 \\

SupCon~\cite{khosla2020supervised} {\scriptsize [NeurIPS'20]}
& 55.99 & 63.10 & 17.99 & 9.79
& 57.27 & 65.89 & 18.49 & 10.30
& 47.66 & 55.99 & 13.10 & 6.07 \\

DCML~\cite{deng2022deep} {\scriptsize [ICML'22]}
& 63.28 & \textcolor{pi3det_blue}{\hlblue{82.95}} & 21.86 & 13.36
& 64.39 & \textcolor{pi3det_blue}{\hlblue{84.56}} & 21.08 & 12.92
& 52.85 & \textcolor{pi3det_blue}{\hlblue{75.48}} & 14.29 & 7.41 \\

DAS~\cite{liu2022densely} {\scriptsize [ECCV'22]}
& 63.24 & 70.20 & 22.11 & 13.38
& 65.04 & 72.50 & 22.13 & 13.54
& 53.97 & 61.61 & \textcolor{pi3det_blue}{\hlblue{15.31}} & 8.01 \\

HIST~\cite{lim2022hypergraph} {\scriptsize [CVPR'22]}
& 62.19 & 69.21 & 21.06 & 12.45
& 65.10 & 72.71 & 22.36 & 13.65
& 53.99 & 61.69 & \textcolor{pi3det_red}{\hlred{15.58}}
& \textcolor{pi3det_blue}{\hlblue{8.04}} \\

NPDML~\cite{kirchhof2022non} {\scriptsize [ECCV'22]}
& 59.86 & 67.16 & 19.82 & 11.21
& 63.28 & 71.12 & 21.61 & 12.90
& 51.60 & 59.79 & 14.76 & 7.39 \\

HSE~\cite{yang2023hse} {\scriptsize [ICCV'23]}
& \textcolor{pi3det_blue}{\hlblue{63.98}}
& 70.96
& \textcolor{pi3det_blue}{\hlblue{22.96}}
& \textcolor{pi3det_blue}{\hlblue{14.05}}
& 65.02
& 73.25
& \textcolor{pi3det_red}{\hlred{22.69}}
& \textcolor{pi3det_blue}{\hlblue{13.94}}
& 53.93 & 61.79 & 15.28 & 7.91 \\

IDML~\cite{10239539} {\scriptsize [TPAMI'24]}
& 63.97 & 70.99 & 21.22 & 12.54
& \textcolor{pi3det_blue}{\hlblue{66.05}}
& 73.53 & 22.09 & 13.71
& \textcolor{pi3det_red}{\hlred{54.90}}
& 62.41 & 14.90 & 7.74 \\

AntiCo~\cite{jiang2024anti} {\scriptsize [TMM'24]}
& 59.27 & 66.91 & 18.28 & 9.90
& 61.83 & 69.84 & 18.74 & 10.69
& 51.28 & 58.97 & 12.76 & 6.06 \\

DADA~\cite{ren2024towards} {\scriptsize [AAAI'24]}
& 60.99 & 68.22 & 19.13 & 10.70
& 63.37 & 72.06 & 20.84 & 12.44
& 52.67 & 60.46 & 13.97 & 6.93 \\

PDML~\cite{bhatnagar2025potential} {\scriptsize [CVPR'25]}
& 52.10 & 60.23 & 13.57 & 5.94
& 55.40 & 64.98 & 15.30 & 7.63
& 45.32 & 53.35 & 9.96 & 4.00 \\

DDML~\cite{park2025deep} {\scriptsize [AAAI'25]}
& 61.78 & 68.51 & 17.01 & 9.81
& 63.23 & 70.36 & 16.69 & 10.32
& 52.96 & 60.33 & 12.64 & 6.39 \\

\midrule

SEE~\cite{yan2023learning} {\scriptsize [ICCV'23]}
& 47.95 & 55.39 & 12.04 & 9.09
& 48.94 & 57.56 & 12.19 & 8.96
& 40.45 & 48.30 & 7.68 & 4.94 \\

CenterPolar~\cite{yuan2026beyond} {\scriptsize [PR'26]}
& 63.31 & 70.29 & 20.89 & 12.37
& 63.90 & 71.34 & 20.74 & 12.46
& 52.35 & 60.09 & 14.03 & 7.05 \\

ICPCI (Ours)
& \textcolor{pi3det_red}{\hlred{65.09}}
& \textcolor{pi3det_red}{\hlred{83.98}}
& \textcolor{pi3det_red}{\hlred{23.03}}
& \textcolor{pi3det_red}{\hlred{14.44}}
& \textcolor{pi3det_red}{\hlred{66.88}}
& \textcolor{pi3det_red}{\hlred{86.18}}
& \textcolor{pi3det_blue}{\hlblue{22.40}}
& \textcolor{pi3det_red}{\hlred{14.14}}
& \textcolor{pi3det_blue}{\hlblue{54.59}}
& \textcolor{pi3det_red}{\hlred{76.94}}
& 15.20
& \textcolor{pi3det_red}{\hlred{8.13}} \\

\midrule[1.1pt]

\multirow{2}[2]{*}{Method}
& \multicolumn{4}{c|}{R$\to$Q}
& \multicolumn{4}{c|}{R$\to$I}
& \multicolumn{4}{c}{Average} \\
\cmidrule(lr){2-5}
\cmidrule(lr){6-9}
\cmidrule(lr){10-13}
& R@1 & R@2 & RP & mAP
& R@1 & R@2 & RP & mAP
& R@1 & R@2 & RP & mAP \\
\midrule

Circle~\cite{sun2020circle} {\scriptsize [CVPR'20]}
& 45.33 & 57.19 & 14.53 & 10.27
& 30.11 & 36.99 & 6.87 & 2.68
& 50.32 & 58.60 & 15.64 & 9.10 \\

SupCon~\cite{khosla2020supervised} {\scriptsize [NeurIPS'20]}
& 39.84 & 51.72 & 11.53 & 7.65
& 26.82 & 33.52 & 6.37 & 2.19
& 45.52 & 54.04 & 13.50 & 7.20 \\

DCML~\cite{deng2022deep} {\scriptsize [ICML'22]}
& 45.38 & 57.28 & 13.84 & 9.63
& 30.45 & \textcolor{pi3det_blue}{\hlblue{52.79}} & 6.40 & 2.69
& 51.27 & \textcolor{pi3det_blue}{\hlblue{70.61}} & 15.49 & 9.20 \\

DAS~\cite{liu2022densely} {\scriptsize [ECCV'22]}
& 45.60 & 57.37 & 14.21 & 10.14
& 31.05 & 37.66 & 7.02 & 2.89
& 51.78 & 59.87 & 16.16 & 9.59 \\

HIST~\cite{lim2022hypergraph} {\scriptsize [CVPR'22]}
& 46.44 & 58.41 & 14.89 & 10.73
& 31.01 & 37.65
& \textcolor{pi3det_red}{\hlred{7.14}}
& 2.89
& 51.75 & 59.93 & 16.21 & 9.55 \\

NPDML~\cite{kirchhof2022non} {\scriptsize [ECCV'22]}
& 45.02 & 57.08 & 14.17 & 9.97
& 29.68 & 36.43
& \textcolor{pi3det_blue}{\hlblue{7.08}}
& 2.76
& 48.89 & 58.32 & 15.49 & 8.85 \\

HSE~\cite{yang2023hse} {\scriptsize [ICCV'23]}
& 46.15 & 58.18 & 14.31 & 10.05
& 30.26 & 36.81 & 6.96 & 2.73
& 51.87 & 60.20
& \textcolor{pi3det_blue}{\hlblue{16.44}}
& \textcolor{pi3det_blue}{\hlblue{9.74}} \\

IDML~\cite{10239539} {\scriptsize [TPAMI'24]}
& \textcolor{pi3det_red}{\hlred{49.59}}
& \textcolor{pi3det_red}{\hlred{61.59}}
& \textcolor{pi3det_blue}{\hlblue{16.29}}
& \textcolor{pi3det_blue}{\hlblue{11.92}}
& \textcolor{pi3det_red}{\hlred{31.76}}
& 38.47 & 6.95 & 2.81
& \textcolor{pi3det_blue}{\hlblue{53.25}}
& 61.40 & 16.29
& \textcolor{pi3det_blue}{\hlblue{9.74}} \\

AntiCo~\cite{jiang2024anti} {\scriptsize [TMM'24]}
& 48.67 & 60.43 & 14.81 & 10.48
& 28.79 & 35.41 & 6.03 & 2.08
& 49.97 & 58.31 & 14.12 & 7.84 \\

DADA~\cite{ren2024towards} {\scriptsize [AAAI'24]}
& 48.74 & 60.80 & 15.78 & 11.47
& 30.15 & 36.57 & 6.43 & 2.47
& 51.18 & 59.62 & 15.23 & 8.80 \\

PDML~\cite{bhatnagar2025potential} {\scriptsize [CVPR'25]}
& 45.33 & 57.50 & 13.90 & 9.60
& 24.14 & 30.32 & 4.63 & 1.33
& 44.56 & 53.28 & 11.47 & 5.70 \\

DDML~\cite{park2025deep} {\scriptsize [AAAI'25]}
& 48.87 & 60.56 & 14.52 & 10.08
& 29.52 & 35.92 & 5.82 & 2.28
& 51.27 & 59.14 & 13.34 & 7.78 \\

\midrule

SEE~\cite{yan2023learning} {\scriptsize [ICCV'23]}
& 41.98 & 53.83 & 11.64 & 7.54
& 23.34 & 29.58 & 4.41
& \textcolor{pi3det_blue}{\hlblue{2.93}}
& 40.53 & 48.93 & 9.59 & 6.69 \\

CenterPolar~\cite{yuan2026beyond} {\scriptsize [PR'26]}
& 45.13 & 57.10 & 14.07 & 6.12
& 31.04 & 37.38 & 6.53 & 2.61
& 51.15 & 59.24 & 15.25 & 8.12 \\

ICPCI (Ours)
& \textcolor{pi3det_blue}{\hlblue{48.96}}
& \textcolor{pi3det_blue}{\hlblue{61.00}}
& \textcolor{pi3det_red}{\hlred{16.30}}
& \textcolor{pi3det_red}{\hlred{11.95}}
& \textcolor{pi3det_blue}{\hlblue{31.67}}
& \textcolor{pi3det_red}{\hlred{53.53}}
& 6.86
& \textcolor{pi3det_red}{\hlred{3.00}}
& \textcolor{pi3det_red}{\hlred{53.44}}
& \textcolor{pi3det_red}{\hlred{72.33}}
& \textcolor{pi3det_red}{\hlred{16.76}}
& \textcolor{pi3det_red}{\hlred{10.33}} \\

\bottomrule[1.1pt]
\end{tabular}
\end{table*}

\subsection{Comparison with State-of-the-Art Methods}
\label{sub:comp}

We compare ICPCI with representative DML and SDG-DML methods, including conventional metric learning approaches such as CosFace~\cite{wang2018cosface}, MS~\cite{wang2019multi}, Circle~\cite{sun2020circle}, PA~\cite{kim2020proxy}, and SupCon~\cite{khosla2020supervised}; advanced DML methods including DCOML~\cite{zheng2021deep}, DCML~\cite{deng2022deep}, DAS~\cite{liu2022densely}, HIST~\cite{lim2022hypergraph}, NPDML~\cite{kirchhof2022non}, HSE~\cite{yang2023hse}, IDML~\cite{10239539}, AntiCo~\cite{jiang2024anti}, DADA~\cite{ren2024towards}, PDML~\cite{bhatnagar2025potential}, and DDML~\cite{park2025deep}; and SDG-DML methods including SEE~\cite{yan2023learning} and CenterPolar~\cite{yuan2026beyond}.

\subsubsection{\textsc{CUB-200-2011 Ext.}}

As shown in \cref{tb:cub_results}, ICPCI achieves the best performance across all metrics with the BN-Inception backbone. On the Oil-painting domain, ICPCI achieves 35.45\% R@1 and 9.44\% mAP, improving mAP by 3.29\% over CenterPolar~\cite{yuan2026beyond}. On the Water-painting domain, ICPCI reaches 38.91\% R@1 and 10.79\% mAP, improving R@1 by 14.16\% over SEE~\cite{yan2023learning}. These results indicate that ICPCI suppresses style-related variations while preserving fine-grained semantic structures under domain shifts. Although DML methods such as DCML~\cite{deng2022deep} and CosFace~\cite{wang2018cosface} achieve competitive performance, they remain more sensitive to style variations. Under the ResNet-50 backbone, ICPCI retains its advantage, indicating that the learned invariant representations are not specific to a single architecture.

\subsubsection{\textsc{Cars196 Ext.}}

As shown in \cref{tb:cub_results}, ICPCI achieves the best RP and mAP performance on both domains. On the Oil-painting domain, ICPCI improves mAP by 2.35\% over CenterPolar~\cite{yuan2026beyond}. On the Water-painting domain, ICPCI outperforms all competing methods across all metrics, achieving 35.52\% R@1 and 4.11\% mAP. Although IDML~\cite{10239539} achieves slightly higher R@1 in some settings, ICPCI provides more balanced improvements across retrieval metrics, indicating better preservation of the overall ranking structure. Under ResNet-50, ICPCI continues to outperform existing SDG-DML methods, supporting its robustness across architectures and domain variations.

\subsubsection{\textsc{DomainNet}}

On the large-scale \textsc{DomainNet} (see \cref{tab:DomainNet_results}), ICPCI achieves the best average performance across all evaluation metrics, obtaining 53.44\% R@1, 72.33\% R@2, 16.76\% RP, and 10.33\% mAP. The improvements are consistent across diverse domains. For example, on Painting, ICPCI improves R@1 by 17.14\% over SEE~\cite{yan2023learning}, while achieving the best R@1 and mAP on Clipart. On Sketch and Quickdraw, ICPCI obtains the highest mAP, and it also achieves the best mAP on the challenging Infograph domain. These results indicate that ICPCI captures transferable cues across heterogeneous domains while reducing sensitivity to domain-specific variations.

\begin{table*}[!t]
	\centering
	\caption{\textbf{Performance Comparison on \textsc{Office-Home}.}
	DML and SDG-DML methods are compared under three cross-domain settings and their average performance.}
	\setlength{\tabcolsep}{4pt}
	\begin{tabular}{l|cccc|cccc|cccc|cccc}
	\toprule[1.1pt]

	\multirow{2}[2]{*}{Method}
	& \multicolumn{4}{c|}{R$\to$A}
	& \multicolumn{4}{c|}{R$\to$C}
	& \multicolumn{4}{c|}{R$\to$P}
	& \multicolumn{4}{c}{Average} \\

	\cmidrule(lr){2-5}
	\cmidrule(lr){6-9}
	\cmidrule(lr){10-13}
	\cmidrule(lr){14-17}

	& R@1 & R@2 & RP & mAP
	& R@1 & R@2 & RP & mAP
	& R@1 & R@2 & RP & mAP
	& R@1 & R@2 & RP & mAP \\
	\midrule

	Circle~\cite{sun2020circle} \scriptsize{[CVPR'20]}
	& 56.95 & 67.02 & 26.24 & 17.08
	& 74.89 & 80.46 & 23.72 & 14.71
	& 89.88 & 92.34 & 45.97 & 37.75
	& 73.91 & 79.94 & 31.98 & 23.18 \\

	SupCon~\cite{khosla2020supervised} \scriptsize{[NeurIPS'20]}
	& 60.45 & 69.67 & 29.76 & 20.12
	& 76.86 & 82.47 & 26.24 & 16.82
	& 90.89 & 93.54 & 50.74 & 42.70
	& 76.07 & 81.89 & 35.58 & 26.55 \\

	DAS~\cite{liu2022densely} \scriptsize{[ECCV'22]}
	& 63.10 & 71.90 & 30.55 & 20.94
	& 77.70 & 82.84 & 27.19 & 17.51
	& 91.37 & 93.78 & 51.58 & 43.52
	& 77.39 & 82.84 & 36.44 & 27.32 \\

	HIST~\cite{lim2022hypergraph} \scriptsize{[CVPR'22]}
	& \textcolor{pi3det_blue}{\hlblue{65.22}}
	& \textcolor{pi3det_red}{\hlred{75.82}}
	& \textcolor{pi3det_blue}{\hlblue{31.31}}
	& \textcolor{pi3det_blue}{\hlblue{21.84}}
	& 78.31 & 82.75
	& \textcolor{pi3det_blue}{\hlblue{28.27}}
	& \textcolor{pi3det_red}{\hlred{18.81}}
	& 91.66 & 93.73 & 52.06 & 44.20
	& \textcolor{pi3det_blue}{\hlblue{78.40}}
	& \textcolor{pi3det_red}{\hlred{84.10}}
	& \textcolor{pi3det_blue}{\hlblue{37.21}}
	& \textcolor{pi3det_blue}{\hlblue{28.28}} \\

	HSE~\cite{yang2023hse} \scriptsize{[ICCV'23]}
	& 62.25 & 71.47 & 30.31 & 20.57
	& \textcolor{pi3det_blue}{\hlblue{78.31}}
	& 83.08 & 26.74 & 17.19
	& \textcolor{pi3det_blue}{\hlblue{91.66}}
	& \textcolor{pi3det_blue}{\hlblue{94.36}}
	& \textcolor{pi3det_blue}{\hlblue{52.38}}
	& \textcolor{pi3det_blue}{\hlblue{44.34}}
	& 77.41 & 82.97 & 36.48 & 27.37 \\

	IDML~\cite{10239539} \scriptsize{[TPAMI'24]}
	& 63.94 & 72.32 & 29.97 & 20.31
	& 77.89 & 83.03 & 27.17 & 17.65
	& \textcolor{pi3det_red}{\hlred{91.86}}
	& \textcolor{pi3det_red}{\hlred{94.70}}
	& 50.86 & 42.74
	& 77.90 & 83.35 & 36.00 & 26.90 \\

	AntiCo~\cite{jiang2024anti} \scriptsize{[TMM'24]}
	& 59.28 & 68.40 & 27.66 & 17.90
	& 74.38 & 80.41 & 23.36 & 14.57
	& 89.98 & 93.11 & 47.01 & 38.72
	& 74.55 & 80.64 & 32.67 & 23.73 \\

	DADA~\cite{ren2024towards} \scriptsize{[AAAI'24]}
	& 63.41 & 72.96 & 30.93 & 21.14
	& 78.21 & \textcolor{pi3det_blue}{\hlblue{83.08}} & 27.15 & 17.66
	& 91.33 & 93.54 & 50.74 & 42.79
	& 77.65 & 83.19 & 36.27 & 27.20 \\

	PDML~\cite{bhatnagar2025potential} \scriptsize{[CVPR'25]}
	& 32.24 & 41.89 & 12.06 & 4.92
	& 56.76 & 63.58 & 12.65 & 5.57
	& 72.05 & 79.13 & 24.95 & 15.78
	& 53.68 & 61.53 & 16.55 & 8.76 \\

	DDML~\cite{park2025deep} \scriptsize{[AAAI'25]}
	& 57.48 & 64.90 & 21.87 & 13.27
	& 72.04 & 77.28 & 18.70 & 11.11
	& 90.02 & 92.24 & 41.18 & 32.50
	& 73.18 & 78.14 & 27.25 & 18.96 \\

	\midrule

	SEE~\cite{yan2023learning} \scriptsize{[ICCV'23]}
	& 47.93 & 57.79 & 20.63 & 11.52
	& 66.71 & 73.54 & 19.17 & 9.95
	& 85.83 & 89.69 & 39.64 & 30.09
	& 66.82 & 73.67 & 26.48 & 17.19 \\

	CenterPolar~\cite{yuan2026beyond} \scriptsize{[PR'26]}
	& 61.40 & 70.20 & 29.09 & 19.20
	& 76.02 & 81.86 & 25.93 & 16.46
	& 91.42 & 94.02 & 49.58 & 41.58
	& 76.28 & 82.03 & 34.87 & 25.75 \\

	ICPCI (Ours)
	& \textcolor{pi3det_red}{\hlred{65.75}}
	& \textcolor{pi3det_blue}{\hlblue{73.81}}
	& \textcolor{pi3det_red}{\hlred{32.06}}
	& \textcolor{pi3det_red}{\hlred{22.33}}
	& \textcolor{pi3det_red}{\hlred{78.68}}
	& \textcolor{pi3det_red}{\hlred{83.40}}
	& \textcolor{pi3det_red}{\hlred{28.28}}
	& \textcolor{pi3det_blue}{\hlblue{18.59}}
	& 91.52
	& 93.78
	& \textcolor{pi3det_red}{\hlred{52.71}}
	& \textcolor{pi3det_red}{\hlred{45.04}}
	& \textcolor{pi3det_red}{\hlred{78.65}}
	& \textcolor{pi3det_blue}{\hlblue{83.66}}
	& \textcolor{pi3det_red}{\hlred{37.68}}
	& \textcolor{pi3det_red}{\hlred{28.65}} \\

	\bottomrule[1.1pt]
	\end{tabular}
	\label{tab:office}
\end{table*}

\begin{table}[!t]
	\centering
	\caption{\textbf{Ablation Study of Domain and Category Intervention Phases.}
	Results on \textsc{CUB-200-2011 Ext.}, \textsc{Cars196 Ext.}, and \textsc{DomainNet}.}
	\setlength{\tabcolsep}{3.5pt}
	\renewcommand{\arraystretch}{1.1}
	\begin{tabular}{l|cc|cccc|cccc}
	\toprule[1.1pt]

	& \multicolumn{2}{c|}{Phase}
	& \multicolumn{4}{c|}{R$\to$O}
	& \multicolumn{4}{c}{R$\to$W} \\

	\cmidrule(lr){2-3}
	\cmidrule(lr){4-7}
	\cmidrule(lr){8-11}

	& DIP & CIP
	& R@1 & R@2 & RP & mAP
	& R@1 & R@2 & RP & mAP \\
	\midrule

	\multirow{4}{*}{\rotatebox{90}{\scriptsize{\textsc{CUB-Ext.}}}}
	& $\Circle$ & $\Circle$
	& 19.58 & 28.98 & 8.83 & 3.05
	& 22.18 & 32.11 & 9.80 & 3.55 \\

	& $\Circle$ & $\CIRCLE$
	& 33.17 & 43.60 & 15.97 & 8.31
	& 35.75 & 47.23 & 16.54 & 8.79 \\

	& $\CIRCLE$ & $\Circle$
	& 32.93 & 43.62 & 15.77 & 8.24
	& 34.32 & 44.65 & 16.33 & 8.40 \\

	& $\CIRCLE$ & $\CIRCLE$
	& \textcolor{pi3det_red}{\hlred{35.45}}
	& \textcolor{pi3det_red}{\hlred{46.27}}
	& \textcolor{pi3det_red}{\hlred{17.43}}
	& \textcolor{pi3det_red}{\hlred{9.44}}
	& \textcolor{pi3det_red}{\hlred{38.91}}
	& \textcolor{pi3det_red}{\hlred{50.41}}
	& \textcolor{pi3det_red}{\hlred{19.47}}
	& \textcolor{pi3det_red}{\hlred{10.79}} \\

	\midrule

	\multirow{4}{*}{\rotatebox{90}{\scriptsize{\textsc{Cars-Ext.}}}}
	& $\Circle$ & $\Circle$
	& 15.78 & 22.88 & 4.55 & 1.14
	& 15.36 & 22.65 & 4.65 & 1.10 \\

	& $\Circle$ & $\CIRCLE$
	& 28.09 & 38.94 & 8.88 & 3.23
	& 26.41 & 35.79 & 7.60 & 2.50 \\

	& $\CIRCLE$ & $\Circle$
	& 32.19 & 42.79 & 9.95 & 3.82
	& 32.73 & 43.32 & 9.74 & 3.75 \\

	& $\CIRCLE$ & $\CIRCLE$
	& \textcolor{pi3det_red}{\hlred{33.94}}
	& \textcolor{pi3det_red}{\hlred{45.25}}
	& \textcolor{pi3det_red}{\hlred{10.83}}
	& \textcolor{pi3det_red}{\hlred{4.24}}
	& \textcolor{pi3det_red}{\hlred{35.52}}
	& \textcolor{pi3det_red}{\hlred{46.39}}
	& \textcolor{pi3det_red}{\hlred{10.55}}
	& \textcolor{pi3det_red}{\hlred{4.11}} \\

	\midrule

	& \multicolumn{2}{c|}{Phase}
	& \multicolumn{4}{c|}{R$\to$C}
	& \multicolumn{4}{c}{R$\to$I} \\

	\cmidrule(lr){2-3}
	\cmidrule(lr){4-7}
	\cmidrule(lr){8-11}

	& DIP & CIP
	& R@1 & R@2 & RP & mAP
	& R@1 & R@2 & RP & mAP \\
	\midrule

	\multirow{4}{*}{\rotatebox{90}{\scriptsize{\textsc{DomainNet}}}}
	& $\Circle$ & $\Circle$
	& 57.00 & 80.38 & 15.14 & 8.35
	& 27.76 & 49.91 & 5.05 & 1.95 \\

	& $\Circle$ & $\CIRCLE$
	& 65.80 & 85.43 & 21.33 & 13.20
	& 31.15 & 53.39 & 6.64 & 2.86 \\

	& $\CIRCLE$ & $\Circle$
	& 65.81 & 85.58 & 21.80 & 13.61
	& 30.73 & 52.82 & 6.75 & 2.90 \\

	& $\CIRCLE$ & $\CIRCLE$
	& \textcolor{pi3det_red}{\hlred{66.88}}
	& \textcolor{pi3det_red}{\hlred{86.18}}
	& \textcolor{pi3det_red}{\hlred{22.40}}
	& \textcolor{pi3det_red}{\hlred{14.14}}
	& \textcolor{pi3det_red}{\hlred{31.67}}
	& \textcolor{pi3det_red}{\hlred{53.53}}
	& \textcolor{pi3det_red}{\hlred{6.86}}
	& \textcolor{pi3det_red}{\hlred{3.00}} \\

	\bottomrule[1.1pt]
	\end{tabular}
	\label{tab:abl1}
\end{table}

\subsubsection{\textsc{Office-Home}}

As shown in \cref{tab:office}, ICPCI achieves the best average R@1, RP, and mAP, reaching 78.65\%, 37.68\%, and 28.65\%, respectively. Compared with SEE~\cite{yan2023learning}, ICPCI improves mAP by 11.46\%. The improvements are consistent across all domains, with particularly notable gains on Art and Clipart. Although some DML methods, such as HIST~\cite{lim2022hypergraph} and IDML~\cite{10239539}, achieve competitive results on individual domains, their performance varies more substantially across domain conditions. Overall, the results indicate that jointly reducing domain- and category-specific variations yields more stable and transferable metric representations.

The relative gains of ICPCI vary with dataset granularity and the types of variations addressed by its modules. On fine-grained datasets such as \textsc{CUB-200-2011 Ext.} and \textsc{Cars196 Ext.}, the challenge is subtle inter-class differences, which are not the primary target of ICPCI. CenterPolar directly expands class-centric distributions while preserving discriminative class structures, making it well suited to the category similarity and domain shifts in these datasets. In comparison, ICPCI mainly suppresses domain- and category-specific variations rather than explicitly enlarging margins between similar categories. Moreover, the background and contextual shifts targeted by its domain intervention modules are less prominent in these synthetic domains, resulting in limited gains over CenterPolar. In contrast, \textsc{DomainNet} and \textsc{Office-Home} exhibit larger semantic gaps and stronger style and background shifts, under which ICPCI yields greater improvements.

\begin{table}[!t]
	\centering
	\caption{\textbf{Ablation Study of DCIM and CCIM in the DIP.}
	Results on \textsc{CUB-200-2011 Ext.} and \textsc{Cars196 Ext.} under R$\to$O and R$\to$W.}
	\setlength{\tabcolsep}{2.5pt}
	\renewcommand{\arraystretch}{1.1}
	\begin{tabular}{l|cc|cccc|cccc}
	\toprule[1.1pt]

	& \multicolumn{2}{c|}{Module}
	& \multicolumn{4}{c|}{R$\to$O}
	& \multicolumn{4}{c}{R$\to$W} \\

	\cmidrule(lr){2-3}
	\cmidrule(lr){4-7}
	\cmidrule(lr){8-11}

	& DCIM & CCIM
	& R@1 & R@2 & RP & mAP
	& R@1 & R@2 & RP & mAP \\
	\midrule

	\multirow{4}{*}{\rotatebox{90}{\scriptsize{\textsc{CUB-Ext.}}}}
	& $\Circle$ & $\Circle$
	& 33.17 & 43.60 & 15.97 & 8.31
	& 35.75 & 47.23 & 16.54 & 8.79 \\

	& $\CIRCLE$ & $\Circle$
	& 24.11 & 33.44 & 10.86 & 4.80
	& 26.54 & 37.12 & 12.13 & 5.48 \\

	& $\Circle$ & $\CIRCLE$
	& 35.31 & \textcolor{pi3det_red}{\hlred{47.15}} & 16.95 & 8.82
	& 37.20 & 48.21 & 17.86 & 9.66 \\

	& $\CIRCLE$ & $\CIRCLE$
	& \textcolor{pi3det_red}{\hlred{35.45}}
	& 46.27
	& \textcolor{pi3det_red}{\hlred{17.43}}
	& \textcolor{pi3det_red}{\hlred{9.44}}
	& \textcolor{pi3det_red}{\hlred{38.91}}
	& \textcolor{pi3det_red}{\hlred{50.41}}
	& \textcolor{pi3det_red}{\hlred{19.47}}
	& \textcolor{pi3det_red}{\hlred{10.79}} \\

	\midrule

	\multirow{4}{*}{\rotatebox{90}{\scriptsize{\textsc{Cars-Ext.}}}}
	& $\Circle$ & $\Circle$
	& 28.09 & 38.94 & 8.88 & 3.23
	& 26.41 & 35.79 & 7.60 & 2.50 \\

	& $\CIRCLE$ & $\Circle$
	& 21.84 & 31.30 & 7.02 & 2.05
	& 20.21 & 28.86 & 6.24 & 1.61 \\

	& $\Circle$ & $\CIRCLE$
	& 29.42 & 40.29 & 9.07 & 3.17
	& 28.67 & 38.64 & 8.49 & 2.89 \\

	& $\CIRCLE$ & $\CIRCLE$
	& \textcolor{pi3det_red}{\hlred{33.94}}
	& \textcolor{pi3det_red}{\hlred{45.25}}
	& \textcolor{pi3det_red}{\hlred{10.83}}
	& \textcolor{pi3det_red}{\hlred{4.24}}
	& \textcolor{pi3det_red}{\hlred{35.52}}
	& \textcolor{pi3det_red}{\hlred{46.39}}
	& \textcolor{pi3det_red}{\hlred{10.55}}
	& \textcolor{pi3det_red}{\hlred{4.11}} \\

	\bottomrule[1.1pt]
	\end{tabular}
	\label{tab:abl2}
\end{table}

\begin{table*}[!t]
	\centering
	\caption{\textbf{Effect of the Number of Background-Perturbed Environments ($E$).} Results on \textsc{CUB-200-2011 Ext.} (R$\to$W), \textsc{Cars196 Ext.} (R$\to$W), \textsc{DomainNet} (R$\to$C), and \textsc{Office-Home} (R$\to$P).} 
	\begin{tabular}{c|cccc|cccc|cccc|cccc}
	\toprule[1.1pt]

	\multirow{2}{*}{$E$}
	& \multicolumn{4}{c|}{\textsc{CUB-200-2011 Ext.}}
	& \multicolumn{4}{c|}{\textsc{Cars196 Ext.}}
	& \multicolumn{4}{c|}{\textsc{DomainNet}}
	& \multicolumn{4}{c}{\textsc{Office-Home}} \\

	\cmidrule(lr){2-5}
	\cmidrule(lr){6-9}
	\cmidrule(lr){10-13}
	\cmidrule(lr){14-17}

	& R@1 & R@2 & RP & mAP
	& R@1 & R@2 & RP & mAP
	& R@1 & R@2 & RP & mAP
	& R@1 & R@2 & RP & mAP \\
	\midrule

	2
	& \textcolor{pi3det_red}{\hlred{38.91}}
	& \textcolor{pi3det_red}{\hlred{50.41}}
	& \textcolor{pi3det_red}{\hlred{19.47}}
	& \textcolor{pi3det_red}{\hlred{10.79}}
	& 35.52 & 46.39 & 10.55 & 4.11
	& 66.88 & 86.18 & 22.40 & 14.14
	& 91.52 & 93.78
	& \textcolor{pi3det_red}{\hlred{52.71}}
	& \textcolor{pi3det_red}{\hlred{45.04}} \\

	3
	& 36.85 & 48.46 & 17.91 & 9.74
	& \textcolor{pi3det_red}{\hlred{36.02}}
	& \textcolor{pi3det_red}{\hlred{47.13}}
	& \textcolor{pi3det_red}{\hlred{10.93}}
	& \textcolor{pi3det_red}{\hlred{4.32}}
	& \textcolor{pi3det_red}{\hlred{66.94}}
	& 86.00
	& \textcolor{pi3det_red}{\hlred{22.65}}
	& \textcolor{pi3det_red}{\hlred{14.28}}
	& \textcolor{pi3det_red}{\hlred{91.95}}
	& \textcolor{pi3det_red}{\hlred{94.22}}
	& 52.52 & 44.91 \\

	5
	& 37.56 & 48.51 & 18.10 & 9.92
	& 35.09 & 46.08 & 10.43 & 4.04
	& 66.75 & 85.91 & 22.06 & 13.88
	& 90.41 & 93.25 & 51.51 & 43.59 \\

	10
	& 37.78 & 48.90 & 17.92 & 9.76
	& 35.31 & 46.35 & 10.52 & 4.10
	& 66.78
	& \textcolor{pi3det_red}{\hlred{86.33}}
	& 22.29 & 13.97
	& 90.75 & 93.25 & 52.55 & 44.94 \\

	\bottomrule[1.1pt]
	\end{tabular}
	\label{tab:para2}
\end{table*}

\subsection{Ablation Study}
\label{sub:abl}

\subsubsection{Effectiveness of Progressive Causal Intervention}

As shown in \cref{tab:abl1}, we evaluate the effectiveness of the domain intervention phase (DIP) and category intervention phase (CIP). Both phases individually improve the baseline, while their combination consistently achieves the best results across all datasets. On \textsc{CUB-200-2011 Ext.}, introducing DIP or CIP increases R@1 from 19.58\% to over 32\%, and combining both phases further improves R@1 to 35.45\% and 38.91\% on the Oil-painting and Water-painting domains, respectively. Similar trends are observed on \textsc{Cars196 Ext.}, where individual interventions improve R@1 from 15.78\% to above 30\%, and the complete model reaches 33.94\% and 35.52\% on the two domains. On \textsc{DomainNet}, the complete model consistently achieves the highest R@1 across different domains.

These results verify the complementary effects of the two phases. DIP mainly alleviates domain-related variations associated with style and background, while CIP reduces dependence on seen-category-specific bias. Their combination enables ICPCI to jointly address domain and category shifts and learn more robust metric representations.

\begin{table*}[!t]
	\centering
	\caption{\textbf{Compatibility of ICPCI with Different Metric Objectives.}
	Results on \textsc{CUB-200-2011 Ext.} (R$\to$W), \textsc{Cars196 Ext.} (R$\to$W), \textsc{DomainNet} (R$\to$C), and \textsc{Office-Home} (R$\to$P). 
	$\dag$ denotes integration with ICPCI.}
	\setlength{\tabcolsep}{4pt}
	\begin{tabular}{l|cccc|cccc|cccc|cccc}
	\toprule[1.1pt]

	\multirow{2}[2]{*}{Method}
	& \multicolumn{4}{c|}{\textsc{CUB-200-2011 Ext.}}
	& \multicolumn{4}{c|}{\textsc{Cars196 Ext.}}
	& \multicolumn{4}{c|}{\textsc{DomainNet}}
	& \multicolumn{4}{c}{\textsc{Office-Home}} \\

	\cmidrule(lr){2-5}
	\cmidrule(lr){6-9}
	\cmidrule(lr){10-13}
	\cmidrule(lr){14-17}

	& R@1 & R@2 & RP & mAP
	& R@1 & R@2 & RP & mAP
	& R@1 & R@2 & RP & mAP
	& R@1 & R@2 & RP & mAP \\
	\midrule

	CosFace~\cite{wang2018cosface}
	& 36.61 & 47.97 & 16.79 & 8.78
	& 27.18 & 36.86 & 7.19 & 2.28
	& 62.68 & 70.82 & 20.19 & 11.86
	& 90.80 & 93.64 & 50.33 & 41.99 \\

	CosFace~\cite{wang2018cosface} $\dag$
	& 37.68 & 48.80 & 18.30 & 9.98
	& 33.65 & 44.48 & 9.86 & 3.64
	& 66.21 & 85.71 & 22.28 & 13.98
	& 91.90 & 94.22 & 51.26 & 43.31 \\

	\midrule

	ProxyNCA~\cite{movshovitz2017no}
	& 29.20 & 39.04 & 14.44 & 7.09
	& 20.17 & 29.57 & 6.90 & 1.91
	& 52.96 & 62.18 & 15.87 & 8.23
	& 88.77 & 90.94 & 43.79 & 35.33 \\

	ProxyNCA~\cite{movshovitz2017no} $\dag$
	& 38.99 & 50.03 & 19.01 & 10.56
	& 33.60 & 45.16 & 10.32 & 3.95
	& 66.43 & 85.71 & 21.95 & 13.71
	& 91.52 & 94.07 & 52.46 & 44.77 \\

	\midrule

	ProxyAnchor~\cite{kim2020proxy}
	& 33.66 & 44.26 & 15.59 & 7.72
	& 25.00 & 34.21 & 6.79 & 2.10
	& 55.87 & 64.58 & 18.39 & 10.60
	& 89.06 & 92.00 & 46.71 & 38.60 \\

	ProxyAnchor~\cite{kim2020proxy} $\dag$
	& 38.45 & 50.29 & 19.41 & 10.83
	& 34.67 & 45.75 & 10.69 & 4.20
	& 66.78 & 86.15 & 22.44 & 14.00
	& 91.90 & 94.46 & 52.34 & 44.60 \\

	\midrule

	SoftTriple~\cite{qian2019softtriple}
	& 29.90 & 41.09 & 14.40 & 6.74
	& 24.67 & 34.10 & 7.55 & 2.25
	& 56.60 & 64.78 & 18.88 & 10.57
	& 89.20 & 92.53 & 48.57 & 40.05 \\

	SoftTriple~\cite{qian2019softtriple} $\dag$
	& 39.26 & 50.29 & 19.22 & 10.70
	& 34.25 & 45.30 & 10.17 & 3.88
	& 66.08 & 85.50 & 22.22 & 13.93
	& 91.61 & 93.88 & 51.55 & 43.77 \\

	\midrule

	Contrastive~\cite{hadsell2006dimensionality}
	& 33.34 & 44.80 & 16.93 & 8.61
	& 22.35 & 31.78 & 7.77 & 2.38
	& 59.77 & 68.15 & 19.63 & 11.27
	& 89.69 & 92.48 & 46.51 & 38.47 \\

	Contrastive~\cite{hadsell2006dimensionality} $\dag$
	& 38.40 & 50.42 & 19.66 & 11.01
	& 35.26 & 46.65 & 10.74 & 4.22
	& 66.17 & 85.66 & 22.21 & 13.93
	& 91.76 & 94.22 & 51.42 & 43.72 \\

	\midrule

	Triplet~\cite{wu2017sampling}
	& 30.54 & 41.07 & 14.62 & 6.95
	& 25.38 & 35.44 & 7.74 & 2.40
	& 56.12 & 64.82 & 19.28 & 10.91
	& 91.33 & 93.59 & 50.93 & 42.73 \\

	Triplet~\cite{wu2017sampling} $\dag$
	& 37.76 & 49.14 & 19.10 & 10.61
	& 34.17 & 45.28 & 10.57 & 4.15
	& 65.92 & 85.78 & 22.00 & 13.68
	& 91.52 & 94.41 & 52.29 & 44.52 \\

	\midrule

	Circle~\cite{sun2020circle}
	& 31.43 & 42.40 & 15.05 & 7.31
	& 21.72 & 31.18 & 7.12 & 2.01
	& 63.03 & 70.82 & 21.27 & 12.74
	& 89.88 & 92.34 & 45.97 & 37.75 \\

	Circle~\cite{sun2020circle} $\dag$
	& 38.91 & 50.66 & 19.21 & 10.65
	& 34.87 & 45.60 & 10.49 & 4.18
	& 66.33 & 85.63 & 21.82 & 13.53
	& 91.66 & 94.51 & 52.83 & 45.17 \\

	\midrule

	SupCon~\cite{khosla2020supervised}
	& 31.21 & 42.45 & 15.37 & 7.29
	& 23.22 & 33.07 & 7.45 & 2.17
	& 57.27 & 65.89 & 18.49 & 10.30
	& 90.89 & 93.54 & 50.74 & 42.70 \\

	SupCon~\cite{khosla2020supervised} $\dag$
	& 38.67 & 49.90 & 19.16 & 10.70
	& 33.01 & 44.41 & 10.44 & 4.02
	& 65.98 & 85.71 & 21.51 & 13.30
	& 91.52 & 94.12 & 52.27 & 44.54 \\

	\midrule

	ICPCI (Ours)
	& 38.91 & 50.41 & 19.47 & 10.79
	& 35.52 & 46.39 & 10.55 & 4.11
	& 66.88 & 86.18 & 22.40 & 14.14
	& 91.52 & 93.78 & 52.71 & 45.04 \\

	\bottomrule[1.1pt]
	\end{tabular}
	\label{tab:rebuttal1}
\end{table*}

\begin{figure}[!t]
	\centering
	\includegraphics[width = \linewidth]{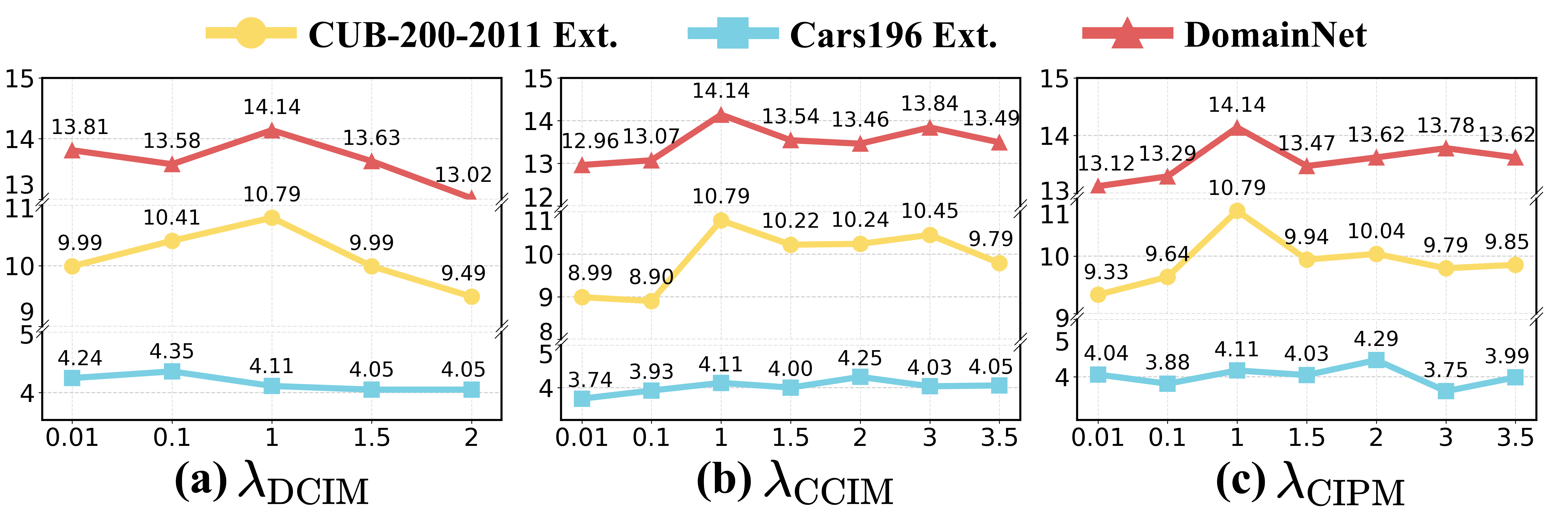}
	\caption{\textbf{Hyperparameter Sensitivity Analysis.} Results on \textsc{CUB-200-2011 Ext.} (R$\to$W), \textsc{Cars196 Ext.} (R$\to$W), and \textsc{DomainNet} (R$\to$C), with all other hyperparameters fixed to 1.}
   \label{fig:para}
   \vspace{-3mm}
\end{figure}

\subsubsection{Contribution of Individual Components}

As shown in \cref{tab:abl2}, with CIPM fixed, we further analyze the contributions of DCIM and CCIM within DIP. CCIM alone improves mAP from 8.31\% to 8.82\% on \textsc{CUB-200-2011 Ext.} under the Oil-painting setting, while DCIM alone results in slight performance degradation. This degradation arises because residual features after normalization contain not only style-related variations but also useful fine-grained semantic details. Although channel-wise selection suppresses style-sensitive information, it may also affect discriminative cues. CCIM alleviates this issue by constructing perturbed environments and enforcing invariant optimization, helping preserve semantic information stable across environments. When both modules are combined, mAP further increases to 9.44\% and 10.79\%, achieving the best performance.

These results indicate complementary roles for the two domain intervention modules. DCIM suppresses appearance-dependent style variations, while CCIM further mitigates background-induced bias through multi-environment invariant learning. Their progressive combination better reduces domain-specific variations while preserving discriminative semantic information.

\begin{figure*}[!t]
	\centering
	\includegraphics[width = \linewidth]{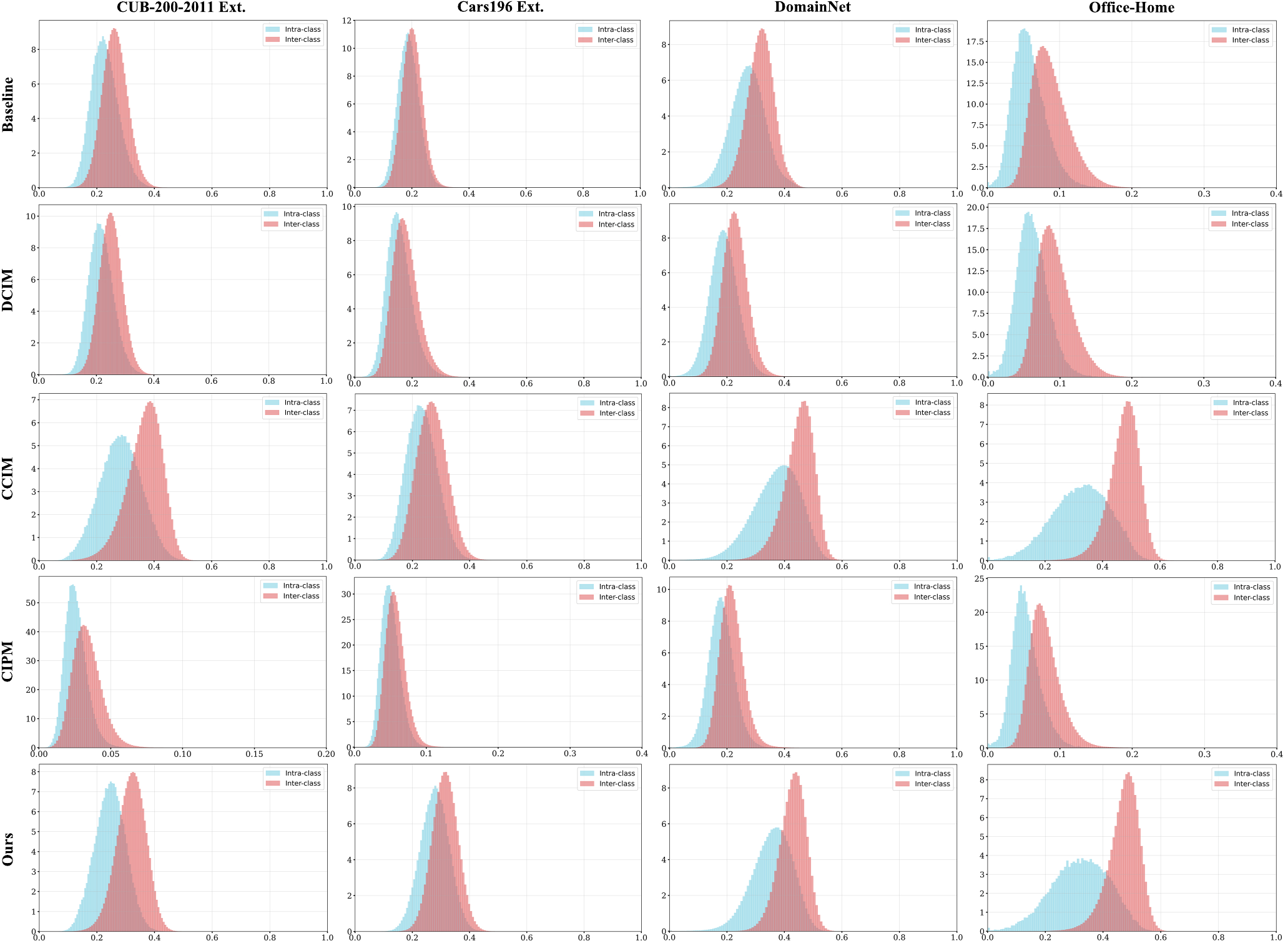}
	\caption{\textbf{Distance Distributions in the Learned Metric Space.} Cosine distance distributions of positive and negative pairs for Baseline, DCIM, CCIM, CIPM, and ICPCI on \textsc{CUB-200-2011 Ext.} (R$\to$W), \textsc{Cars196 Ext.} (R$\to$W), \textsc{DomainNet} (R$\to$C), and \textsc{Office-Home} (R$\to$P).}
	\label{fig:plots}
\end{figure*}

\subsubsection{Hyperparameter Sensitivity Analysis}

We analyze the sensitivity of $\lambda_{\mathrm{DCIM}}$, $\lambda_{\mathrm{CCIM}}$, and $\lambda_{\mathrm{CIPM}}$, with the default value set to 1. As shown in \cref{fig:para}(a), performance improves as $\lambda_{\mathrm{DCIM}}$ increases to 1 but decreases when further enlarged, indicating that insufficient intervention cannot adequately suppress style bias, whereas excessive intervention may remove useful semantic information. As shown in \cref{fig:para}(b), increasing $\lambda_{\mathrm{CCIM}}$ from small values consistently improves performance, demonstrating the importance of background-invariant representation learning. Although larger values yield marginal improvements in some cases, the default setting provides stable performance across datasets. As shown in \cref{fig:para}(c), performance is relatively stable over a broad range of $\lambda_{\mathrm{CIPM}}$, improving up to 1 and remaining stable thereafter. Additional analyses of CCIM and CIPM parameters are provided in the Appendix.

We further investigate the influence of the number of environments $E$ in \cref{tab:para2}. Empirically, $E=2$ achieves the best results on \textsc{CUB-200-2011 Ext.} and \textsc{Office-Home}, while $E=3$ performs best on \textsc{Cars196 Ext.} and \textsc{DomainNet}. Increasing $E$ beyond 3 does not further improve performance and may cause degradation. For example, R@1 on \textsc{CUB-200-2011 Ext.} decreases from 38.91\% to 37.56\%, and RP on \textsc{DomainNet} decreases from 22.65\% to 22.06\%. These results indicate that a moderate number of environments provides sufficient diversity for invariant representation learning, whereas excessive perturbations may introduce redundant variations and increase optimization difficulty. We therefore adopt $E=2$ as the default setting to balance environment diversity and feature stability.

\subsection{Generalization Analysis}
\label{sub:gen_ana}

\subsubsection{Cross-Architecture Generalization}

To evaluate the robustness of ICPCI across architectures, we further compare all methods under the ResNet-50 backbone following existing SDG-DML evaluation protocols. As shown in \cref{tb:cub_results}, most methods experience noticeable performance degradation when switching from BN-Inception to ResNet-50. For example, on \textsc{CUB-200-2011 Ext.} (Oil-painting), the mAP of DADA~\cite{ren2024towards} decreases from 7.31\% to 3.20\%, indicating sensitivity to backbone-specific feature representations.

In contrast, ICPCI retains consistent advantages across both backbones and domain settings. Under ResNet-50, ICPCI achieves 29.79\% R@1 and 7.10\% mAP on Oil-painting and 29.00\% R@1 and 6.37\% mAP on Water-painting of \textsc{CUB-200-2011 Ext.}. On \textsc{Cars196 Ext.}, ICPCI obtains 23.22\% R@1 and 3.12\% mAP on Oil-painting and 22.06\% R@1 and 2.40\% mAP on Water-painting. Although the absolute performance is lower than that under BN-Inception, the relative advantage remains stable. Overall, these results indicate that ICPCI is not restricted to a specific backbone architecture.

\begin{figure*}[!t]
	\centering
	\includegraphics[width = \linewidth]{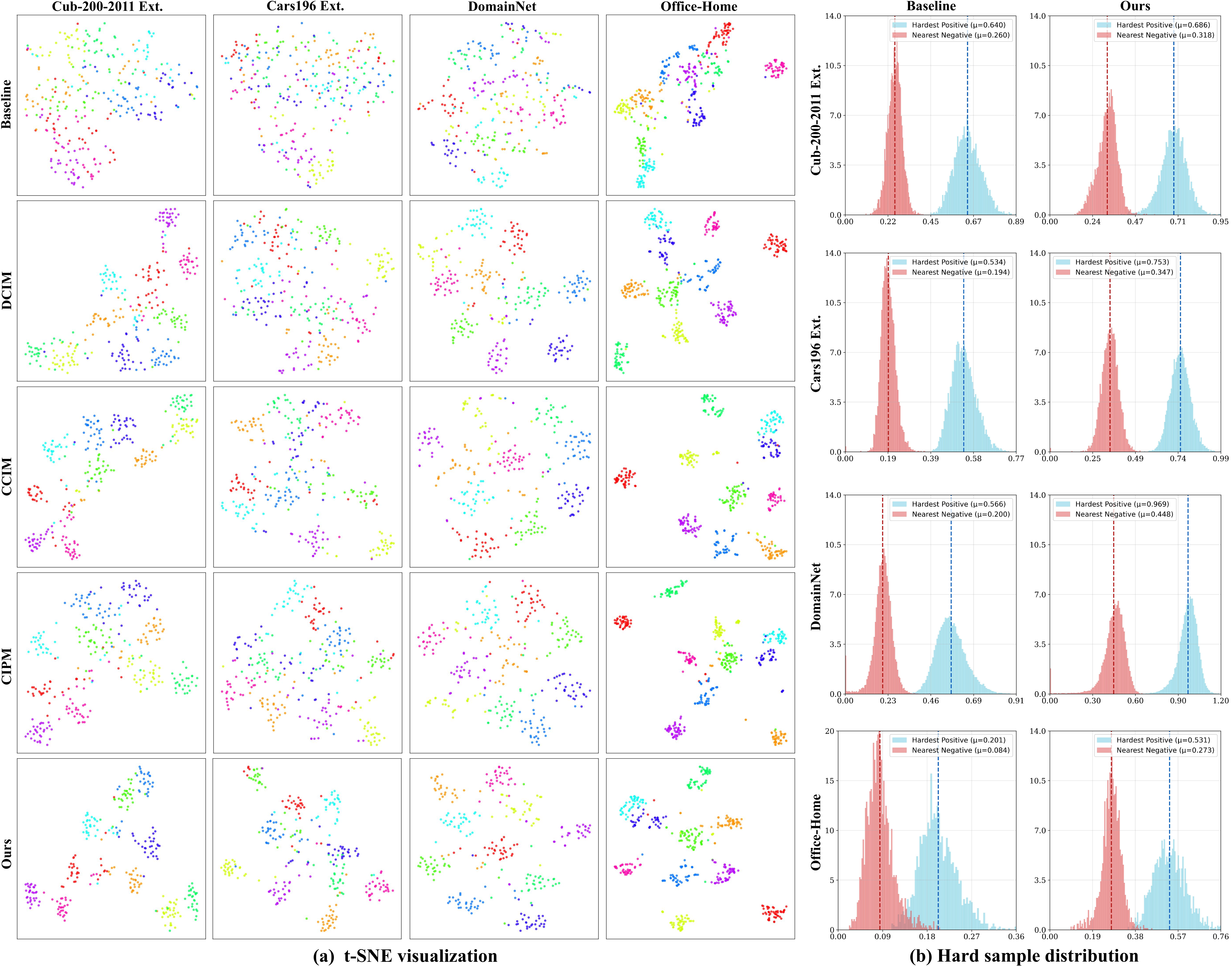}
	\caption{\textbf{Embedding Visualization and Hard-Sample Analysis.} (a) t-SNE visualization of embeddings learned by Baseline, DCIM, CCIM, CIPM, and ICPCI on four cross-domain benchmarks. (b) Hard-sample analysis comparing the hardest positive and nearest negative samples using cosine distance.}
	\label{fig:tsne_plus}
\end{figure*}

\subsubsection{Compatibility with Different Metric Objectives}

To evaluate the compatibility of ICPCI with different DML objectives, we replace the original proxy-based loss with eight representative metric learning losses, including proxy-based losses (\textit{e.g.}, CosFace, ProxyNCA, and ProxyAnchor), the multi-proxy SoftTriple loss, pair-based losses (Contrastive, Triplet, and Circle), and supervised contrastive loss (SupCon). As shown in \cref{tab:rebuttal1}, ICPCI consistently improves all loss variants across the four benchmark datasets, indicating that its effectiveness does not rely on a specific optimization objective.

The improvements are observed for both proxy-based and non-proxy-based losses. On \textsc{CUB-200-2011 Ext.}, ICPCI improves the mAP of ProxyNCA from 7.09\% to 10.56\%, ProxyAnchor from 7.72\% to 10.83\%, and Contrastive loss from 8.61\% to 11.01\%. On \textsc{Cars196 Ext.}, mAP increases from 1.91\% to 3.95\% for ProxyNCA and from 2.17\% to 4.02\% for SupCon. On \textsc{DomainNet} and \textsc{Office-Home}, ICPCI improves ProxyAnchor from 10.60\% to 14.00\% mAP and Triplet from 42.73\% to 44.52\% mAP, respectively. Overall, these results support ICPCI as a feature-refinement framework rather than a loss-specific optimization strategy.

\subsection{Metric Space Analysis}
\label{sec:metric}

To further analyze how ICPCI reshapes the learned metric space, we provide quantitative analyses from three perspectives: 1) the global distance distribution between intra-class and inter-class pairs, 2) the progressive evolution of feature representations under different modules, and 3) the local geometry around hard samples.

\subsubsection{{Distance Distribution Analysis}}

We first analyze cosine-distance distributions between intra-class and inter-class pairs. As shown in \cref{fig:plots}, the baseline exhibits considerable overlap between positive and negative distributions, indicating ambiguous category boundaries. With the progressive integration of DCIM, CCIM, and CIPM, this overlap is reduced, and ICPCI achieves clearer separation between intra-class and inter-class samples across the evaluated datasets.

Rather than simply compressing intra-class distances, ICPCI suppresses nuisance variations while improving the relative separation between positive and negative pairs. Consequently, the learned metric space preserves intra-class diversity while producing clearer category boundaries, benefiting generalization to unseen domains and categories.

\begin{figure*}[!t] 
	\centering
	\includegraphics[width = \linewidth]{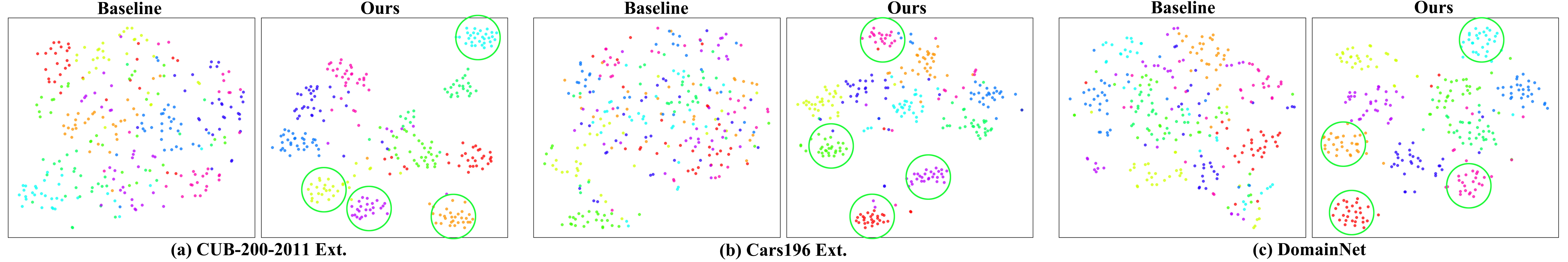}
	\caption{\textbf{t-SNE Visualization of Learned Embeddings.} Comparison of Baseline and ICPCI on (a) \textsc{CUB-200-2011 Ext.} (R$\to$W), (b) \textsc{Cars196 Ext.} (R$\to$W), and (c) \textsc{DomainNet} (R$\to$C). ICPCI yields more compact intra-class clusters and clearer inter-class separation.}
	\label{fig:tsne}
\end{figure*}

\begin{figure}[!t]
	\centering
	\includegraphics[width = \linewidth]{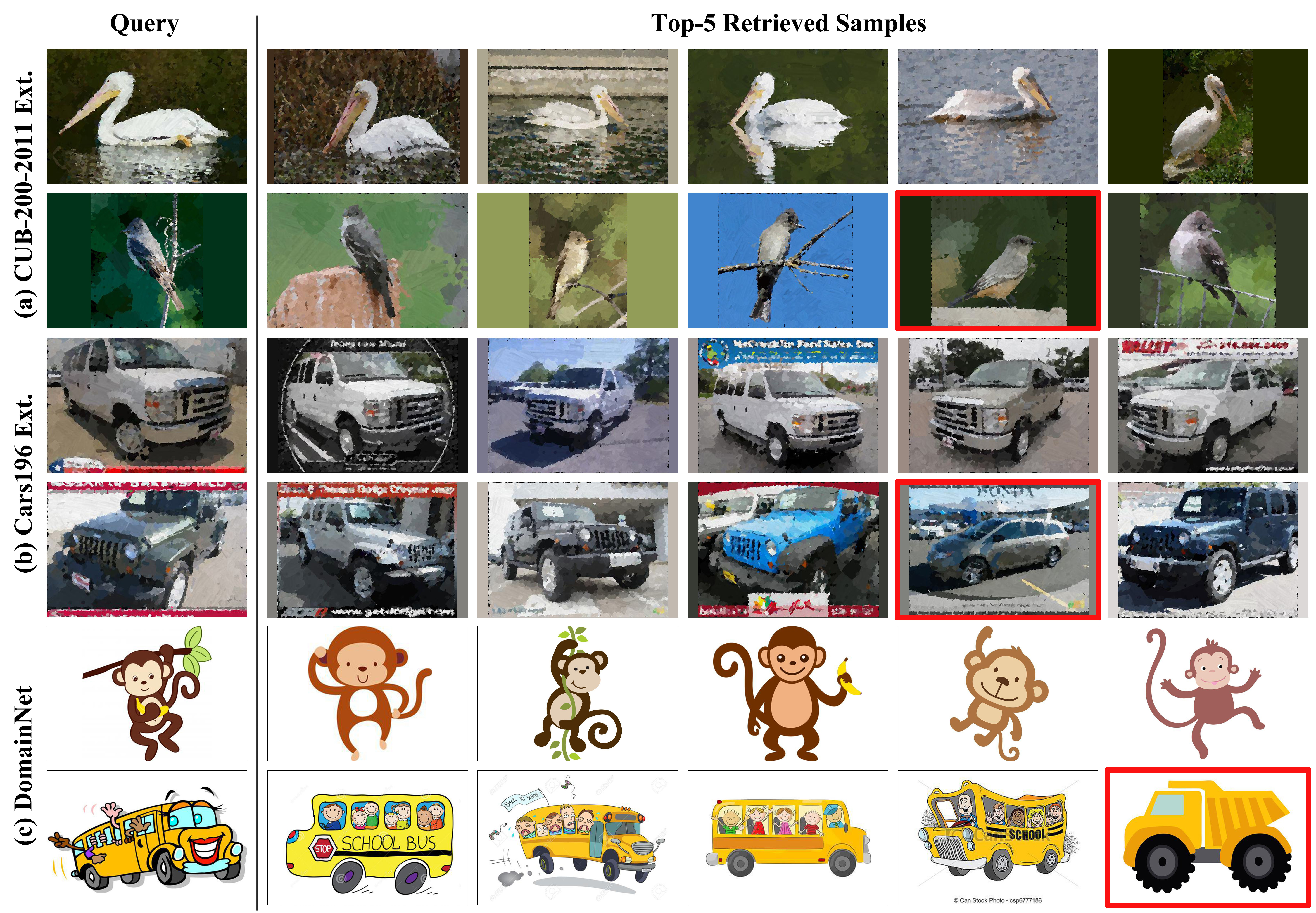}
	\caption{\textbf{Qualitative Retrieval Results.} Top-5 retrieval results of ICPCI on \textsc{CUB-200-2011 Ext.} (R$\to$W), \textsc{Cars196 Ext.} (R$\to$W), and \textsc{DomainNet} (R$\to$C). Incorrect matches are highlighted with red boxes.}
	\label{fig:retrival_results}
\end{figure}

\subsubsection{Progressive Representation Refinement}

To examine how different intervention modules progressively refine feature organization, we visualize the learned embeddings using t-SNE in \cref{fig:tsne_plus}(a), where 10 categories with 30 images per category are randomly selected from each test set. Compared with the baseline, which exhibits scattered clusters and substantial inter-class overlap, the modules progressively improve feature organization. Specifically, DCIM reduces intra-class dispersion by suppressing style-related variations, CCIM further refines cluster boundaries by mitigating background-induced bias, and CIPM improves category-level separability by reducing dependence on category-specific bias.

With all three modules combined, ICPCI yields more compact intra-class clusters and clearer inter-class separation across the evaluated datasets, supporting the complementary effects of progressive representation refinement.

\subsubsection{{Hard Sample Boundary Analysis}}

We further investigate local metric geometry by analyzing hard samples near decision boundaries, as shown in \cref{fig:tsne_plus}(b). For each identity, we compare the hardest positive and nearest negative samples. The average separation gap changes from 0.380 to 0.368 on \textsc{CUB-200-2011 Ext.}, from 0.340 to 0.406 on \textsc{Cars196 Ext.}, from 0.366 to 0.521 on \textsc{DomainNet}, and from 0.117 to 0.258 on \textsc{Office-Home}. Thus, ICPCI enlarges the local separation gap on three of the four benchmarks while remaining comparable on \textsc{CUB-200-2011 Ext.}. Overall, these results indicate improved local separation around ambiguous samples without excessive compression of intra-class structures.

\subsection{Qualitative Visualization Analysis}
\label{sub:vis}

\subsubsection{Embedding Space Visualization}

\cref{fig:tsne} presents t-SNE visualizations of learned embeddings on the test sets of \textsc{CUB-200-2011 Ext.}, \textsc{Cars196 Ext.}, and \textsc{DomainNet}. For each dataset, 30 samples from 10 categories are randomly selected, with samples from the same category sharing the same color. Compared with the baseline, ICPCI produces more compact intra-class clusters and clearer inter-class boundaries across domain shifts. The baseline exhibits more dispersed distributions and greater overlap between categories, particularly on \textsc{Cars196 Ext.}, where samples from the same category are widely scattered. These observations indicate that ICPCI reduces sensitivity to nuisance variations while preserving discriminative semantic structures.

\subsubsection{Qualitative Retrieval Results}

\cref{fig:retrival_results} presents top-5 retrieval results on three test sets. ICPCI achieves accurate top-ranked retrieval while maintaining stable matching under variations in pose, illumination, color, and viewpoint. Specifically, the illustrated examples achieve 100\% matching accuracy within R@3 across all three datasets. A small number of mismatches appear at higher ranks (\textit{e.g.}, R@4 on \textsc{CUB-200-2011 Ext.} and \textsc{Cars196 Ext.}, and R@5 on \textsc{DomainNet}), while the overall ranking remains stable. Further qualitative analysis on \textsc{Cars196 Ext.} suggests that ICPCI relies less on non-essential visual attributes such as color and viewpoint and focuses more on structural and fine-grained semantic components.

\begin{figure}[!t]
	\centering
	\includegraphics[width = \linewidth]{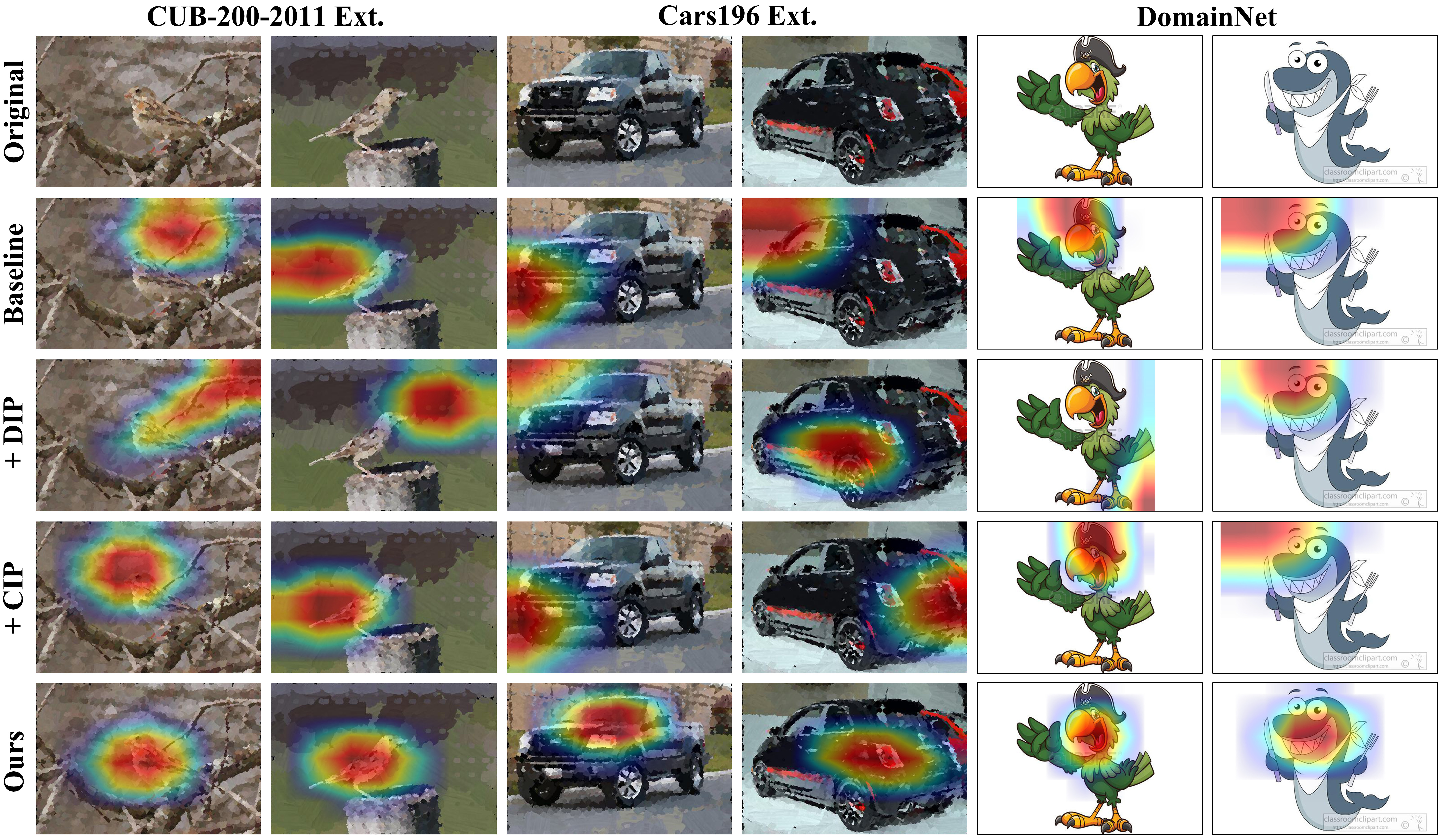}
	\caption{\textbf{Grad-CAM Visualization across ICPCI Stages}. Attention responses on \textsc{CUB-200-2011 Ext.} (R$\to$W), \textsc{Cars196 Ext.} (R$\to$W), and \textsc{DomainNet} (R$\to$C), showing progressive refinement of discriminative regions.}
	\label{fig:gradcam}
\end{figure}

\begin{table*}[!t]
	\centering
	\caption{\textbf{Computational Efficiency Analysis of SDG-DML Methods.}
	Comparison of training and inference costs on \textsc{CUB-200-2011 Ext.} (R$\to$W), \textsc{Cars196 Ext.} (R$\to$W), \textsc{DomainNet} (R$\to$C), and 
	\textsc{Office-Home} (R$\to$P). GPU-memory values denote the aggregate peak allocated memory under the corresponding GPU configuration, rather than the physical memory capacity of a single GPU.}
	\label{tab:computational_cost1}

	\setlength{\tabcolsep}{10pt}

	\begin{tabular}{c|l|cc|ccc|cc}
	\toprule[1.1pt]

	\multirow{3}[2]{*}{Dataset}
	& \multirow{3}[2]{*}{Method}
	& \multirow{3}[2]{*}{\makecell[c]{Training \\ Time (h)}}
	& \multirow{3}[2]{*}{\makecell[c]{Inference \\ (ms/img)}}
	& \multicolumn{3}{c|}{GPU Resource Usage}
	& \multirow{3}[2]{*}{\makecell[c]{FLOPs \\ (G)}}
	& \multirow{3}[2]{*}{\makecell[c]{Parameters \\ (M)}} \\

	\cmidrule(lr){5-7}

	& & &
	& \makecell[c]{Peak Train \\ Mem. (GB)}
	& \makecell[c]{Peak Test \\ Mem. (GB)}
	& \makecell[c]{No. of \\ GPUs}
	& & \\
	\midrule

	\multirow{3}{*}{\makecell[c]{\textsc{CUB-200-2011} \\ \textsc{Ext.}}}
	& SEE~\cite{yan2023learning}
	& 5.47 & 0.320 & 20.51 & 1.81 & 1 & 2.067 & 11.98 \\

	& CenterPolar~\cite{yuan2026beyond}
	& 1.47 & 0.414 & 16.97 & 1.81 & 1 & 2.067 & 11.98 \\

	& ICPCI (Ours)
	& 0.20 & 0.313 & 3.46 & 1.55 & 1 & 2.068 & 14.82 \\
	\midrule

	\multirow{3}{*}{\makecell[c]{\textsc{Cars196} \\ \textsc{Ext.}}}
	& SEE~\cite{yan2023learning}
	& 6.42 & 0.298 & 20.94 & 1.81 & 1 & 2.067 & 11.98 \\

	& CenterPolar~\cite{yuan2026beyond}
	& 1.00 & 0.464 & 22.02 & 1.81 & 2 & 2.067 & 11.98 \\

	& ICPCI (Ours)
	& 0.78 & 0.330 & 3.46 & 1.55 & 1 & 2.068 & 14.82 \\
	\midrule

	\multirow{3}{*}{\textsc{DomainNet}}
	& SEE~\cite{yan2023learning}
	& 46.50 & 0.320 & 53.63 & 1.50 & 3 & 2.067 & 11.98 \\

	& CenterPolar~\cite{yuan2026beyond}
	& 11.66 & 0.414 & 54.91 & 1.50 & 3 & 2.067 & 11.98 \\

	& ICPCI (Ours)
	& 3.17 & 0.313 & 3.45 & 1.52 & 1 & 2.068 & 14.82 \\
	\midrule

	\multirow{3}{*}{\textsc{Office-Home}}
	& SEE~\cite{yan2023learning}
	& 1.80 & 0.284 & 10.42 & 1.50 & 1 & 2.067 & 11.98 \\

	& CenterPolar~\cite{yuan2026beyond}
	& 0.30 & 0.292 & 9.30 & 1.50 & 1 & 2.067 & 11.98 \\

	& ICPCI (Ours)
	& 0.10 & 0.292 & 4.01 & 1.54 & 1 & 2.068 & 14.82 \\
	\bottomrule[1.1pt]
	\end{tabular}
\end{table*}

\subsubsection{Attention Visualization with Grad-CAM}

As shown in \cref{fig:gradcam}, we employ Grad-CAM~\cite{selvaraju2017grad} to visualize decision regions learned at different intervention stages. The backbone mainly focuses on coarse object regions, with responses occasionally distributed over irrelevant areas. After introducing DIP, the attention regions become broader, reflecting sensitivity to multiple perturbed environments. With CIP, the responses become more concentrated on discriminative object regions. When both phases are combined, ICPCI provides the most focused activation on target objects among the illustrated examples. These visualizations are consistent with the intended progressive suppression of style-, background-, and category-specific variations, rather than constituting direct evidence of causal identification.

\subsection{Computational Efficiency Analysis}
\label{sub:time}

We further evaluate the computational efficiency of ICPCI against existing SDG-DML methods in terms of training time, inference latency, GPU configuration and aggregate peak GPU memory, FLOPs, and parameter number. As shown in \cref{tab:computational_cost1}, ICPCI achieves a favorable efficiency-performance trade-off across all four benchmarks.

Compared with SEE and CenterPolar, ICPCI requires less training time and lower reported GPU-memory usage. The GPU count and memory values in \cref{tab:computational_cost1} refer to the configuration used for each method; for multi-GPU runs, ``GPU Mem.'' denotes the sum of peak allocated memory across all participating GPUs rather than the capacity or usage of a single device. For example, on \textsc{DomainNet}, ICPCI requires 3.17 h of training and 3.45 GB aggregate peak GPU memory on one GPU, whereas SEE requires 46.50 h and 53.63 GB across three GPUs, and CenterPolar requires 11.66 h and 54.91 GB across three GPUs. This efficiency mainly benefits from the feature-level intervention design, which avoids explicit sample expansion and iterative optimization during training. Moreover, all intervention modules are activated only during training and introduce no additional inference operations.

Although ICPCI introduces additional parameters (14.82 M \textit{vs.} 11.98 M), the computational overhead remains limited, with FLOPs increasing from 2.067 G to 2.068 G. These results indicate that ICPCI improves robustness to domain and category shifts with limited additional computation.

\section{Conclusion and Limitation}
\label{sec:conclusion and limitation}

In this paper, we propose {ICPCI}, a causally motivated progressive intervention framework for SDG-DML. In the \textbf{domain intervention phase}, DCIM suppresses style-related variations to learn domain-invariant structural representations, while CCIM mitigates background confounding through multi-environment learning and invariant-gradient regularization. In the \textbf{category intervention phase}, CIPM improves robustness to category shifts by reducing dependence on seen-category-specific predictions while preserving fine-grained discriminability. Rather than relying on extensive data augmentation for distribution expansion, {ICPCI} refines the distance metric through progressive suppression of spurious correlations, reducing the influence of domain- and category-specific variations in the metric space. Experiments on \textsc{CUB-200-2011 Ext.}, \textsc{Cars196 Ext.}, \textsc{DomainNet}, and \textsc{Office-Home} demonstrate that {ICPCI} consistently outperforms existing SDG-DML methods under diverse domain shifts. Ablation studies further verify the complementary effects of the domain and category intervention phases, showing that DCIM, CCIM, and CIPM jointly improve robustness and cross-domain generalization. Overall, {ICPCI} provides an intervention-inspired approach to learning invariant metric cues from existing data for SDG-DML.



Compared with existing SDG-DML methods that mainly focus on style variations, {ICPCI} explicitly considers both style and background shifts, providing a more comprehensive treatment of domain-related factors in metric learning. However, other domain variations, such as illumination and viewpoint changes, are not explicitly modeled. Despite this limitation, {ICPCI} achieves competitive performance on four benchmarks that implicitly contain such variations. Future work will investigate more comprehensive domain discrepancy modeling, including factor-decoupled learning, domain-aware augmentation, and adaptive alignment mechanisms.

\bibliographystyle{IEEEtran}
\bibliography{ICPCI}

\vspace{-20pt}

\begin{IEEEbiography}[{\includegraphics[width = 1in,height = 1.25in,clip,keepaspectratio]{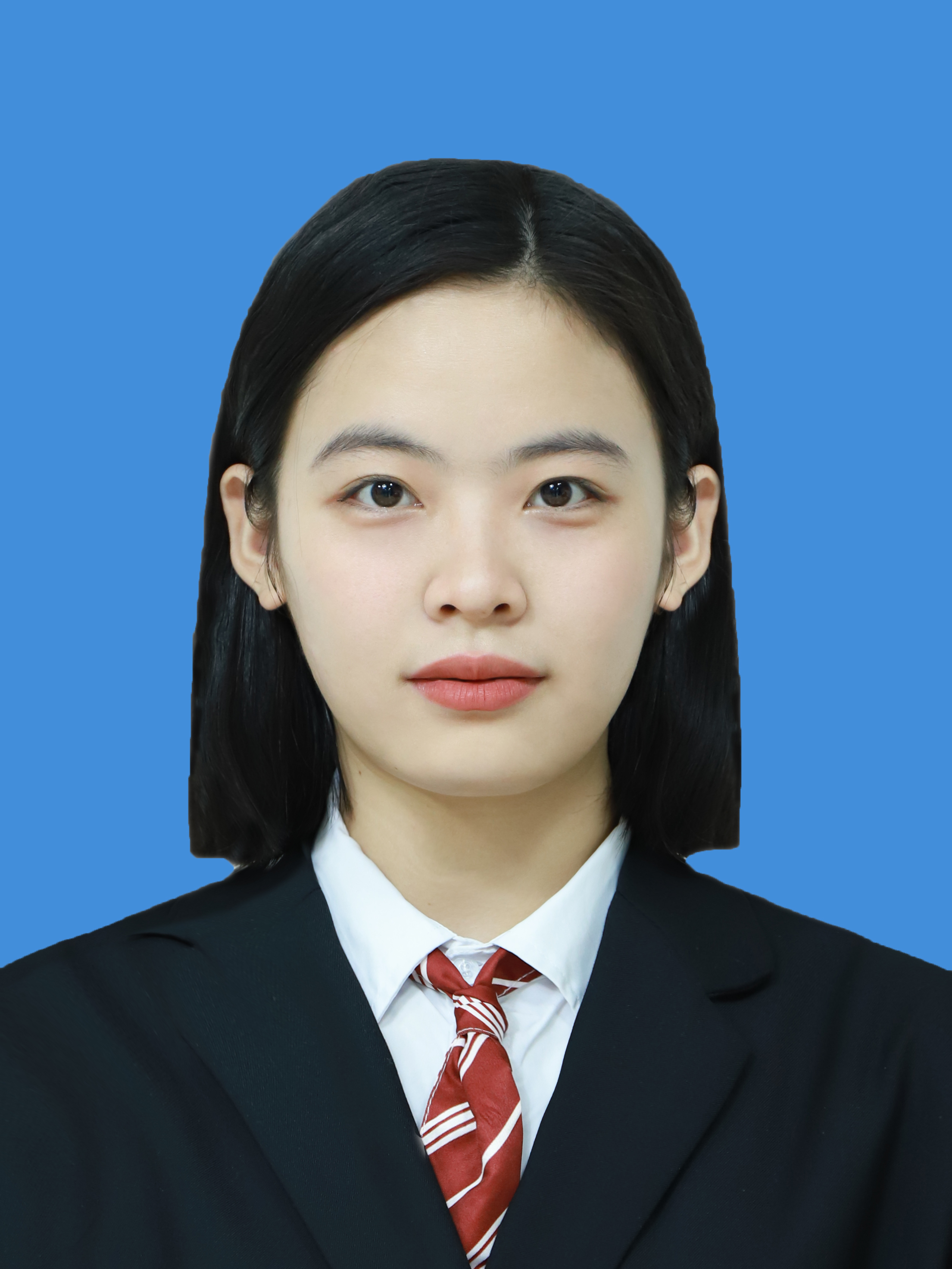}}]{Meiqi Wan}
received the B.E. degree in computer science and technology from Wuhan University of Science and Technology, China, in 2023. She is currently pursuing the M.S. degree at the same university. Her research interests include image retrieval and deep metric learning.
\end{IEEEbiography} 

\vspace{-20pt}

\begin{IEEEbiography}[{\includegraphics[width = 1in,height = 1.25in,clip,keepaspectratio]{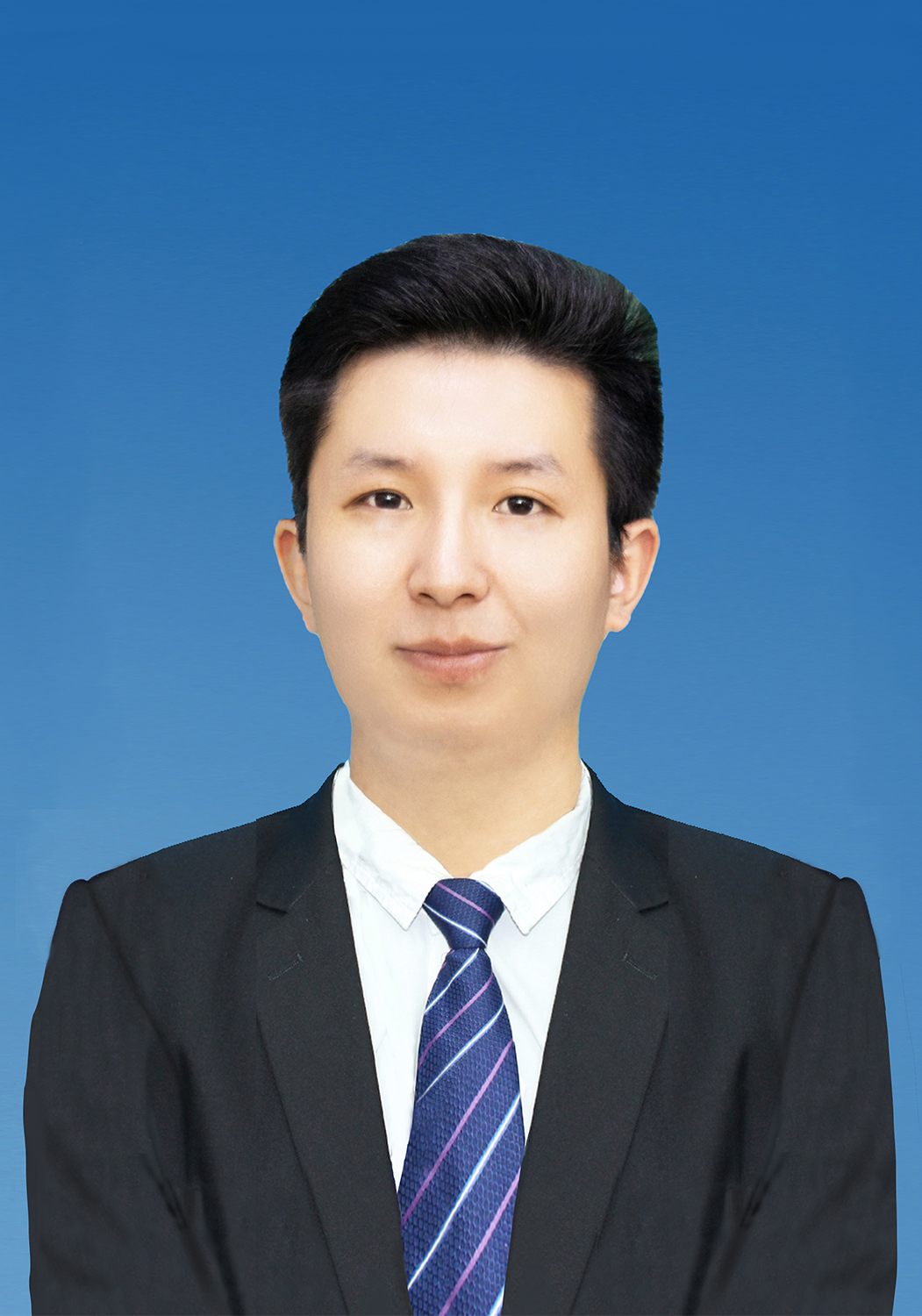}}]{Xin Yuan}
(Member, IEEE) received the B.E. and Ph.D. degrees in computer science and technology from Wuhan University of Science and Technology, Wuhan, China, in 2018 and 2023, respectively. He is currently a lecturer with the same university. He serves as a reviewer for several journals and conferences, including IEEE TPAMI, IEEE TIP, IEEE TIFS, IEEE TKDE, IEEE TMM, IEEE TCSVT, IEEE TII, IEEE JSTSP, PR, TMLR, IEEE SPL, IEEE GRSL, as well as ICML, ICLR, NeurIPS, AAAI, ACM MM, IJCAI, ICASSP, and ICMR. His research interests include computer vision and deep learning, with a focus on object re-identification, image retrieval, and deep metric learning.
\end{IEEEbiography}

\vspace{-20pt}

\begin{IEEEbiography}[{\includegraphics[width = 1in,height = 1.25in,clip,keepaspectratio]{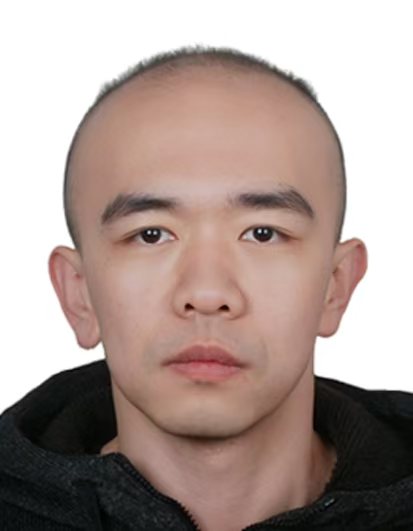}}]{Yixiong Zou}
(Member, IEEE) received the B.S. degree from Nankai University, and the Ph.D. degree from the School of Electrical Engineering and Computer Science, Peking University, Beijing, China. He was a visiting scholar at Carnegie Mellon University. He is currently an Associate Professor with the School of Computer Science and Technology, Huazhong University of Science and Technology. His research interests include multimodal large language models, few-shot learning, open-world learning, and computer vision.
\end{IEEEbiography}

\vspace{-20pt}

\begin{IEEEbiography}[{\includegraphics[width = 1in,height = 1.25in,clip,keepaspectratio]{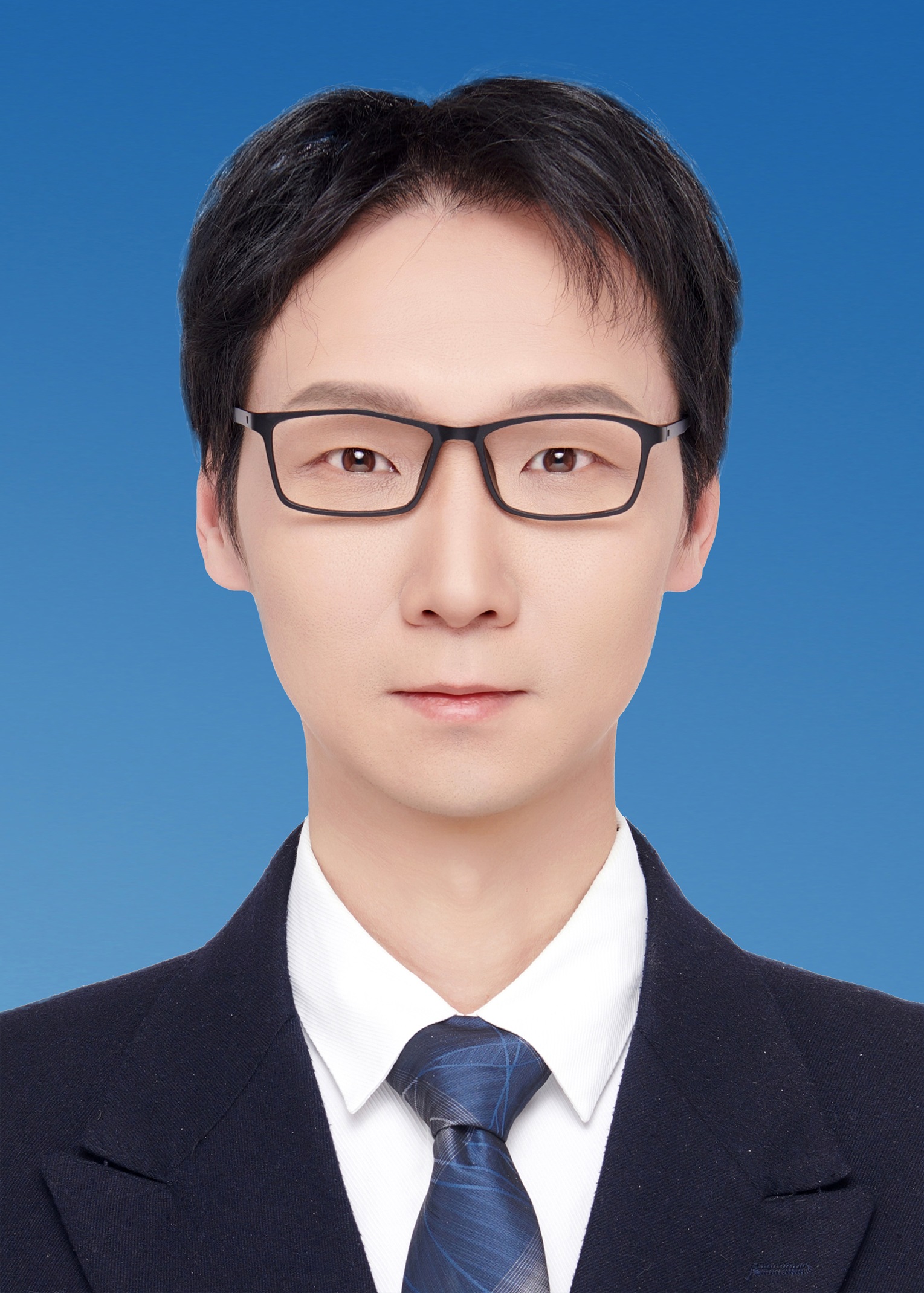}}]{Xin Xu}
(Senior Member, IEEE) received the B.S. and Ph.D. degrees in computer science and engineering from Shanghai Jiao Tong University, China, in 2004 and 2012, respectively. He is currently a Full Professor with the School of Computer Science and Technology, Wuhan University of Science and Technology, China. He was shortlisted as the Best Paper Finalist of the IEEE ICME in 2021. His research interests include artificial intelligence, computer vision, and image processing.
\end{IEEEbiography}

\vspace{-20pt}

\begin{IEEEbiography}[{\includegraphics[width = 1in,height = 1.25in,clip,keepaspectratio]{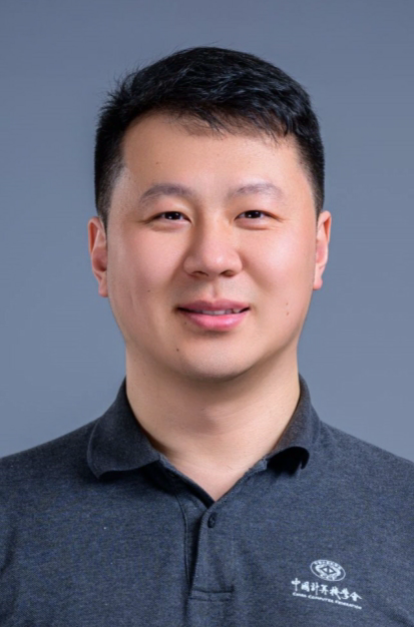}}]{Xian Zhong}
(Senior Member, IEEE) received the B.S. and Ph.D. degrees in computer science from Wuhan University and Huazhong University of Science and Technology, Wuhan, China, in 2007 and 2013, respectively. He was a Visiting Scholar with the State Key Laboratory of Multimedia Information Processing, Peking University, Beijing, China, from 2021 to 2022, and a Research Fellow with ROSE@EEE, Nanyang Technological University, Singapore, in 2024. He is currently a Professor with the School of Artificial Intelligence and Deputy Dean of the Graduate School, Wuhan University of Technology, Wuhan, China. He serves as an Associate Editor for \textsc{IEEE Transactions on Circuits and Systems for Video Technology}, \textsc{Pattern Recognition}, and \textsc{The Visual Computer}. His research interests include neuromorphic vision, aerial vision, and foundation models and intelligent agents.

\end{IEEEbiography}

\vspace{-20pt}

\begin{IEEEbiography}[{\includegraphics[width = 1in,height = 1.25in,clip,keepaspectratio]{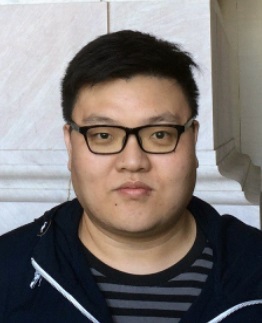}}]{Zheng Wang}
(Senior Member, IEEE) received the Ph.D. degree from Wuhan University, Wuhan, China, in 2017. He was a project researcher and JSPS fellow at the National Institute of Informatics, Japan, from 2017 to 2020, and a project assistant professor at the University of Tokyo, Japan, in 2021. He is currently a Professor with the School of Computer Science, Wuhan University, China. He serves as an Associate  Editor for IEEE TIP, IEEE TMM, and IJCV. His research interests include multimedia content analysis.
\end{IEEEbiography}

\twocolumn[
\begin{@twocolumnfalse}
	\section*{\centering{Supplementary Materials for \\ \emph{Causal Intervention Matters: The Pursuit of Invariant Cues in Single-Domain Generalized Deep Metric Learning\\[30pt]}}}
\end{@twocolumnfalse}
]

This supplementary material accompanies our main paper, ``Causal Intervention Matters: The Pursuit of Invariant Cues in Single-Domain Generalized Deep Metric Learning''. It provides additional task descriptions, methodological details, experimental settings, further analyses, and notation omitted from the main paper due to space constraints. The supplementary material is organized into five sections:
\begin{itemize}
	\item[$\bullet$] \textbf{A. Task Comparison:} comparison of SDG-DML with related learning settings.
	\item[$\bullet$] \textbf{B. Algorithm Process:} detailed training procedure of ICPCI.
	\item[$\bullet$] \textbf{C. Experimental Settings and Results:} additional dataset, implementation, ablation, and parameter details.
	\item[$\bullet$] \textbf{D. More Analysis of ICPCI:} further analyses of CIPM, progressive intervention order, the SCM-guided framework, and metric geometry.
	\item[$\bullet$] \textbf{E. Symbol Description and Notation Summary:} definitions of abbreviations and key mathematical notation.
\end{itemize}

\begin{figure}[b]
	\renewcommand{\thefigure}{A}
	\centering
	\includegraphics[width = \linewidth]{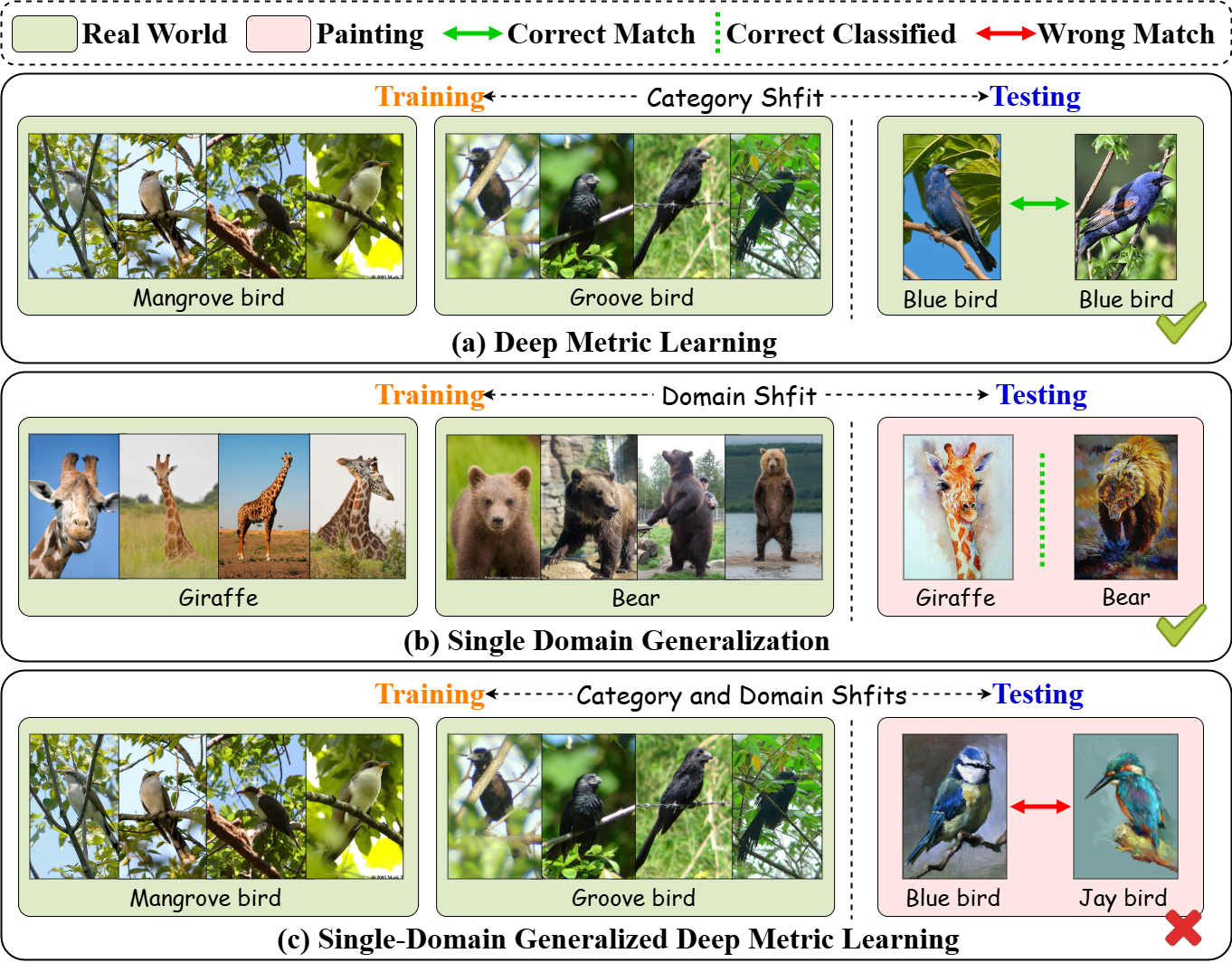}
	\caption{\textbf{Comparison of Related Metric Learning Tasks.} Illustration of (a) conventional Deep Metric Learning (DML), (b) Single-Domain Generalization (SDG), and (c) Single-Domain Generalized Deep Metric Learning (SDG-DML). \textit{Best viewed in color}.}
	\label{fig:task}
\end{figure}

\subsection{Task Comparison}

Unlike conventional Deep Metric Learning (DML), which primarily considers category shift, Single-Domain Generalized Deep Metric Learning (SDG-DML) involves both category and domain shifts, as illustrated in \cref{fig:task}. Importantly, SDG-DML remains an open-set retrieval problem rather than a classification task. It differs from Single-Domain Generalization (SDG) for classification, which predicts fixed labels under domain shift. In contrast, SDG-DML requires the learned distance metric to generalize simultaneously to unseen categories and unseen domains. Thus, SDG-DML is an open-set retrieval setting rather than a domain-generalized classification setting.

\begin{algorithm}[!t] 
\caption{Training Procedure of \textbf{ICPCI}} 
\label{alg:alg} 
\small 
\KwIn{Source dataset $\mathcal{D}_{S}=\{(x_i,y_i)\}$, backbone model $\mathcal{M}$, projection head $g(\cdot)$, proxy classifier $\mathrm{Proxy}(\cdot)$, number of environments $E$, epochs $T$} 
\KwOut{Metric model $\mathcal{M}$ robust to domain and category shifts} 

Initialize $\mathcal{M}$, $g(\cdot)$, $\mathrm{Proxy}(\cdot)$, and environment weights $\bm{w}$\; 

\For{$t \gets 1$ \KwTo $T$}{ 
\ForEach{mini-batch $(x,y)$ from $\mathcal{D}_{S}$}{ 

Extract backbone features: 
$\bm{f} \gets \mathcal{M}(x)$\; 

\textbf{DCIM:}\\ 
Generate style-robust features: 
$\bm{F}^{+} \gets \mathrm{DCIM}(\bm{f})$\; 
Compute $\mathcal{L}_{\mathrm{DCIM}}$ using \cref{eq:dcim}\;

\textbf{CCIM:}\\ 
\For{$e \gets 1$ \KwTo $E$}{ 
Obtain environment embeddings: 
$\bm{h}^{(e)} \gets g(\mathrm{AT}(\bm{F}^{+},e))$\; 
} 
Compute environment weights: 
$\bm{\alpha} \gets \mathrm{softmax}(\bm{w})$\; 
Compute $\mathcal{L}_{\mathrm{CCIM}}$ using \cref{eq:ccim}\; 
Update $\bm{w}$ by minimizing $\mathcal{L}_{\mathrm{inv}}$ using \cref{eq:inv}\;

\textbf{CIPM:}\\ 
Aggregate embeddings: 
$\bm{z} \gets \sum_{e=1}^{E}\alpha^{(e)}\bm{h}^{(e)}$\; 
Compute the uniform-prior and perturbation-based terms in $\mathcal{L}_{\mathrm{CIPM}}$ using \cref{eq:cipm}\; 

Compute total objective: 
$\mathcal{L}_{\mathrm{ICPCI}}$ using \cref{eq:icpci}\; 

Update $\mathcal{M}$, $g$, and $\mathrm{Proxy}$ by minimizing $\mathcal{L}_{\mathrm{ICPCI}}$\; 
} 
} 

\Return{$\mathcal{M}$}\; 
\end{algorithm}

\subsection{Algorithm Process}

Algorithm~\ref{alg:alg} summarizes the overall training procedure of \textbf{ICPCI}. Guided by the SCM introduced in the main paper, the optimization is organized as a progressive, intervention-inspired representation refinement process rather than an explicit estimation of interventional distributions. It comprises the domain intervention phase (DIP) and the category intervention phase (CIP), which progressively reduce sensitivity to different sources of spurious variation.

At each iteration, the backbone first extracts visual features from source images. In the DIP, \textbf{DCIM} suppresses style-dependent variations through instance normalization and adaptive residual selection while preserving structure-relevant semantics. Based on the resulting representation, \textbf{CCIM} constructs multiple background-perturbed environments and promotes consistency through environment-weighted optimization and invariant-gradient regularization. Its attention-diversity regularizer is minimized with a negative dispersion term, thereby encouraging distinct rather than collapsed attention maps across environments. Together, DCIM and CCIM produce representations that are less sensitive to style and background variations.

Subsequently, the CIP employs \textbf{CIPM} to reduce dependence on seen-category-specific bias while preserving fine-grained discrimination. 
\textbf{CIPM} uses a single uniform-prior KL regularizer, which is equivalent to negative entropy up to a constant, together with perturbation-based discriminative optimization; no redundant entropy objective is introduced.
Finally, the objectives of the two phases are jointly optimized end-to-end. Through progressive suppression of style-, background-, and category-related variations, \textbf{ICPCI} learns an intervention-inspired invariant metric representation that generalizes to unseen domains and categories.

\begin{table}[!t] 
\renewcommand{\thetable}{I} 
\centering 
\caption{\textbf{Dataset Statistics.} Statistics of six datasets, including \textsc{CUB-200-2011}, \textsc{CUB-200-2011 Ext.}, \textsc{Cars196}, \textsc{Cars196 Ext.}, \textsc{DomainNet}, and \textsc{Office-Home}.} 
\begin{tabular}{l|ccc} 
\toprule[1.1pt] 
\multirow{2}[2]{*}{Dataset} & \multicolumn{3}{c}{Training / Testing} \\ 
\cmidrule(lr){2-4} & \# Samples & \# Classes & \# Domains \\ 
\midrule 
\textsc{CUB-200-2011} & 5,864 / 5,924 & 100 / 100 & 1 / 1 \\ 
\textsc{CUB-200-2011 Ext.} & 5,864 / 5,924 $\times$ 2 & 100 / 100 & 1 / 2 \\ 
\textsc{Cars196} & 8,054 / 8,131 & 98 / 98 & 1 / 1 \\ 
\textsc{Cars196 Ext.} & 8,054 / 8,131 $\times$ 2 & 98 / 98 & 1 / 2 \\ 
\textsc{DomainNet} & 89,622 / 224,525 & 173 / 172 & 1 / 5 \\ 
\textsc{Office-Home} & 2,358 / 5,157 & 33 / 32 & 1 / 3 \\ 
\bottomrule[1.1pt] 
\end{tabular} 
\label{tab:datasets_statistics} 
\end{table}

\subsection{Experimental Settings and Results}

\subsubsection{{Datasets}}

To construct fine-grained cross-domain benchmarks for SDG-DML, we extend \textsc{CUB-200-2011} and \textsc{Cars196} using two stylization networks. Taking \textsc{CUB-200-2011} as an example, the resulting dataset, denoted as \textsc{CUB-200-2011 Ext.}, contains two artistic styles: (1) Oil-painting (O), generated by Stylized Neural Painting~\cite{zou2021stylized}, and (2) Water-painting (W), generated by Paint Transformer~\cite{liu2021paint}. During training, the original real images (R) from the first 100 categories are used as the source data. During testing, stylized images (O and W) from the remaining 100 categories are used, introducing both category shift (\textit{i.e.}, unseen bird species) and domain shift (\textit{i.e.}, unseen artistic styles). The same protocol is applied to \textsc{Cars196}. Since \textsc{DomainNet} and \textsc{Office-Home} inherently contain multiple domains, their original domain structure is directly used to construct the SDG-DML setting. Detailed dataset splits are summarized in \cref{tab:datasets_statistics}.

\subsubsection{{Evaluation Metrics}}
\label{sub:a.2}

Following~\cite{musgrave2020metric}, we adopt three standard retrieval metrics: R@$k$, R-Precision (RP), and MAP@R.

\begin{itemize} 
\item R@$k$ (Recall@$k$) measures whether relevant instances are retrieved within the top-$k$ results and is widely used in metric learning and information retrieval. 
\item R-Precision (RP) is defined for each query as follows. Let $R$ denote the total number of relevant references (\textit{i.e.}, same-class instances). For the top-$R$ retrieved neighbors, 
\begin{align} 
RP = \frac{r}{R}, 
\end{align} 
where $r$ denotes the number of relevant instances among the retrieved samples~\cite{musgrave2020metric}. 
\item MAP@R evaluates ranking quality within the top-$R$ retrieved samples: 
\begin{align} 
\mathrm{MAP@R} = \frac{1}{R}\sum_{i=1}^{R}P(i)\cdot\mathbb{I}(i), 
\end{align} 
where $P(i)$ denotes precision at cutoff $i$, and $\mathbb{I}(i)=1$ if the $i$-th retrieved instance is relevant and $0$ otherwise. 
\end{itemize}

\subsubsection{{Image Preprocessing}}

For BN-Inception, each training image is first resized such that its short side is 256 pixels and then randomly scaled within $[0.16,1.0]$ to $227\times227$. Random horizontal flipping is applied, followed by tensor conversion, normalization, and RGB-to-BGR channel reordering. During testing, each image is resized to a short side of 256 pixels and center-cropped to $227\times227$, followed by the same tensor conversion, normalization, and channel reordering. 

For ResNet-50, we follow the experimental settings of CenterPolar. On \textsc{CUB-200-2011 Ext.}, \textsc{DomainNet}, and \textsc{Office-Home}, images are resized to 256 pixels and center-cropped to $224\times224$. For \textsc{Cars196 Ext.}, both training and test images are first resized to $256\times256$ and then center-cropped to $224\times224$ to better preserve the main object content.

\subsubsection{{Backbone and Parameters}}

Experiments with ResNet-50 are implemented in PyTorch using an ImageNet-pretrained model and the Adam optimizer. The batch size is set to 32 for \textsc{Cars196 Ext.}, 64 for \textsc{CUB-200-2011 Ext.}, and 256 for \textsc{DomainNet}. The embedding dimension is fixed to 512. All datasets are trained for 40 epochs and evaluated every two epochs, with a learning rate of $1\times10^{-6}$. All other settings follow those of BN-Inception.

The hyperparameters $(\lambda_{\mathrm{inv}},\lambda_{\mathrm{AT}},\lambda_{\mathrm{reg}})$ are set to $(1\times10^{-4},\,1\times10^{-2},\,1\times10^{-1})$ for \textsc{CUB-200-2011 Ext.}, $(1\times10^{-5},\,1\times10^{-2},\,1\times10^{-4})$ for \textsc{Cars196 Ext.}, and $(1\times10^{-5},\,1\times10^{-2},\,1\times10^{-6})$ for \textsc{DomainNet} and \textsc{Office-Home}. 
For all datasets, we set $\lambda_{\mathrm{spec}} = \lambda_{\mathrm{agn}} = 1$ and $\lambda_{\mathrm{split}} = 1 \times 10^{-7}$; additionally, $\lambda_{\mathrm{DCIM}} = \lambda_{\mathrm{CCIM}} = \lambda_{\mathrm{CIPM}} = 1$.

\subsubsection{{Further Analysis of DIP}}

\cref{tab:abl2} examines the contributions of DCIM and CCIM within the Domain Intervention Phase (DIP), with CIPM fixed. Introducing CCIM alone consistently improves performance over the baseline, suggesting that background-perturbed environment learning mitigates environmental bias and facilitates more robust semantic learning. In contrast, enabling only DCIM leads to performance degradation because the residual features after normalization contain not only style-related variations but also fine-grained semantic details. Although DCIM suppresses style-sensitive information through channel-wise selection, useful semantic cues may also be affected before additional invariant constraints are introduced.

CCIM alleviates this issue by constructing multiple perturbed environments and enforcing invariant optimization, which helps preserve semantic cues stable across environments. Thus, DCIM and CCIM serve complementary roles: DCIM performs initial style purification, while CCIM further preserves transferable semantic information. Their combination achieves the best overall performance, supporting the progressive refinement strategy.

\begin{table*}[!t]
\renewcommand{\thetable}{II}
\centering
\caption{\textbf{{Quantitative Comparison of Intra-Class and Inter-Class Cosine Distances.}}
{Mean$\pm$standard deviation on \textsc{CUB-200-2011 Ext.} (R $\to$ W), 
\textsc{Cars196 Ext.} (R $\to$ W), \textsc{DomainNet} (R $\to$ C), and 
\textsc{Office-Home} (R $\to$ P).}}
\label{tab:distance_analysis}

\setlength{\tabcolsep}{9pt}

\begin{tabular}{l|c|ccccc}
\toprule[1.1pt]
Dataset & Distance & Baseline & DCIM & CCIM & CIPM & ICPCI \\
\midrule

\multirow{2}{*}{\textsc{CUB-200-2011 Ext.}}
& Intra
& $0.2276{\pm}0.0463$
& $0.2167{\pm}0.0419$
& $0.2830{\pm}0.0710$
& $0.0257{\pm}0.0076$
& $0.2462{\pm}0.0527$ \\

& Inter
& $0.2630{\pm}0.0432$
& $0.2507{\pm}0.0390$
& $0.3660{\pm}0.0607$
& $0.0335{\pm}0.0098$
& $0.3188{\pm}0.0499$ \\
\midrule

\multirow{2}{*}{\textsc{Cars196 Ext.}}
& Intra
& $0.1883{\pm}0.0362$
& $0.1559{\pm}0.0439$
& $0.2326{\pm}0.0530$
& $0.0502{\pm}0.0127$
& $0.2781{\pm}0.0494$ \\

& Inter
& $0.2014{\pm}0.0345$
& $0.1768{\pm}0.0445$
& $0.2677{\pm}0.0521$
& $0.0572{\pm}0.0135$
& $0.3146{\pm}0.0443$ \\
\midrule

\multirow{2}{*}{\textsc{DomainNet}}
& Intra
& $0.2714{\pm}0.0598$
& $0.1889{\pm}0.0482$
& $0.3716{\pm}0.0796$
& $0.1801{\pm}0.0444$
& $0.3574{\pm}0.0688$ \\

& Inter
& $0.3162{\pm}0.0462$
& $0.2284{\pm}0.0427$
& $0.4495{\pm}0.0522$
& $0.2165{\pm}0.0410$
& $0.4285{\pm}0.0462$ \\
\midrule

\multirow{2}{*}{\textsc{Office-Home}}
& Intra
& $0.0581{\pm}0.0226$
& $0.0615{\pm}0.0216$
& $0.3236{\pm}0.0977$
& $0.0533{\pm}0.0194$
& $0.3208{\pm}0.0977$ \\

& Inter
& $0.0875{\pm}0.0253$
& $0.0925{\pm}0.0239$
& $0.4742{\pm}0.0536$
& $0.0796{\pm}0.0210$
& $0.4716{\pm}0.0533$ \\

\bottomrule[1.1pt]
\end{tabular}

\end{table*}

\subsubsection{{Analysis of ICPCI on Fine-Grained Datasets}}
Although ICPCI achieves consistent improvements, its performance gain over CenterPolar is smaller on fine-grained datasets, including \textsc{CUB-200-2011 Ext.} and \textsc{Cars196 Ext.}. CenterPolar already incorporates a dedicated domain-expansion strategy through class-centric distribution expansion, whereas our baseline is a standard ImageNet-pretrained BN-Inception model without SDG-DML-specific optimization or domain-generalization strategies. Therefore, the comparison with CenterPolar reflects the additional benefit of the proposed progressive intervention-inspired refinement.

More importantly, the relative advantage of ICPCI depends on the dominant challenge of each dataset. On these fine-grained datasets, retrieval errors mainly arise from subtle inter-class differences, while the synthetic domain shifts are relatively regular and primarily style-oriented. CenterPolar expands class-centric distributions while preserving discriminative class structures, which is well aligned with fine-grained discrimination. In comparison, ICPCI suppresses domain- and category-specific variations rather than explicitly enlarging margins between visually similar categories. Since complex background and contextual shifts are less prominent in these synthetic domains, its domain intervention modules provide relatively limited additional gains over CenterPolar.

In contrast, \textsc{DomainNet} and \textsc{Office-Home} exhibit larger inter-class semantic gaps and more heterogeneous style, background, and contextual shifts. These factors constitute a larger source of retrieval errors and are explicitly targeted by ICPCI. Consequently, progressive intervention-inspired refinement produces more noticeable improvements over CenterPolar on these datasets.


\subsubsection{{Detailed Analysis of Distance Distribution}}

To further analyze how ICPCI reshapes the metric-space geometry, \cref{tab:distance_analysis} reports the mean and standard deviation of intra-class and inter-class cosine distances for the baseline and the DCIM, CCIM, CIPM, and ICPCI variants. Compared with the baseline, ICPCI consistently enlarges the separation gap between intra-class and inter-class pairs. Specifically, the gap increases from 0.0354 to 0.0726 on \textsc{CUB-200-2011 Ext.}, from 0.0131 to 0.0365 on \textsc{Cars196 Ext.}, from 0.0448 to 0.0711 on \textsc{DomainNet}, and from 0.0294 to 0.1508 on \textsc{Office-Home}.

Although the intra-class distance does not always decrease, this is consistent with the objective of ICPCI, which aims to suppress spurious variations while preserving transferable semantic diversity rather than enforcing excessive intra-class compactness. The enlarged separation gap indicates a more discriminative metric space with clearer category boundaries.

\begin{figure}[!t]
	\renewcommand{\thefigure}{B}
	\centering
	\includegraphics[width=1\linewidth]{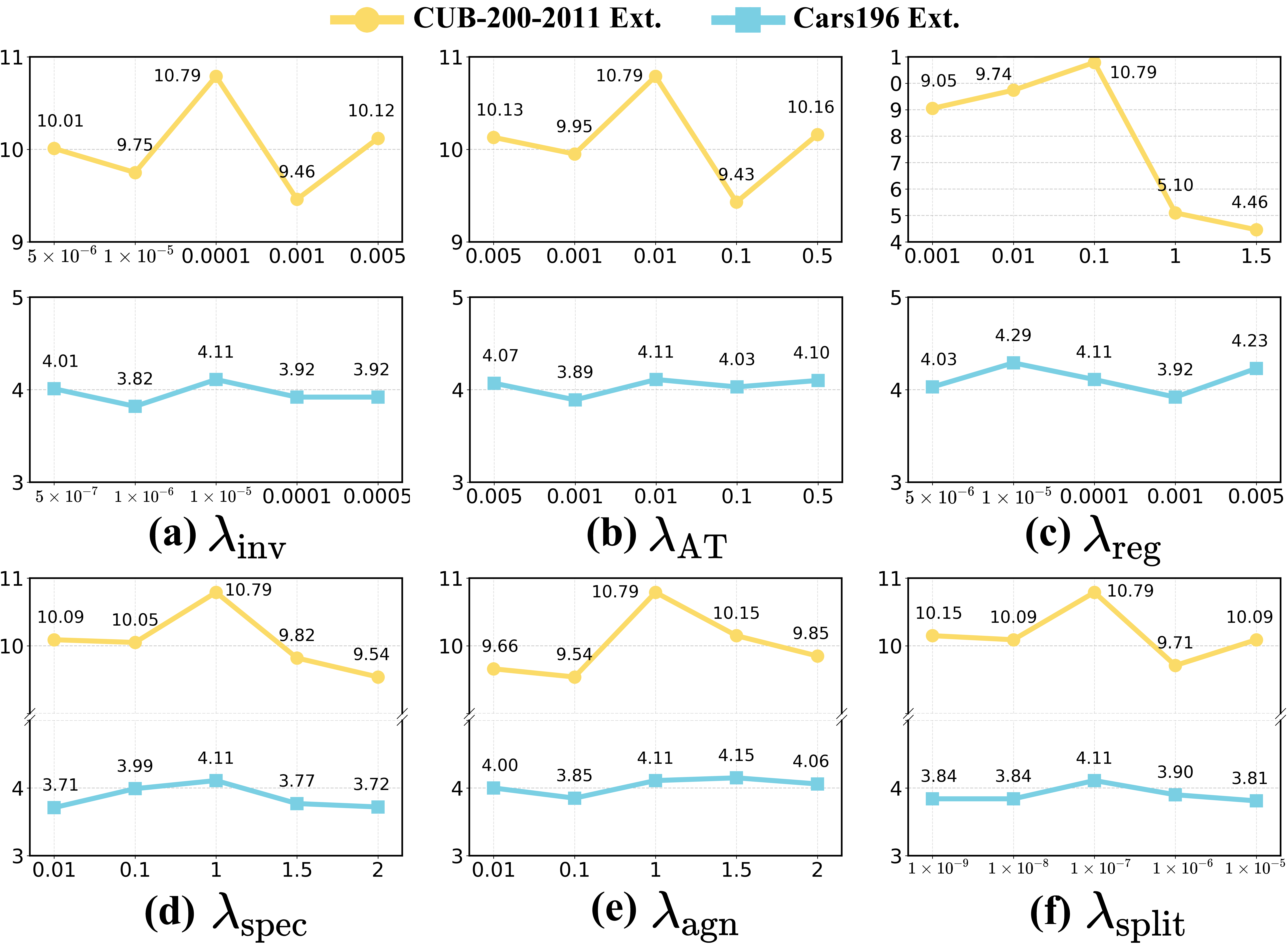}
	\caption{\textbf{Hyperparameter Sensitivity Analysis.} MAP (\%) on \textsc{CUB-200-2011 Ext.} (R $\to$ W) and \textsc{Cars196 Ext.} (R $\to$ W). The horizontal axis denotes the hyperparameter value, and the vertical axis denotes MAP. Unvaried hyperparameters are fixed to their default values.}
	\label{fig:cci_cip}
\end{figure}

\begin{table*}[!t]
\renewcommand{\thetable}{III}
	\centering
	\caption{Ablation study of the four loss components in the CCIM module, including $\mathcal{L}_{\mathrm{envCE}}$, $\mathcal{L}_{\mathrm{inv}}$, $\mathcal{L}_{\mathrm{AT}}$, and $\mathcal{L}_{\mathrm{reg}}$. The results demonstrate the contribution of each loss component and their combinations across four datasets.}
	{
	\renewcommand{\arraystretch}{1.2}
	\setlength{\tabcolsep}{5pt}
	\resizebox{\linewidth}{!}{
	\begin{tabular}{cccc|cccc|cccc|cccc|cccc}
	\toprule[1.1pt]
	\multicolumn{4}{c|}{\textbf{Loss}} & \multicolumn{4}{c|}{\textsc{CUB-200-2011 Ext.}} & \multicolumn{4}{c|}{\textsc{Cars196 Ext.}} & \multicolumn{4}{c|}{\textsc{DomainNet}} & \multicolumn{4}{c}{\textsc{Office-Home}} \\
	\cmidrule(lr){1-20} 
	$\mathcal{L}_{\mathrm{envCE}}$
& $\mathcal{L}_{\mathrm{inv}}$
& $\mathcal{L}_{\mathrm{AT}}$
& $\mathcal{L}_{\mathrm{reg}}$ & {R@1} & {R@2} & {RP} & {MAP} & {R@1} & {R@2} & {RP} & {MAP} & {R@1} & {R@2} & {RP} & {MAP}& {R@1} & {R@2} & {RP} & {MAP}\\
	\midrule
	$\Circle$ & $\Circle$ & $\Circle$ & $\Circle$ & 26.54 & 37.12 & 12.13 & 5.48 & 20.21 & 28.86 & 6.24 & 1.61 &63.00&84.14&19.38&11.51 &90.17 &93.54	&49.40 &41.22\\
	$\CIRCLE$ & $\Circle$ & $\Circle$ & $\Circle$ &38.12&49.88&18.79&10.14 &31.72&43.03&9.48&3.46 &65.96&85.54&21.32&13.22 &91.52&94.17&52.07&44.25\\
	$\Circle$ & $\CIRCLE$& $\Circle$ & $\Circle$&36.75&47.57&18.39&9.91 &33.54 &44.57 &9.83 &3.58 &64.09 &84.97 &21.17& 12.99 &90.94&93.93&51.74&43.91\\
	$\Circle$ & $\Circle$ & $\CIRCLE$& $\Circle$ &35.62&47.70&17.59&9.22 &31.74 &42.39 &9.09&3.27 &65.53&85.36&20.97&12.91 &90.90&93.83&51.93&44.14\\
	$\Circle$ & $\Circle$ & $\Circle$ & $\CIRCLE$&31.52&43.20&15.57&7.61 &28.91&39.77&8.53&2.71 &65.44&84.94&20.69&12.73 &91.13 &93.73 &51.95 &43.97\\
	$\CIRCLE$ & $\CIRCLE$& $\Circle$ & $\Circle$&38.52&49.26&18.85&10.32 &34.57 &45.22 &10.15 &3.85 & 66.27&85.66&21.78&13.58&91.57&94.07&52.19&44.35 \\
	$\CIRCLE$& $\Circle$ & $\CIRCLE$& $\Circle$ &37.51&48.70&19.16&10.44 & 32.71&43.71&10.30&3.90 &66.25&85.66&22.11&13.85 &91.66&\textcolor{pi3det_red}{\hlred{94.36}}&51.91&44.12 \\
	$\CIRCLE$& $\Circle$ & $\Circle$ & $\CIRCLE$&38.61&50.05&18.47&10.15 &33.01&44.12&10.15&3.85 &66.11&85.75&21.64&13.45 &91.18&93.78&52.24&44.55\\
	$\Circle$ & $\CIRCLE$ & $\CIRCLE$& $\Circle$&35.33&46.37&17.59&9.14& 34.17&44.63&9.93&3.63 &66.59&85.76&22.03&13.81 &91.13&93.73&52.42&44.69 \\
	$\Circle$ & $\CIRCLE$& $\Circle$ & $\CIRCLE$&35.11&46.51&17.16&8.86 &27.77 &37.74 &8.26 &2.74 &66.54&85.96&21.93&13.73 &91.13&93.83&52.48&44.71 \\
	$\Circle$ & $\Circle$ & $\CIRCLE$ & $\CIRCLE$&34.39&45.58&17.01&8.68 &29.18&40.19&8.68&2.82 & 66.67&86.14&22.06&13.88&91.57 &94.02 &52.54 &44.84\\
	$\CIRCLE$ & $\CIRCLE$ & $\CIRCLE$& $\Circle$&38.59&49.61&18.97&10.52 &34.66 &45.95&10.50&4.08 &66.65&85.55&22.10&13.92 & \textcolor{pi3det_red}{\hlred{92.05}}&94.07&52.25&44.57 \\
	$\CIRCLE$ & $\CIRCLE$& $\Circle$ & $\CIRCLE$&38.64&\textcolor{pi3det_red}{\hlred{50.56}}&18.29&9.92 &33.51&45.30&10.15 &3.87 &66.47&85.75&21.75&13.63 &91.52&94.31&52.37&44.78\\
	$\CIRCLE$& $\Circle$ & $\CIRCLE$ & $\CIRCLE$&38.18&49.96&19.36&10.77 &34.87&46.22&10.42&4.00 &66.85&85.97&22.03&13.74 &91.57 &94.31&52.65&45.01 \\
	$\Circle$ & $\CIRCLE$ & $\CIRCLE$ & $\CIRCLE$&38.37&49.44&18.81&10.35 & 35.31 &\textcolor{pi3det_red}{\hlred{47.03}} &10.45 &3.96&66.87&86.10&22.26&13.95 &91.66 &\textcolor{pi3det_red}{\hlred{94.36}} &52.13 &44.46\\
	$\CIRCLE$& $\CIRCLE$& $\CIRCLE$& $\CIRCLE$& \textcolor{pi3det_red}{\hlred{38.91}}
	& 50.41
	& \textcolor{pi3det_red}{\hlred{19.47}}
	& \textcolor{pi3det_red}{\hlred{10.79}} & \textcolor{pi3det_red}{\hlred{35.52}}
	&46.39
	& \textcolor{pi3det_red}{\hlred{10.55}}
	& \textcolor{pi3det_red}{\hlred{4.11}}
	& \textcolor{pi3det_red}{\hlred{66.88}}
& \textcolor{pi3det_red}{\hlred{86.18}}
& \textcolor{pi3det_red}{\hlred{22.40}}
& \textcolor{pi3det_red}{\hlred{14.14}}
	&91.52& 93.78& \textcolor{pi3det_red}{\hlred{52.71}}
	& \textcolor{pi3det_red}{\hlred{45.04}}\\
	
	\bottomrule[1.1pt]
	\end{tabular}
	}
	}
	\label{tab:ccim-abal}
\end{table*}

\begin{table*}[!t]
\renewcommand{\thetable}{IV}
	\centering
	\caption{Ablation study of the three loss components in the CIPM module, including $\mathcal{L}_{\mathrm{spec}}$, $\mathcal{L}_{\mathrm{agn}}$, and $\mathcal{L}_{\mathrm{split}}$. The results demonstrate the contribution of each loss component and their combinations across four datasets.}
	{
	\renewcommand{\arraystretch}{1.2}
	\setlength{\tabcolsep}{5pt}
	\resizebox{\linewidth}{!}{
	\begin{tabular}{ccc|cccc|cccc|cccc|cccc}
	\toprule[1.1pt]
	\multicolumn{3}{c|}{\textbf{Loss}} & \multicolumn{4}{c|}{\textsc{CUB-200-2011 Ext.}} & \multicolumn{4}{c|}{\textsc{Cars196 Ext.}} & \multicolumn{4}{c|}{\textsc{DomainNet}} & \multicolumn{4}{c}{\textsc{Office-Home}} \\
	\cmidrule(lr){1-19} 
	$\mathcal{L}_{\mathrm{spec}}$ 
& $\mathcal{L}_{\mathrm{agn}}$ 
& $\mathcal{L}_{\mathrm{split}}$ & {R@1} & {R@2} & {RP} & {MAP} & {R@1} & {R@2} & {RP} & {MAP} & {R@1} & {R@2} & {RP} & {MAP}& {R@1} & {R@2} & {RP} & {MAP}\\
	\midrule
	$\Circle$ & $\Circle$ & $\Circle$ & 34.32 & 44.65 & 16.33 & 8.40 & 32.73 & 43.32 & 9.74 & 3.75 &65.81&85.58&21.80&13.61 &91.04 &93.73 &51.69 &43.64\\
	$\CIRCLE$ & $\Circle$ & $\Circle$ &37.59&49.83&18.61&10.22 &34.23&44.79&10.05&3.79 &65.98&85.45&21.91&13.72 &\textcolor{pi3det_red}{\hlred{91.57}}&94.22&52.48&44.79\\
	$\Circle$ & $\CIRCLE$& $\Circle$ &37.85&49.56&18.44&10.04 &33.46&44.48&10.11&3.83	&66.15&85.68&21.83&13.64 &91.13 &93.35 &52.38 &44.74\\
	$\Circle$ & $\Circle$ & $\CIRCLE$&38.84&50.37&19.04&10.52 &34.20&45.47&10.11&3.83 &65.81&85.73&21.83&13.63 &\textcolor{pi3det_red}{\hlred{91.57}} &94.02 &52.29 &44.50\\
	$\CIRCLE$ & $\CIRCLE$& $\Circle$ &38.42&50.12&18.87&10.38 &33.83&44.99&10.27&3.93 &66.36&85.93&22.13&13.90 &91.33&94.27&52.55&44.87\\
	$\CIRCLE$& $\Circle$ & $\CIRCLE$ &38.59&49.58&19.32&10.71 &35.15&45.71&10.41&4.02 & 66.17&85.66&22.21&13.93 &91.52 &\textcolor{pi3det_red}{\hlred{94.36}} &52.64 &45.02\\
	$\Circle$ & $\CIRCLE$ & $\CIRCLE$ &38.61&50.15&\textcolor{pi3det_red}{\hlred{19.48}}&\textcolor{pi3det_red}{\hlred{10.87}} &34.50&45.52&10.36&3.99 &66.78 &86.03 & 22.39 &14.12 &91.33 &94.17 &52.41 &44.68\\
	$\CIRCLE$& $\CIRCLE$& $\CIRCLE$ & \textcolor{pi3det_red}{\hlred{38.91}}
	& \textcolor{pi3det_red}{\hlred{50.41}}
	& 19.47
	& 10.79 & \textcolor{pi3det_red}{\hlred{35.52}}
	& \textcolor{pi3det_red}{\hlred{46.39}}
	& \textcolor{pi3det_red}{\hlred{10.55}}
	& \textcolor{pi3det_red}{\hlred{4.11}}
	& \textcolor{pi3det_red}{\hlred{66.88}}
& \textcolor{pi3det_red}{\hlred{86.18}}
& \textcolor{pi3det_red}{\hlred{22.40}}
& \textcolor{pi3det_red}{\hlred{14.14}}
	&91.52& 93.78& \textcolor{pi3det_red}{\hlred{52.71}}
	& \textcolor{pi3det_red}{\hlred{45.04}}\\
	
	\bottomrule[1.1pt]
	\end{tabular}
	}
	}
	\label{tab:cipm-abal}
\end{table*}

\subsubsection{{Impact of Hyperparameters}}

As shown in \cref{fig:cci_cip}, we investigate the influence of $\lambda_{\mathrm{inv}}$, $\lambda_{\mathrm{AT}}$, and $\lambda_{\mathrm{reg}}$ in CCIM, as well as $\lambda_{\mathrm{spec}}$, $\lambda_{\mathrm{agn}}$, and $\lambda_{\mathrm{split}}$ in the revised CIPM, on \textsc{CUB-200-2011 Ext.} and \textsc{Cars196 Ext.}, using MAP as the evaluation metric.

(a) Influence of $\lambda_{\mathrm{inv}}$, $\lambda_{\mathrm{AT}}$, and $\lambda_{\mathrm{reg}}$ in CCIM. As shown in \cref{fig:cci_cip}{(a), (b), and (c)}, $\lambda_{\mathrm{inv}}$ and $\lambda_{\mathrm{AT}}$ exhibit relatively stable behavior on both datasets. On \textsc{CUB-200-2011 Ext.}, performance peaks at $\lambda_{\mathrm{inv}}=1\times10^{-4}$ and $\lambda_{\mathrm{AT}}=1\times10^{-2}$, both yielding a MAP of 10.79, while moderate deviations cause only minor degradation. A similar trend is observed on \textsc{Cars196 Ext.}, where the best results occur around $\lambda_{\mathrm{inv}}=1\times10^{-5}$ and $\lambda_{\mathrm{AT}}=1\times10^{-2}$. Here, $\lambda_{\mathrm{AT}}$ weights the negative attention-dispersion regularizer; minimizing this term encourages, rather than suppresses, diversity across environment-specific attention maps.

In contrast, $\lambda_{\mathrm{reg}}$ has a stronger influence. On \textsc{CUB-200-2011 Ext.}, increasing $\lambda_{\mathrm{reg}}$ initially improves MAP and reaches the optimum at $\lambda_{\mathrm{reg}}=0.1$, whereas larger values (\textit{e.g.}, $\lambda_{\mathrm{reg}}\geq1$) cause substantial degradation. The same tendency is more pronounced on \textsc{Cars196 Ext.}, indicating that excessive regularization may suppress discriminative feature learning.

(b) Influence of $\lambda_{\mathrm{spec}}$, $\lambda_{\mathrm{agn}}$, and $\lambda_{\mathrm{split}}$ in CIPM.
As shown in Figs.~\ref{fig:cci_cip}{(d), (e), and (f)}, all three hyperparameters demonstrate clear and consistent trends across the two datasets. Parameter $\lambda_{\mathrm{spec}}$ achieves the best performance at $\lambda_{\mathrm{spec}}=1$ on both \textsc{CUB-200-2011 Ext.} and \textsc{Cars196 Ext.}, while larger values lead to noticeable performance drops, indicating that overly strong weighting may interfere with the learned metric structure. Parameter $\lambda_{\mathrm{agn}}$ shows a similar pattern, with optimal performance around $\lambda_{\mathrm{agn}}=1$, and moderate robustness when slightly increasing its value.
Parameter $\lambda_{\mathrm{split}}$ controls the strength of fine-grained regularization and is shown to be effective within a narrow range. On both datasets, the best results are obtained when $\lambda_{\mathrm{split}}=1 \times 10^{-7}$, while either smaller or larger values lead to slight performance degradation. This observation indicates that CIPM requires a carefully balanced regularization strength to effectively suppress spurious correlations without over-penalizing informative features.

\subsubsection{Impact of Different Loss Combinations in CCIM and CIPM}

(a) Four Loss Components in CCIM: $\mathcal{L}_{\mathrm{envCE}}$, $\mathcal{L}_{\mathrm{inv}}$, $\mathcal{L}_{\mathrm{AT}}$, and $\mathcal{L}_{\mathrm{reg}}$.
To investigate the contributions of the four loss components in CCIM, we conduct an ablation study by evaluating their individual and combined effects, as reported in \cref{tab:ccim-abal}. When introduced individually, all four loss components improve the performance over the no-loss baseline, although their contributions vary across datasets and evaluation metrics. Among them, $\mathcal{L}_{\mathrm{envCE}}$ and $\mathcal{L}_{\mathrm{inv}}$ generally yield larger individual improvements, while $\mathcal{L}_{\mathrm{AT}}$ and $\mathcal{L}_{\mathrm{reg}}$ also provide consistent gains. For example, on \textsc{CUB-200-2011 Ext.}, $\mathcal{L}_{\mathrm{envCE}}$ improves R@1 from 26.54\% to 38.12\% and MAP@R from 5.48\% to 10.14\%, while $\mathcal{L}_{\mathrm{inv}}$ achieves 36.75\% R@1 and 9.91\% MAP@R. These results indicate that each loss provides a beneficial constraint for the optimization of CCIM.

Moreover, combining multiple loss components generally leads to further improvements over their individual use, demonstrating their complementary effects. The complete configuration with all four losses achieves the best performance on most datasets and evaluation metrics. It obtains the highest R@1, RP, and MAP@R on \textsc{CUB-200-2011 Ext.}, with 38.91\%, 19.47\%, and 10.79\%, respectively, and the highest R@1, RP, and MAP@R on \textsc{Cars196 Ext.}, reaching 35.52\%, 10.55\%, and 4.11\%. On \textsc{DomainNet}, the complete configuration consistently performs best across all four metrics. Overall, these results demonstrate that the four loss components are complementary and that their joint optimization provides a more effective CCIM objective than using any individual component alone.

To further examine the contribution of the attention diversity loss $\mathcal{L}_{\mathrm{AT}}$, we compare the complete configuration with \textsc{ICPCI} w/o $\mathcal{L}_{\mathrm{AT}}$, which retains the other three loss components. The complete configuration consistently improves upon this variant on the main retrieval metrics across the four datasets. On \textsc{CUB-200-2011 Ext.}, adding $\mathcal{L}_{\mathrm{AT}}$ increases R@1 from 38.64\% to 38.91\% and MAP@R from 9.92\% to 10.79\%. The improvement is more pronounced on \textsc{Cars196 Ext.}, where R@1, RP, and MAP@R increase from 33.51\%, 10.15\%, and 3.87\% to 35.52\%, 10.55\%, and 4.11\%, respectively. On \textsc{DomainNet}, the corresponding results improve from 66.47\%, 21.75\%, and 13.63\% to 66.88\%, 22.40\%, and 14.14\%. These comparisons confirm that $\mathcal{L}_{\mathrm{AT}}$ provides additional benefits beyond the other CCIM objectives, contributing to the consistently stronger performance of the complete ICPCI configuration.

(b) Three Loss Components in CIPM: $\mathcal{L}_{\mathrm{spec}}$, $\mathcal{L}_{\mathrm{agn}}$, and $\mathcal{L}_{\mathrm{split}}$. 
To investigate the contributions of the three loss components in CIPM, we conduct an ablation study by evaluating their individual and combined effects, as reported in \cref{tab:cipm-abal}. When introduced individually, all three loss components improve the performance over the baseline, although their contributions vary across datasets and evaluation metrics. For example, on \textsc{CUB-200-2011 Ext.}, $\mathcal{L}_{\mathrm{spec}}$ improves R@1 from 34.32\% to 37.59\% and MAP@R from 8.40\% to 10.22\%, while $\mathcal{L}_{\mathrm{agn}}$ and $\mathcal{L}_{\mathrm{split}}$ achieve 37.85\%/10.04\% and 38.84\%/10.52\%, respectively, for R@1/MAP@R. Moreover, combining multiple loss components generally leads to further improvements over their individual use, demonstrating their complementary effects. The complete configuration with all three losses achieves the best performance on most datasets and evaluation metrics. It obtains the highest R@1 and R@2 on \textsc{CUB-200-2011 Ext.}, all four metrics on \textsc{Cars196 Ext.} and \textsc{DomainNet}, and the highest RP and MAP@R on \textsc{Office-Home}.

To further examine the contributions of $\mathcal{L}_{\mathrm{agn}}$ and $\mathcal{L}_{\mathrm{split}}$, we compare the complete configuration with \textsc{ICPCI} w/o $\mathcal{L}_{\mathrm{split}}$ and \textsc{ICPCI} w/o $\mathcal{L}_{\mathrm{agn}}$, which retain the other two loss components. Compared with \textsc{ICPCI} w/o $\mathcal{L}_{\mathrm{split}}$, adding $\mathcal{L}_{\mathrm{split}}$ improves R@1 and MAP@R from 38.42\% and 10.38\% to 38.91\% and 10.79\% on \textsc{CUB-200-2011 Ext.}, respectively, while on \textsc{Cars196 Ext.}, the corresponding improvements are from 33.83\% and 3.93\% to 35.52\% and 4.11\%. Similarly, compared with \textsc{ICPCI} w/o $\mathcal{L}_{\mathrm{agn}}$, the complete configuration improves R@1 and MAP@R from 38.59\% and 10.71\% to 38.91\% and 10.79\% on \textsc{CUB-200-2011 Ext.}, and from 35.15\% and 4.02\% to 35.52\% and 4.11\% on \textsc{Cars196 Ext.}. These comparisons demonstrate that both $\mathcal{L}_{\mathrm{agn}}$ and $\mathcal{L}_{\mathrm{split}}$ provide additional and complementary benefits, and their joint optimization leads to a stronger CIPM objective and the overall best performance.

\begin{figure*}[!t]
\renewcommand{\thefigure}{C}
 \centering
 \includegraphics[width=\linewidth]{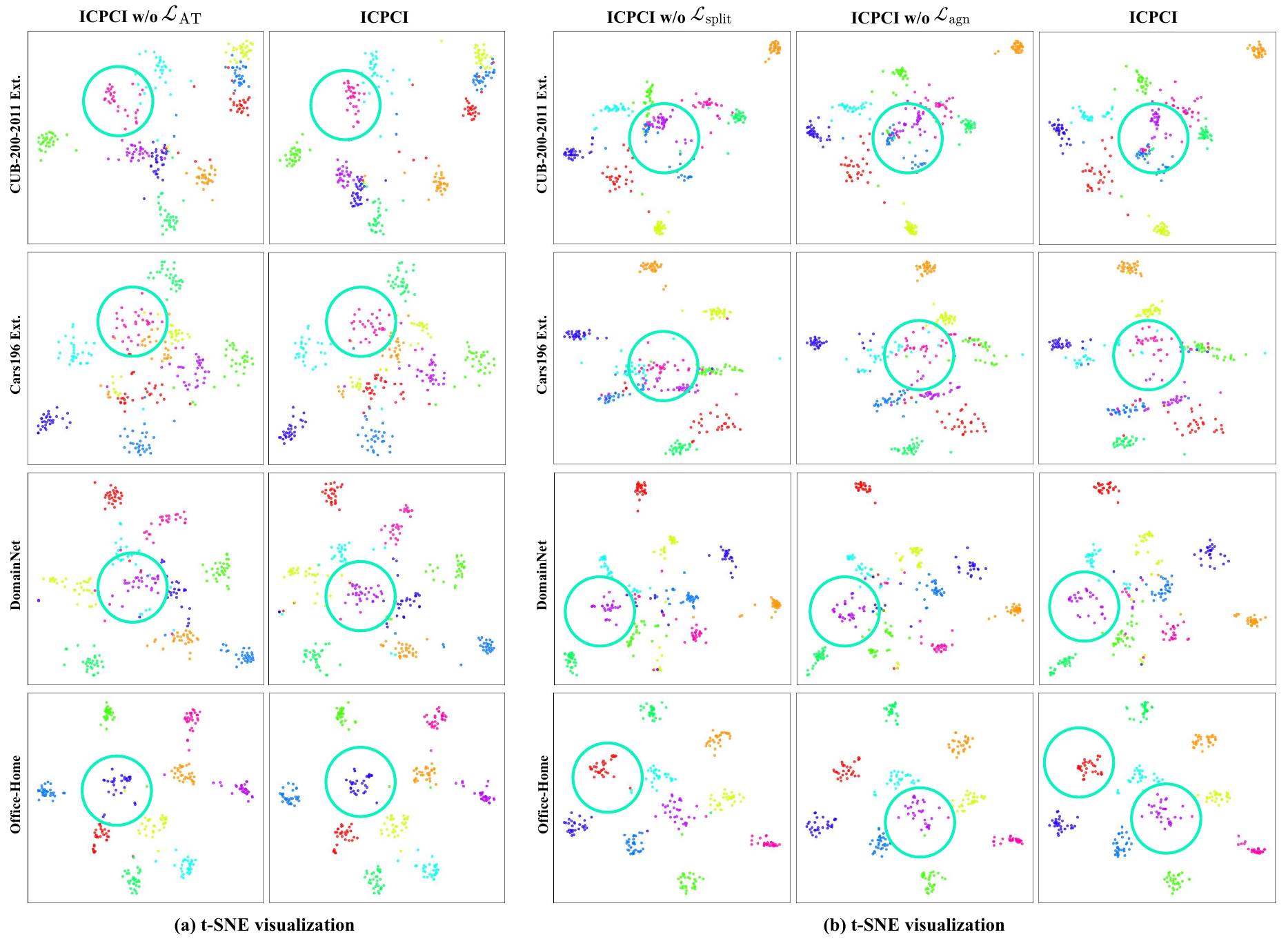}
 \caption{t-SNE visualization of the learned embeddings on four datasets. (a) Comparison between ICPCI \textit{w/o $\mathcal{L}_{\mathrm{AT}}$} and the complete ICPCI in CCIM. (b) Comparison among ICPCI \textit{w/o $\mathcal{L}_{\mathrm{split}}$}, ICPCI \textit{w/o $\mathcal{L}_{\mathrm{agn}}$}, and the complete ICPCI in CIPM. The circled regions highlight subtle differences in sample aggregation and class boundaries.}
 \label{fig:rebuttal}
\end{figure*}

\subsubsection{Embedding Space Visualization}

To further visualize the effects of the loss components in CCIM and CIPM, we employ t-SNE to project the learned embeddings into a two-dimensional space, as shown in \cref{fig:rebuttal}. For each dataset, 30 samples from 10 categories are randomly selected, with samples from the same category sharing the same color. Specifically, \cref{fig:rebuttal}(a) compares the complete ICPCI with the variant without $\mathcal{L}_{\mathrm{AT}}$. The complete model generally produces more compact intra-class clusters and clearer separation between different categories. In particular, the circled regions show that samples from the same category are more tightly aggregated, while samples from different categories are less mixed. These observations are consistent with the quantitative results in \cref{tab:ccim-abal}, supporting the effectiveness of the corrected $\mathcal{L}_{\mathrm{AT}}$.

\cref{fig:rebuttal}(b) further compares the complete ICPCI with the ablation variants of $\mathcal{L}_{\mathrm{agn}}$ and $\mathcal{L}_{\mathrm{split}}$. The complete model exhibits clearer category boundaries and fewer inter-class overlaps in the circled regions. For example, on \textsc{Cars196 Ext.}, samples from multiple categories are more mixed in the ablation variant without $\mathcal{L}_{\mathrm{split}}$, whereas the complete model forms a more distinct cluster structure. Similar improvements in class separation can be observed on \textsc{CUB-200-2011 Ext.} and \textsc{Office-Home}. Overall, the visualization provides qualitative evidence that the loss components contribute to a more compact and better-separated embedding space, which is consistent with the quantitative ablation results in \cref{tab:ccim-abal,tab:cipm-abal}.

\subsection{More Analysis of ICPCI}

\subsubsection{{Further Analysis of Category Invariant Pursuit Module (CIPM)}}

CIPM is designed to improve category-level generalization by reducing the model's reliance on category-specific correlations while preserving fine-grained discriminative information. It is important to clarify that CIPM does not suppress category-discriminative semantics or enforce feature uniformity.

Instead, the revised CIPM employs three complementary optimization objectives. The entropy-based regularizer $\mathcal{L}_{\mathrm{split}}$ encourages high-entropy prediction distributions and thereby reduces excessive concentration on a small number of seen-category predictions. In contrast, the category-agnostic regularizer $\mathcal{L}_{\mathrm{agn}}$ uses the reverse KL divergence $\mathrm{KL}\left(\mathcal{U}\|p(\cdot\mid\bm{z}_i)\right)$ to explicitly encourage the prediction distribution to align with the uniform reference distribution. These two regularizers are mathematically distinct and provide different optimization signals.
Meanwhile, the perturbation-based objective $\mathcal{L}_{\mathrm{spec}}$ preserves discriminability by requiring perturbed embeddings to maintain correct category predictions. The model is thus encouraged to capture stable semantic cues rather than category-specific correlations that may not transfer to unseen classes.

Overall, $\mathcal{L}_{\mathrm{split}}$ and $\mathcal{L}_{\mathrm{agn}}$ reduce dependence on seen-category-specific predictions, whereas $\mathcal{L}_{\mathrm{spec}}$ preserves fine-grained discrimination and local proxy margins.
Their complementary effects enable CIPM to improve category-level transferability without weakening discriminative metric structures.

\subsubsection{{Motivation of the Progressive Intervention} Order}

The order of DCIM, CCIM, and CIPM follows a progressive representation-refinement strategy and does not assume conditional independence or a strict causal hierarchy among the style, background, and category-related factors. In SDG-DML, both domain and category shifts may introduce unstable correlations into the learned metric space. ICPCI therefore performs domain-oriented refinement first and category-oriented refinement afterward to progressively obtain more invariant and discriminative representations.

Specifically, domain-related variations, including style and background factors, primarily introduce distributional biases into visual representations. If these variations are not sufficiently suppressed, the model may rely on unstable appearance or contextual cues, interfering with transferable semantic learning. Hence, DCIM and CCIM are first applied to obtain a domain-robust representation before category-level refinement.

Within the domain intervention phase, DCIM is applied before CCIM because style variations can broadly affect image appearance and feature statistics. By suppressing style-dependent residual variations, DCIM encourages the preservation of structure-related visual cues. Based on this representation, CCIM further addresses background-related correlations through multi-environment learning and gradient-invariance regularization.

After domain-specific interference is reduced, CIPM operates on the refined representation to reduce dependence on seen-category-specific cues while preserving category discrimination. Thus, the progressive design does not imply an absolute causal priority among style, background, and category factors; rather, it reflects the dependency among successive representation-refinement stages.

\subsubsection{{Analysis of the SCM-Guided Intervention Framework}}

Existing approaches related to ICPCI can be broadly divided into metric learning, debiasing, domain generalization, and SDG-DML methods. Although they employ related techniques, their objectives and application scenarios differ. Metric learning methods mainly improve embedding discrimination and metric stability by suppressing nuisance variations, enforcing invariant relations, or expanding class geometry~\textbf{[Ref1]}, \textbf{[Ref2]}, \textbf{[Ref3]}, \textbf{[Ref4]}. Debiasing methods mitigate shortcut learning by discovering and reducing unreliable predictive factors through bias-aware branches, concept balancing, or regularization~\textbf{[Ref5]}, \textbf{[Ref6]}, \textbf{[Ref7]}, \textbf{[Ref8]}. Domain generalization methods learn domain-robust representations through causal modeling, environment construction, invariant optimization, or feature perturbation~\textbf{[Ref9]}, \textbf{[Ref10]}, \textbf{[Ref11]}, \textbf{[Ref12]}.

SDG-DML methods~\textbf{[Ref13]}, \textbf{[Ref14]} directly target retrieval under simultaneous domain and category shifts. They mainly enlarge the observable source distribution to reduce the gap between seen and unseen regions while maintaining discriminative metric structures. Specifically, SEE~\textbf{[Ref13]} generates proxy-guided semantic perturbations to enlarge the source-domain feature space, while CenterPolar~\textbf{[Ref14]} performs class-centric centrifugal expansion to explore unseen regions and employs a centripetal constraint to preserve class compactness and inter-class separation. However, these methods do not explicitly organize different sources of metric instability under coupled category and domain shifts.

ICPCI instead uses the SCM as a structural abstraction to organize style-, background-, and category-related sources of variation and to motivate targeted representation interventions. The SCM is not used to identify an interventional distribution from observational probabilities, nor does the framework require conditional independence among these factors. Based on this organization, DCIM combines instance normalization, residual decomposition, and channel-wise selection to regulate style-sensitive residuals according to their effects on positive and negative distances. CCIM constructs background-perturbed environments within a single source domain and applies invariant-gradient regularization to encourage stable proxy relations across environments. 
CIPM combines embedding perturbation with entropy and KL regularization to reduce seen-category dependence while preserving local proxy relations.
These modules are progressively organized as DCIM $\to$ CCIM $\to$ CIPM so that each stage operates on the representation refined by the preceding stage.

The differences from existing methods lie in both the experimental setting and technical design. Most related debiasing and domain-generalization methods are developed for classification with shared source and target categories, while some invariant-learning approaches require multiple source domains. SEE and CenterPolar address SDG-DML but improve generalization primarily by expanding the source distribution to cover potential variations. ICPCI instead learns from a single source domain and transfers metric relations to unseen categories and domains without explicitly synthesizing target-domain distributions.

Technically, existing methods usually apply normalization, regularization, or perturbation independently to optimize feature statistics, classification decisions, gradient consistency, or augmented feature geometry. ICPCI uses the SCM to motivate the factors to be addressed and reformulates the corresponding operations around retrieval-specific objectives, including positive-negative distance relations, cross-environment proxy stability, and perturbation-stable local metric geometry. It therefore seeks invariant metric structures through targeted suppression of specific sources of instability rather than relying solely on exposure to additional variations.

Consequently, ICPCI goes beyond a direct combination of existing regularizers in three aspects: an SCM-guided organization of the major variation factors, retrieval-specific reformulation of the associated objectives, and progressive coordination among the three modules. The contribution therefore lies not in the isolated use of normalization, invariant regularization, or perturbation, but in their coordinated design for compound category and domain shifts in SDG-DML. This framework provides a systematic principle for addressing interacting shortcuts by assigning targeted refinement mechanisms to different sources of metric instability, while maintaining favorable computational efficiency.

\subsubsection{{Geometric Interpretation of ICPCI}}

We further interpret ICPCI from the perspective of metric geometry. Let $\bm{z}_i^{(q)}$ denote the embedding of sample $i$ under a module-induced variation state $q$, where $q$ may correspond to style, background, or category-related perturbations introduced by the corresponding module. Here, $q$ denotes controlled representation variations rather than samples from an explicitly identified causal interventional distribution. For positive and negative pair sets $\mathcal{P}$ and $\mathcal{N}$, respectively, we define the variation-dependent pairwise distance as: 
\begin{align} 
D_{ij}^{(q)} = d\left(\bm{z}_i^{(q)},\bm{z}_j^{(q)}\right). 
\end{align} 
The average positive- and negative-pair distances are: 
\begin{align} 
\mu_{+} &= \mathbb{E}_{(i,j)\in\mathcal{P},q} \left[D_{ij}^{(q)}\right], \\ 
\mu_{-} &= \mathbb{E}_{(i,j)\in\mathcal{N},q} \left[D_{ij}^{(q)}\right], 
\end{align} 
and their sensitivity to these variations is measured by: 
\begin{align} 
V_{+} &= \mathbb{E}_{(i,j)\in\mathcal{P}} \left[ \mathrm{Var}_{q} \left(D_{ij}^{(q)}\right) \right], \\ 
V_{-} &= \mathbb{E}_{(i,j)\in\mathcal{N}} \left[ \mathrm{Var}_{q} \left(D_{ij}^{(q)}\right) \right]. 
\label{eq:pairwise_stability} 
\end{align} 
Ideally, a discriminative and invariant metric space should exhibit a small $\mu_{+}$, a large $\mu_{-}$, and small $V_{+}$ and $V_{-}$. Minimizing distance variance alone is insufficient because a collapsed embedding also yields zero variance. ICPCI therefore combines invariance-oriented constraints with supervised metric objectives: the former reduce sensitivity to targeted variations, while the latter preserve intra-class compactness and inter-class separation.

To connect pairwise geometry with the decision boundary, let $\bm{p}_{c}$ denote the proxy of category $c$. For sample $i$ with label $y_i$, we define its distance gap relative to an incorrect category $k$ as: 
\begin{align} 
G_{i,k}^{(q)} = d\left(\bm{z}_i^{(q)},\bm{p}_{k}\right) - d\left(\bm{z}_i^{(q)},\bm{p}_{y_i}\right). 
\label{eq:boundary_gap} 
\end{align} 
The sample lies on the correct side of the proxy boundary between categories $y_i$ and $k$ when $G_{i,k}^{(q)}>0$. A stable boundary therefore requires both a sufficiently large expected gap and limited variation in this gap. Assuming $G_{i,k}^{(q)}$ has finite variance and $\bar{G}_{i,k}=\mathbb{E}_{q}[G_{i,k}^{(q)}]>0$, Cantelli's inequality gives: 
\begin{align} 
\Pr_{q}\left(G_{i,k}^{(q)}\leq0\right) \leq \frac{ \mathrm{Var}_{q}\left(G_{i,k}^{(q)}\right) }{ \mathrm{Var}_{q}\left(G_{i,k}^{(q)}\right) + \bar{G}_{i,k}^{2} }. 
\label{eq:boundary_bound} 
\end{align} 
Thus, increasing the mean distance gap while reducing its variance decreases the probability that the considered variations move a sample across the proxy decision boundary.

\paragraph{Effect of DCIM} 
DCIM first regulates local pairwise geometry by decomposing residual features into two complementary branches. For a positive pair: 
\begin{align} 
\mathcal{L}_{\mathrm{pos}}(i,j) = \mathrm{Softplus} \left( \Delta_{ij}^{+} \right), 
\end{align} 
where 
\begin{align} 
\Delta_{ij}^{+} = d\left(f_i^{+},f_j^{+}\right) - d\left(f_i^{p},f_j^{p}\right). 
\end{align} 
Since $\mathrm{Softplus}(\cdot)$ is monotonically increasing, minimizing $\mathcal{L}_{\mathrm{pos}}$ favors smaller $\Delta_{ij}^{+}$ and therefore encourages: 
\begin{align} 
d\left(f_i^{+},f_j^{+}\right) \lesssim d\left(f_i^{p},f_j^{p}\right), \quad 
(i,j)\in\mathcal{P}. 
\label{eq:dcim_positive_geometry} 
\end{align} 
Hence, residual information retained in $f^{+}$ is encouraged to preserve or improve intra-class compactness relative to the instance-normalized anchor.

For a negative pair, the corresponding objective favors: 
\begin{align} 
d\left(f_i^{-},f_j^{-}\right) \gtrsim d\left(f_i^{p},f_j^{p}\right), \quad 
(i,j)\in\mathcal{N}. 
\label{eq:dcim_negative_geometry} 
\end{align} 
Since $R_i^{+}$ and $R_i^{-}$ are controlled by complementary gates $\bm{a}_i$ and $\bm{1}-\bm{a}_i$, the two losses jointly provide a channel-selection signal. The retained branch is encouraged to preserve compact positive-pair relations, whereas the complementary branch is evaluated by its ability to separate negative pairs. DCIM is therefore designed to reduce style-induced displacement of same-class samples, while downstream proxy-based objectives in CCIM and CIPM further determine the final inter-class structure.

\paragraph{Effect of CCIM} 
CCIM extends the geometric constraint from style variations to background variations. Let 
\begin{align} 
D_{ij}^{(e)} = d\left(\bm{h}_i^{(e)},\bm{h}_j^{(e)}\right) 
\end{align} 
denote the pairwise distance in background-perturbed environment $e$. Center regularization controls positive-pair compactness. For two samples from the same category in a Euclidean embedding space: 
\begin{align} 
\left\| \bm{h}_i^{(e)}-\bm{h}_j^{(e)} \right\|_2^2 \leq 2\left\| \bm{h}_i^{(e)}-\bm{\mu}_{y_i} \right\|_2^2 + 2\left\| \bm{h}_j^{(e)}-\bm{\mu}_{y_i} \right\|_2^2. 
\label{eq:center_upper_bound} 
\end{align} 
Thus, minimizing $\mathcal{L}_{\mathrm{reg}}$ reduces an upper bound on positive-pair distances in each environment and thereby constrains intra-class scatter.

The weighted proxy-classification loss controls class separation and the proxy boundary. For $\ell_2$-normalized embeddings and proxies, proxy cross-entropy can be expressed as: 
\begin{align} 
\ell_{\mathrm{CE}} = \log\left[ 1+ \sum_{k\neq y_i} \exp\left( -\frac{ G_{i,k}^{(e)} }{2\tau} \right) \right], 
\label{eq:proxy_gap_loss} 
\end{align} 
where 
\begin{align} G_{i,k}^{(e)} = \left\| \bm{h}_i^{(e)}-\bm{p}_{k} \right\|_2^2 - \left\| \bm{h}_i^{(e)}-\bm{p}_{y_i} \right\|_2^2, 
\end{align} 
and $\tau$ denotes the temperature parameter. Minimizing this objective encourages a larger distance gap between correct and incorrect proxies. Moreover, for samples $i$ and $j$ from categories $y_i$ and $y_j$, respectively, the reverse triangle inequality yields: 
\begin{align} 
\left\| \bm{h}_i^{(e)}-\bm{h}_j^{(e)} \right\|_2 &\geq \left\| \bm{p}_{y_i}-\bm{p}_{y_j} \right\|_2 - \left\| \bm{h}_i^{(e)}-\bm{p}_{y_i} \right\|_2 \notag\\ 
&\quad- \left\| \bm{h}_j^{(e)}-\bm{p}_{y_j} \right\|_2. 
\label{eq:negative_lower_bound} 
\end{align} 
Hence, reducing sample-to-proxy distances while maintaining separated class proxies increases the lower bound on negative-pair distances.

The invariant-gradient objective further encourages proxy relations to remain stable across background-perturbed environments. Rather than establishing a causal invariance guarantee, this regularization is intended to reduce environment-dependent changes in the learned proxy geometry, including variations in $G_{i,k}^{(e)}$. According to \cref{eq:boundary_bound}, reducing such variation makes the resulting proxy boundary less sensitive to background perturbations.

\paragraph{Effect of CIPM} 
CIPM addresses the remaining category-specific geometry after style and background intervention. 
The entropy-based term $\mathcal{L}_{\mathrm{split}}$ prevents excessive concentration around a small set of seen-category proxies, 
which would otherwise encode overly rigid category-specific directions.
However, entropy maximization alone could weaken inter-class separation. ICPCI therefore combines it with the perturbation-based discriminative loss $\mathcal{L}_{\mathrm{spec}}$.

For Gaussian perturbation $\tilde{\bm{z}}_i=\bm{z}_i+\bm{\epsilon}_i$ with $\bm{\epsilon}_i\sim\mathcal{N}(0,\sigma^{2}\bm{I})$, neglecting higher-order terms, a second-order Taylor expansion gives: 
\begin{align} 
\mathbb{E}_{\bm{\epsilon}_i} \left[ \ell_{\mathrm{CE}} \left(\bm{z}_i+\bm{\epsilon}_i,y_i\right) \right] \approx \ell_{\mathrm{CE}}\left(\bm{z}_i,y_i\right) + \frac{\sigma^2}{2} \mathrm{Tr} \left( \nabla_{\bm{z}_i}^{2} \ell_{\mathrm{CE}} \right). 
\label{eq:perturbation_smoothing} 
\end{align} 
Thus, $\mathcal{L}_{\mathrm{spec}}$ preserves category discrimination while penalizing locally sharp loss geometry, encouraging smoother decision surfaces around training embeddings.

More specifically, assume that the distance from an embedding to any fixed class proxy satisfies:
\begin{align} 
\left| d(\bm{z}_1,\bm{p}_c) - d(\bm{z}_2,\bm{p}_c) \right| \leq L_d \left\| \bm{z}_1-\bm{z}_2 \right\|_2, 
\end{align} 
where $L_d$ denotes the Lipschitz constant of the proxy-distance function with respect to the embedding. Correctly classifying perturbed embeddings therefore favors an original proxy gap sufficiently large to withstand the perturbation-induced variation. Minimizing $\mathcal{L}_{\mathrm{spec}}$ consequently encourages a robust local gap, keeps positive samples within a stable neighborhood of their category proxies, and maintains separation from competing proxies. Meanwhile, $\mathcal{L}_{\mathrm{agn}}$ reduces dependence on the exact locations of seen-category proxies, improving transferability to unseen categories.

Overall, the three modules have complementary geometric effects. DCIM primarily regulates style-sensitive positive-pair geometry and selects residual channels according to local pair relations. CCIM reduces sensitivity of positive and negative distances to background perturbations while maintaining proxy-based inter-class gaps. CIPM smooths local metric geometry and improves robustness of proxy gaps under category-related perturbations. The intended geometric tendencies can be summarized as: 
\begin{align} 
&\mu_{+}\downarrow,\quad 
\mu_{-}\uparrow,\quad 
V_{+}\downarrow,\quad 
V_{-}\downarrow, \notag\\ 
&\mathbb{E}_{q} \left[G_{i,k}^{(q)}\right]\uparrow,\quad \mathrm{Var}_{q} \left(G_{i,k}^{(q)}\right)\downarrow. 
\end{align} 
Accordingly, the intervention-inspired invariance objective in ICPCI is realized as a metric-geometry regularization mechanism rather than as direct identification of a causal interventional distribution. It aims to reduce variation-induced distance fluctuations while retaining the discriminative geometry required for compact intra-class structures, separated inter-class representations, and stable proxy boundaries.

\subsubsection{Theoretical Analysis of the Causal Intervention Framework}

To provide a more rigorous theoretical justification for the causal framework of ICPCI, we further analyze the relationship among the structural causal model (SCM), factor-specific interventions, representation invariance, and the proposed distance-stability surrogate. The analysis clarifies how interventions on latent spurious factors motivate a variance-based objective in the metric space.

(a) Structural causal model and factor-specific interventions.
We consider the SCM introduced in III. A Problem Formulation:
\begin{equation}
\begin{aligned}
X &= g_X(D,U_X), \\
S &= g_S(X,D,U_S), \quad S=(S_s,S_b,S_c), \\
M &= g_M(X,S,U_M),
\end{aligned}
\end{equation}
where $D$ denotes the dataset-specific context prior, $X$ the observed image, $S_s$, $S_b$, and $S_c$ denote style-, background-, and category-specific factors, respectively, and $M$ denotes the learned metric representation. $U_X$, $U_S$, and $U_M$ are exogenous disturbances. Importantly, $g_S$ jointly models $(S_s,S_b,S_c)$, and therefore no conditional independence among the three factors is assumed.

For a particular factor $S_k\in\{S_s,S_b,S_c\}$, a factor-specific intervention $\mathrm{do}(S_k=s_k)$ replaces the structural assignment of $S_k$ with the prescribed value $s_k$, while leaving the remaining structural mechanisms unchanged. Accordingly, with $S_{-k}$ denoting the remaining spurious factors, the metric representation under this intervention can be written as
\begin{align}
M^{(s_k)}
=
g_M\left(X,S_{-k},s_k,U_M\right).
\label{eq:theory_intervened_representation}
\end{align}
Under a fixed observed image $X=x$, this representation becomes
\begin{align}
M^{(s_k)}
=
g_M\left(x,S_{-k},s_k,U_M\right).
\label{eq:theory_intervened_representation_fixed_x}
\end{align}
Thus, different admissible intervention values of the same factor generate different intervention states and consequently a family of corresponding metric representations.

(b) From causal intervention to representation invariance.
The causal objective of ICPCI is to reduce the influence of a targeted spurious factor on the learned metric representation. For a fixed observed image $X=x$, let $s_k$ and $s_k'$ denote two admissible intervention values of $S_k$. The desired intervention invariance can be expressed as
\begin{equation}
\begin{aligned}
P\left(M\mid X=x,\mathrm{do}(S_k=s_k)\right)
\approx
P\left(M\mid X=x,\mathrm{do}(S_k=s_k')\right).
\end{aligned}
\label{eq:theory_rep_invariance}
\end{equation}
Eq.~\eqref{eq:theory_rep_invariance} states that, after fixing the observed image content, changing a particular spurious factor should have limited influence on the learned metric representation. Importantly, this equation specifies the desired invariance property rather than providing an identification formula for the interventional distribution. Since the spurious factors are latent and cannot be directly intervened on in the single-source setting, ICPCI does not explicitly estimate the interventional distributions in Eq.~\eqref{eq:theory_rep_invariance}. Instead, its three modules construct factor-specific perturbations or suppression mechanisms and optimize the metric representation to reduce its sensitivity to the resulting variations.

To connect this representation-level invariance with deep metric learning, consider a sample pair $(x_i,x_j)$. For a particular factor $S_k$, let $\delta_k$ denote a module-induced variation associated with that factor. Following the notation used in the response letter, the corresponding pairwise metric distance is denoted by
\begin{align}
d_{ij}(\delta_k)
=
d_{\mathcal M}(x_i,x_j;\delta_k).
\label{eq:theory_pair_distance}
\end{align}
Here, $d_{\mathcal M}(x_i,x_j;\delta_k)$ denotes the distance between the metric representations of $x_i$ and $x_j$ under the corresponding intervention-induced variation. If the learned representation is approximately invariant to the intervention on $S_k$, the semantic relation between the two samples is expected to remain stable across different intervention states. This motivates the following pairwise distance-stability criterion:
\begin{align}
d_{\mathcal M}(x_i,x_j;\delta_k)
\approx
d_{\mathcal M}(x_i,x_j;\delta_k')
\qquad
\forall\,\delta_k,\delta_k',
\label{eq:theory_distance_invariance}
\end{align}
where $\delta_k$ and $\delta_k'$ denote two admissible module-induced variations of the same spurious factor. Thus, representation-level intervention invariance can be operationalized as stability of pairwise metric relations under the corresponding factor-specific variations.

(c) Distance variance as a tractable surrogate.
Eq.~\eqref{eq:theory_distance_invariance} suggests that the sensitivity of a pairwise distance to intervention-induced variation can be quantified by the variance of the corresponding distances. For a fixed sample pair $(i,j)$, let $\delta_k$ denote a random variable obtained by sampling module-induced variations of $S_k$. The corresponding distance variance is
\begin{align}
\mathrm{Var}_{\delta_k}
\left[
d_{\mathcal M}(x_i,x_j;\delta_k)
\right]
&= \mathbb{E}_{\delta_k}
\Big[
d_{\mathcal M}(x_i,x_j;\delta_k) \notag \\
&\qquad - \mathbb{E}_{\delta_k}
\left[
d_{\mathcal M}(x_i,x_j;\delta_k)
\right] \Big]^2.
\label{eq:theory_variance}
\end{align}
Since variance is non-negative and equals zero if and only if $d_{\mathcal M}(x_i,x_j;\delta_k)$ is constant almost surely with respect to the intervention-induced variation, minimizing this variance directly encourages the pairwise distance to remain stable across different intervention states, consistent with the criterion in Eq.~\eqref{eq:theory_distance_invariance}.

The same conclusion can be expressed through pairwise differences. Let $\delta_k'$ be an independent copy of $\delta_k$. The variance identity
\begin{equation}
\begin{aligned}
\mathrm{Var}_{\delta_k}
\left[
d_{\mathcal M}(x_i,x_j;\delta_k)
\right]
&= \frac{1}{2}
\mathbb{E}_{\delta_k,\delta_k'}
\Big[
d_{\mathcal M}(x_i,x_j;\delta_k) \\
&\qquad - d_{\mathcal M}(x_i,x_j;\delta_k') \Big]^2
\label{eq:theory_variance_identity}
\end{aligned}
\end{equation}
shows that minimizing the distance variance is equivalent to minimizing the expected squared discrepancy between pairwise distances obtained under two independently sampled intervention-induced variations. Hence, the variance-based surrogate explicitly penalizes the sensitivity of the learned metric relation to the targeted spurious variation.

For multiple spurious factors, ICPCI separates the intervention-induced variations into domain-related factors $(S_s,S_b)$ and category-related factor $S_c$. Let $\delta_s$, $\delta_b$, and $\delta_c$ denote module-induced variations associated with style, background, and category-specific factors, respectively. The overall distance-stability objective can therefore be written as
\begin{align}
\mathcal{L}_{\mathrm{inv}}^{\mathrm{sur}}
\approx
\min\,
\mathbb{E}_{(i,j)}
\Big[
&
\mathrm{Var}_{\delta_s,\delta_b}
\left(
d_{\mathcal M}(x_i,x_j;\delta_s,\delta_b)
\right)
\nonumber\\
&+
\mathrm{Var}_{\delta_c}
\left(
d_{\mathcal M}(x_i,x_j;\delta_c)
\right)
\Big].
\label{eq:theory_overall_surrogate}
\end{align}
The first term measures sensitivity to joint style- and background-related variations, while the second measures sensitivity to category-related variations. Minimizing Eq.~\eqref{eq:theory_overall_surrogate} therefore encourages the learned metric relation to remain stable under the corresponding factor-specific interventions. This formulation is consistent with the revised surrogate objective in the response letter.

(d) Connection to deep metric learning.
The above formulation is particularly suitable for deep metric learning because DML evaluates semantic similarity through pairwise distances. Let $(x_i,x_j)$ be a positive pair and $(x_i,x_l)$ be a negative pair. Under intervention invariance, the corresponding pairwise stability requirements are
\begin{equation}
\begin{aligned}
d_{\mathcal M}(x_i,x_j;\delta_k)
&\approx
d_{\mathcal M}(x_i,x_j;\delta_k'), \\
d_{\mathcal M}(x_i,x_l;\delta_k)
&\approx
d_{\mathcal M}(x_i,x_l;\delta_k').
\end{aligned}
\label{eq:theory_positive_negative_stability}
\end{equation}
Thus, the targeted intervention is expected to cause only limited changes in both positive- and negative-pair distances due to the targeted spurious variation. The resulting embedding space is therefore encouraged to preserve semantic metric relations while reducing sensitivity to variations that are unrelated to the intended similarity structure.

\subsection{Symbol Description and Notation Summary}

To improve readability and keep the experimental tables concise, we use abbreviated symbols for several recurring terms. Their definitions are summarized in \cref{tab:description}. A unified summary of the key mathematical notation used throughout the paper is provided in \cref{tab:notation_full}. Symbols shared across multiple modules are defined only once.

\begin{table}[b] 
\renewcommand{\thetable}{V} 
\centering 
\caption{\textbf{Dataset and Evaluation Abbreviations.} Definitions of abbreviations used in the experimental results.} 
\setlength{\tabcolsep}{5pt} 
\begin{tabular}{c|l|l} 
\toprule[1.1pt] 
Dataset & Notation & Description \\ 
\midrule 
\multirow{2}{*}{\textsc{CUB-200-2011 Ext.}} & R $\to$ O & Real Image $\to$ Oil Painting \\ 
& R $\to$ W & Real Image $\to$ Water Painting \\ 
\midrule 
\multirow{2}{*}{\textsc{Cars196 Ext.}} & R $\to$ O & Real Image $\to$ Oil Painting \\ 
& R $\to$ W & Real Image $\to$ Water Painting \\ 
\midrule 
\multirow{5}{*}{\textsc{DomainNet}} & R $\to$ S & Real $\to$ Sketch \\ 
& R $\to$ I & Real $\to$ Infograph \\ 
& R $\to$ P & Real $\to$ Painting \\ 
& R $\to$ Q & Real $\to$ Quickdraw \\ 
& R $\to$ C & Real $\to$ Clipart \\ 
\midrule 
\multirow{3}{*}{\textsc{Office-Home}} & R $\to$ A & Real World $\to$ Art \\ 
& R $\to$ C & Real World $\to$ Clipart \\ 
& R $\to$ P & Real World $\to$ Product \\ 
\midrule 
- & MAP & Mean Average Precision \\ 
\bottomrule[1.1pt] 
\end{tabular} 
\label{tab:description} 
\end{table}

\begin{table*}[!t] 
\renewcommand{\thetable}{VI} 
\centering 
\caption{\textbf{Notation Summary.} Definitions of key symbols used throughout the paper.} 
\setlength{\tabcolsep}{8pt} 
\begin{tabular}{ccl|ccl} 
\toprule[1.1pt] 
Notation & Type & Description & Notation & Type & Description \\ 
\midrule 
\multicolumn{6}{c}{\textbf{Data and SCM Variables}} \\ 
\midrule 
$\mathcal{D}_S,\mathcal{D}_T$ & set & source and target datasets & $S$ & variable & spurious variation factors \\ 
$x_i,y_i$ & $\mathbb{R}^d$, scalar & sample and label & $S_s$ & variable & style-related factor \\ 
$N$ & integer & number of samples & $S_b$ & variable & background-related factor \\ 
$C$ & integer & number of categories & $S_c$ & variable & category-related factor \\ 
$D$ & variable & dataset-specific context prior & $X$ & variable & observed image \\ 
$f_{\mathcal{M}}$ & mapping & embedding function & $M$ & variable & learned distance metric \\ 
$P(\cdot)$ & distribution & probability distribution & $d_{\mathcal{M}}(\cdot,\cdot)$ & function & embedding distance \\ 
$\mathrm{do}(\cdot)$ & operator & structural intervention operator & $\mathrm{Var}(\cdot)$ & operator & variance \\ 
$U_X,U_S,U_M$ & variable & exogenous disturbances & $g_X,g_S,g_M$ & mapping & structural assignments \\ 
\midrule 
\multicolumn{6}{c}{\textbf{Domain Causal Intervention Module (DCIM)}} \\ 
\midrule 
$f_i$ & $\mathbb{R}^d$ & backbone feature & $\tilde{f}_i$ & $\mathbb{R}^d$ & normalized feature \\ 
$\Delta f_i$ & $\mathbb{R}^d$ & residual feature & $\bm{a}_i$ & $[0,1]^C$ & channel attention weight \\ 
$R_i^{+},R_i^{-}$ & $\mathbb{R}^d$ & gated residual features & $F_i^{+},F_i^{-}$ & $\mathbb{R}^d$ & reconstructed features \\ 
$f_i^{+},f_i^{-}$ & $\mathbb{R}^d$ & projected embeddings & $f_i^{p}$ & $\mathbb{R}^d$ & anchor embedding \\ 
$\mathrm{IN}(\cdot)$ & mapping & instance normalization & $\mathrm{Pool}(\cdot)$ & mapping & feature pooling \\ 
$\mathrm{GAP}(\cdot)$ & mapping & global average pooling & $\mathrm{MLP}(\cdot)$ & mapping & multilayer perceptron \\ 
$\sigma(\cdot)$ & function & sigmoid activation & $\mathrm{Softplus}(\cdot)$ & function & softplus activation \\ 
$\odot$ & operator & element-wise product & $\mathbb{E}[\cdot]$ & operator & expectation \\ 
$\mathcal{P}$ & set & positive-pair set & $\mathcal{N}$ & set & negative-pair set \\ 
$\mathcal{L}_{\mathrm{pos}}$ & scalar & positive-pair loss & $\mathcal{L}_{\mathrm{neg}}$ & scalar & negative-pair loss \\ 
$\mathcal{L}_{\mathrm{DCIM}}$ & scalar & DCIM objective & && \\ 
\midrule 
\multicolumn{6}{c}{\textbf{Context Causal Intervention Module (CCIM)}} \\ 
\midrule 
$E$ & integer & number of environments & $A^{(e)}$ & $[0,1]^{C\times H\times W}$ & environment attention map \\ 
$h_i^{(e)}$ & $\mathbb{R}^d$ & environment embedding & $g(\cdot)$ & mapping & projection head \\ 
$\bm{w}_i$ & $\mathbb{R}^E$ & environment weights & $\alpha_i^{(e)}$ & $[0,1]$ & normalized environment weight \\ 
$\mathrm{Proxy}(\cdot)$ & mapping & proxy classifier & $\ell_{\mathrm{CE}}$ & function & cross-entropy loss \\ 
$\mathrm{softmax}(\cdot)$ & function & softmax normalization & $\nabla_{\bm{w}}$ & operator & gradient w.r.t. $\bm{w}$ \\ 
$\bar{A}$ & $[0,1]^{C\times H\times W}$ & mean attention map across environments & $\bm{\mu}_{y_i}$ & $\mathbb{R}^d$ & class-center embedding \\ 
$B_{y_i}$ & set & samples of class $y_i$ & $\eta$ & scalar & learning rate \\ 
$\mathcal{L}_{\mathrm{inv}}$ & scalar & invariant-gradient loss & $\lambda_{\mathrm{inv}}$ & scalar & invariant-loss weight \\ 
$\mathcal{L}_{\mathrm{AT}}$ & scalar & attention-dispersion loss & $\lambda_{\mathrm{AT}}$ & scalar & attention-loss weight \\ 
$\mathcal{L}_{\mathrm{reg}}$ & scalar & center regularization loss & $\lambda_{\mathrm{reg}}$ & scalar & center-loss weight \\ 
$\mathcal{L}_{\mathrm{envCE}}$ & scalar & environment-weighted classification loss & $\mathcal{L}_{\mathrm{CCIM}}$ & scalar & CCIM objective \\ 
\midrule 
\multicolumn{6}{c}{\textbf{Category Invariant Pursuit Module (CIPM)}} \\ 
\midrule 
$\bm{z}_i$ & $\mathbb{R}^d$ & aggregated embedding & $\tilde{\bm{z}}_i$ & $\mathbb{R}^d$ & perturbed embedding \\ 
$\bm{\epsilon}_i$ & $\mathbb{R}^d$ & Gaussian noise & $p(\cdot|\bm{z}_i)$ & distribution & predicted class distribution \\ 
$\mathcal{U}$ & distribution & uniform categorical distribution & $\mathrm{KL}(\cdot\|\cdot)$ & function & KL divergence \\ 
$\mathcal{L}_{\mathrm{split}}$ & scalar & entropy maximization loss & $\lambda_{\mathrm{split}}$ & scalar & entropy loss weight \\
$\mathcal{L}_{\mathrm{agn}}$ & scalar & uniform-prior KL regularization & $\lambda_{\mathrm{agn}}$ & scalar & KL-regularization weight \\ 
$\mathcal{L}_{\mathrm{spec}}$ & scalar & perturbation-based discriminative loss & $\lambda_{\mathrm{spec}}$ & scalar & perturbation-loss weight \\ 
$\mathcal{L}_{\mathrm{CIPM}}$ & scalar & CIPM objective & && \\ 
\midrule 
\multicolumn{6}{c}{\textbf{Overall Objective}} \\ 
\midrule $\lambda_{\mathrm{DCIM}}$ & scalar & DCIM loss weight & $\lambda_{\mathrm{CIPM}}$ & scalar & CIPM loss weight \\ 
$\lambda_{\mathrm{CCIM}}$ & scalar & CCIM loss weight & $\mathcal{L}_{\mathrm{ICPCI}}$ & scalar & overall training objective \\ 
\bottomrule[1.1pt] 
\end{tabular} 
\label{tab:notation_full} 
\end{table*}

\section*{Supplementary References}

\noindent [Ref1] X. Jin, C. Lan, W. Zeng, Z. Chen, and L. Zhang, ``Style normalization and restitution for generalizable person re-identification,'' in \emph{Proc. IEEE/CVF Conf. Comput. Vis. Pattern Recognit. (CVPR)}, 2020, pp. 3143--3152. 

\noindent [Ref2] X. Deng and Z. Zhang, ``Deep causal metric learning,'' in \emph{Proc. Int. Conf. Mach. Learn. (ICML)}, 2022, pp. 4993--5006. 

\noindent [Ref3] J. Yan, C. Deng, H. Huang, and W. Liu, ``Causality-invariant interactive mining for cross-modal similarity learning,'' \emph{IEEE Trans. Pattern Anal. Mach. Intell. (TPAMI)}, vol. 46, no. 9, pp. 6216--6230, 2024. 

\noindent [Ref4] G. Gu, B. Ko, and H.-G. Kim, ``Proxy synthesis: Learning with synthetic classes for deep metric learning,'' in \emph{Proc. AAAI Conf. Artif. Intell. (AAAI)}, vol. 35, no. 2, 2021, pp. 1460--1468. 

\noindent [Ref5] S. Qu, Y. Pan, G. Chen, T. Yao, C. Jiang, and T. Mei, ``Modality-agnostic debiasing for single domain generalization,'' in \emph{Proc. IEEE/CVF Conf. Comput. Vis. Pattern Recognit. (CVPR)}, 2023, pp. 24142--24151. 

\noindent [Ref6] S. Wu, M. Yuksekgonul, L. Zhang, and J. Zou, ``Discover and cure: Concept-aware mitigation of spurious correlation,'' in \emph{Proc. Int. Conf. Mach. Learn. (ICML)}, 2023, pp. 37765--37786. 

\noindent [Ref7] R. Tiwari and P. Shenoy, ``Overcoming simplicity bias in deep networks using a feature sieve,'' in \emph{Proc. Int. Conf. Mach. Learn. (ICML)}, 2023, pp. 34330--34343. 

\noindent [Ref8] Z. Li, A. Hoogs, and C. Xu, ``Discover and mitigate unknown biases with debiasing alternate networks,'' in \emph{Proc. Eur. Conf. Comput. Vis. (ECCV)}, 2022, pp. 270--288. 

\noindent [Ref9] F. Lv, J. Liang, S. Li, B. Zang, C. H. Liu, Z. Wang, and D. Liu, ``Causality inspired representation learning for domain generalization,'' in \emph{Proc. IEEE/CVF Conf. Comput. Vis. Pattern Recognit. (CVPR)}, 2022, pp. 8046--8056. 

\noindent [Ref10] J. Chen, Z. Gao, X. Wu, and J. Luo, ``Meta-causal learning for single domain generalization,'' in \emph{Proc. IEEE/CVF Conf. Comput. Vis. Pattern Recognit. (CVPR)}, 2023, pp. 7683--7692. 

\noindent [Ref11] A. Rame, C. Dancette, and M. Cord, ``Fishr: Invariant gradient variances for out-of-distribution generalization,'' in \emph{Proc. Int. Conf. Mach. Learn. (ICML)}, 2022, pp. 18347--18377. 

\noindent [Ref12] X. Li, Y. Dai, Y. Ge, J. Liu, Y. Shan, and L. Duan, ``Uncertainty modeling for out-of-distribution generalization,'' in \emph{Proc. Int. Conf. Learn. Represent. (ICLR)}, 2022, pp. 1--16. 

\noindent [Ref13] J. Yan, Z. Yin, E. Yang, Y. Yang, and H. Huang, ``Learning with diversity: Self-expanded equalization for better generalized deep metric learning,'' in \emph{Proc. IEEE/CVF Int. Conf. Comput. Vis. (ICCV)}, 2023, pp. 19365--19374. 

\noindent [Ref14] X. Yuan, M. Wan, W. Liu, X. Xu, and Z. Wang, ``Beyond seen bounds: Class-centric polarization for single-domain generalized deep metric learning,'' \emph{Pattern Recognition. (PR)}, 2026, pp. 114746.
\end{document}